\pdfoutput=1
\documentclass[11pt]{article}
\usepackage[preprint]{acl}
\usepackage{times}
\usepackage{latexsym}
\usepackage[T1]{fontenc}
\usepackage[utf8]{inputenc}
\usepackage{microtype}
\newcommand{\edgecase}{\textsc{EdgeCase-EHR}}
\newcommand{\casetoehr}{\textsc{Case2EHR}}
\usepackage{twemojis}
\newcommand{\linkicon}[1]{\raisebox{-0.15em}{\includegraphics[height=1em]{#1}}}
\usepackage{graphicx}
\usepackage{booktabs}
\usepackage{amsmath}
\usepackage{xcolor}

\usepackage{enumitem}
\setlist[itemize]{leftmargin=*,nosep}
\setlist[enumerate]{leftmargin=*,nosep}

\usepackage{array,tabularx}
\usepackage{tikz}
\usetikzlibrary{arrows.meta}

\newsavebox{\promptcontainer}
\usepackage{listings}

\lstdefinestyle{promptcode}{
  basicstyle=\normalfont\normalsize,
  columns=fullflexible,
  keepspaces=true,
  breaklines=true,
  showstringspaces=false,
  upquote=true,
  tabsize=4,
  frame=leftline,
  framerule=0.25pt,
  xleftmargin=4pt,
  aboveskip=3pt,
  belowskip=4pt,
  literate={–}{{\textendash}}1 {—}{{\textemdash}}1 {’}{{\textquoteright}}1 {→}{{$\rightarrow$}}1 {`}{{\texttt{\symbol{0}}}}1
}
\lstdefinestyle{prompttext}{style=promptcode}
\newenvironment{promptbody}{\par\begingroup\normalfont\normalsize\raggedright
  \setlength{\parskip}{1.5pt}\setlength{\parindent}{0pt}}{\par\endgroup\smallskip}

\newcommand{\promptheading}[1]{%
  \par\addvspace{4pt}\noindent\textbf{#1}\par\nobreak}

\newcommand{\promptitem}[3]{%
  \par\begingroup\setlength{\leftskip}{#1em}\hangindent=1.3em\hangafter=1
  \noindent\makebox[1.3em][l]{#2}#3\par\endgroup}

\usepackage{framed}
\newenvironment{fullprompt}[1]{%
  \par\smallskip
  \setlength{\fboxsep}{8pt}%
  \setlength{\fboxrule}{0.45pt}%
  \begin{framed}\normalfont\normalsize\noindent\textbf{#1}\par\nobreak\smallskip
}{\end{framed}\nopagebreak[4]}

\usepackage{float}
\usepackage{textcomp}
\newenvironment{forecastprompt}[2]{%
  \par\noindent\begin{minipage}{\linewidth}
  \setlength{\FrameSep}{8pt}%
  \begin{framed}\normalfont\normalsize\raggedright
  \setlength{\parskip}{1.5pt}\setlength{\parindent}{0pt}%
  \phantomsection\label{prompt:#1}\textbf{Prompt #1. #2}\par\smallskip
}{\end{framed}\end{minipage}\par\smallskip}
\newcommand{\promptlink}[1]{\hyperref[prompt:#1]{#1}}
\newcommand{\phead}[1]{\par\noindent\textbf{#1}\ }

\newcounter{todocount}
\newcommand{\todo}[1]{\stepcounter{todocount}}
\ifdefined\showtodos\renewcommand{\todo}[1]{\stepcounter{todocount}\textcolor{red}{\textbf{[TODO:} #1\textbf{]}}}\fi
\AtEndDocument{\typeout{TODO markers: \arabic{todocount}}}

\title{At the Edge of Medical Understanding: \\Benchmark for Prediction and Insight Generation on Anomalous Cases}

\author{%
  \makebox[.22\textwidth]{Mika Littor\textsuperscript{1}}%
  \makebox[.22\textwidth]{Aakanksha Naik\textsuperscript{2}}%
  \makebox[.22\textwidth]{Eric Horvitz\textsuperscript{3}}%
  \makebox[.22\textwidth]{Tom Hope\textsuperscript{1,2}}\\[3pt]
  {\normalfont\textsuperscript{1}The Hebrew University of Jerusalem}\\
  {\normalfont\textsuperscript{2}Allen Institute for AI (Ai2)}\\
  {\normalfont\textsuperscript{3}Microsoft, Redmond, WA, USA}\\[5pt]
  {\normalfont\linkicon{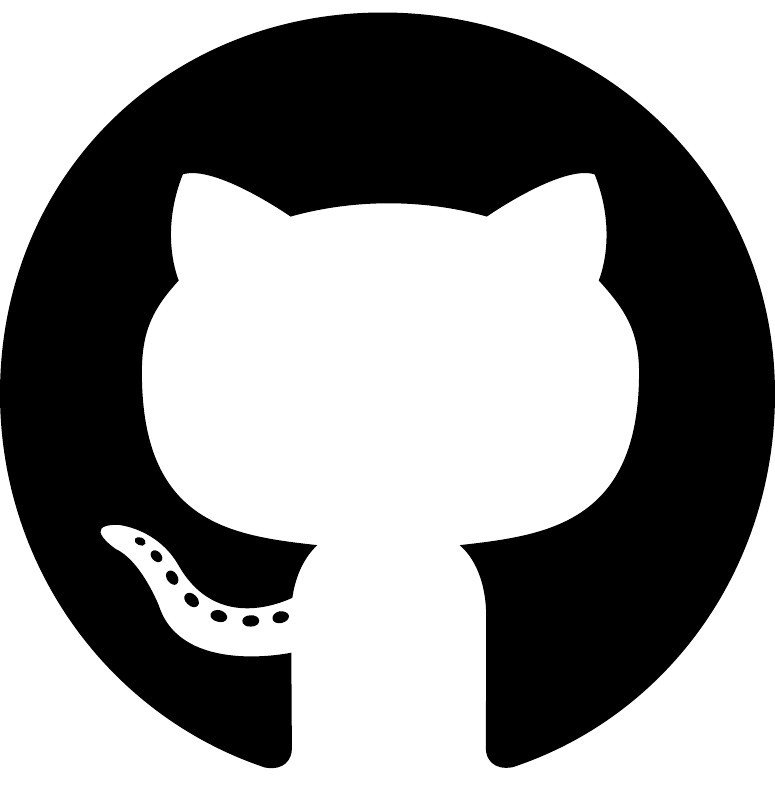}~\href{https://github.com/mika-littor/Case_Reports_to_EHR}{Project GitHub}\qquad
  \raisebox{-0.15em}{\twemoji[height=1.05em]{1f917}}~\href{https://huggingface.co/datasets/mikali/EdgeCase-EHR}{Data}\qquad
  \linkicon{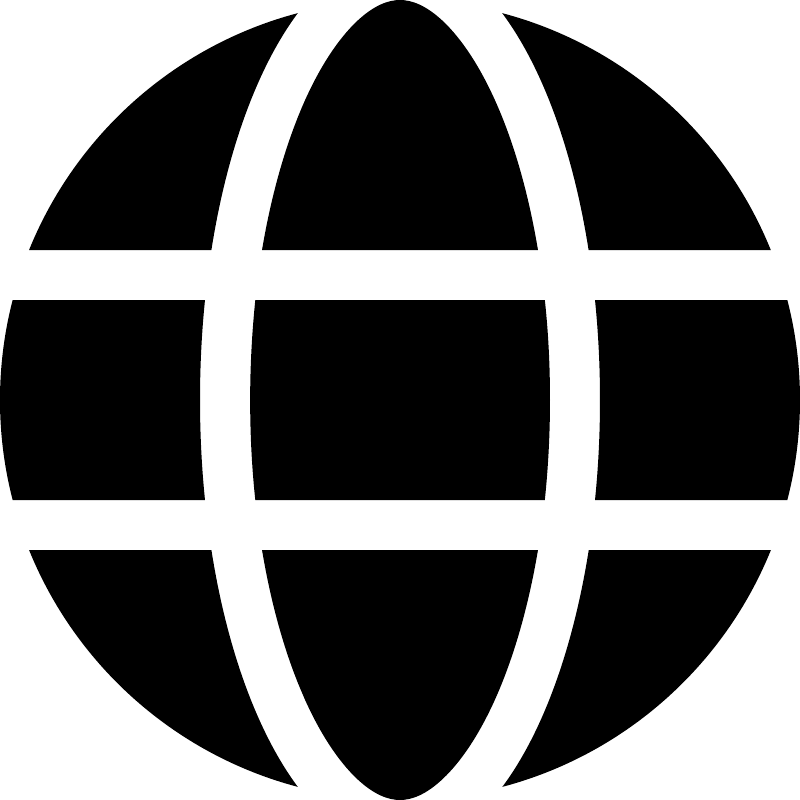}~\href{https://tomhoper.github.io/edgecase-ehr/}{Project Page}}%
}

\begin{document}
\maketitle

\begin{abstract}
Every year, physicians publish thousands of case reports documenting clinical anomalies that extend current understandings of disease, diagnosis, and therapy. These community-curated signals about atypical patients could be used to improve AI systems' ability to detect unusual cases, anticipate severe outcomes, and generate insights. We build \edgecase{}, a knowledge base of case reports reformulated into realistic single-hospitalization electronic health record notes linked to outcomes and authors' insights. Because retrospective reports mix visits and hindsight, we develop \casetoehr{}, a pipeline with verified corrections to limit temporal leakage and misattribution. We introduce \textit{insight generation}, a single-case discovery task testing whether LLMs, given only one hospital record and no cues, identify what is unusual and state implications, hypotheses, and research questions. We evaluate 15 LLMs on admission-time outcome prediction and insight generation using post-cutoff reports. GPT-6.3 Astra reaches only 16.7\nobreakdash--20.4\% precision on sepsis and acute organ failure, and models miss most authors' insights, especially on mechanisms and research questions. Fine-tuning open LLMs improves prediction and beats zero-shot prompting on acute organ failure. We hope our work will help turn reported anomalies into a continually updated library for training and evaluating AI at the edge of medical understanding.
\end{abstract}

\begin{figure}[t]
\centering
\includegraphics[width=\columnwidth]{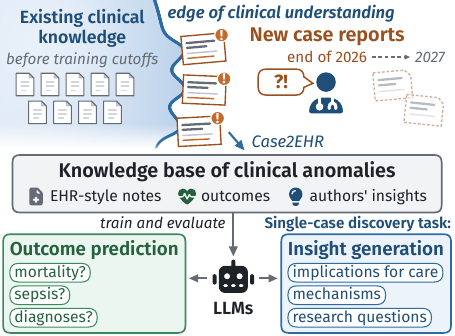}
\caption{New case reports document anomalies at the edge of clinical understanding. We convert them into \edgecase{} for training and evaluating LLMs.}
\label{fig:teaser}
\end{figure}

\section{Introduction}

{\noindent\small\itshape Discovery commences with the awareness of anomaly.\unskip\nobreak\hfil\penalty50\hskip1em\hbox{}\nobreak\hfil\upshape Thomas S.\ Kuhn \citeyearpar{kuhn1962}\parfillskip=0pt\par}\medskip

Scientific and clinical knowledge often advance through unexpected observations and anomalies that accepted theory cannot explain, beginning with abductive reasoning to form explanatory hypotheses \citep{kuhn1962,darden1991,peirce1934,hanson1958}. In medicine, case reports (clinical publications describing individual patients in detail) document new diseases, unexpected treatment effects, and unusual mechanisms \citep{gagnier2013,vandenbroucke2001,nissen2014}. For example, reports of rare opportunistic infections first alerted clinicians to AIDS \citep{cdc1981}; a report of a routine heart drug shrinking severe vascular tumors in infants led to a new standard of care \citep{leautelabreze2008}; and a single-patient report of sustained HIV remission after stem-cell transplantation \citep{hutter2009}, later recognized as the first cure \citep{allers2011}, launched a new line of cure research. Alongside the clinical course, authors explain what is unusual, what it implies for care, and which hypotheses or open questions it raises \citep{gagnier2013,nissen2014}; we call these statements \textit{insights}.

We build \edgecase{}, a knowledge base of clinical anomalies from open-access case reports (Figure~\ref{fig:teaser}). We rewrite each report as a single-hospitalization clinical note with section headings adapted from MIMIC-IV discharge summaries \citep{johnson2023note} to evaluate large language models (LLMs) in a realistic hospital setting. We envision AI agents scanning hospital records to flag anomalous patients, predict outcomes, and generate clinical insights. Evaluating such systems on real electronic health records (EHRs) faces two obstacles: hospital data are restricted by privacy and credentialing (even MIMIC requires data-use agreements; \citealp{johnson2016,johnson2023sd}) and consist mostly of routine stays with no labels for anomalous cases. \edgecase{} is public and focused on challenging cases, linking each note to outcome labels and authors' insights (\S\ref{sec:construction}).

Using this library, we ask two questions per patient: \textbf{(1)}~Given only the admission note of a \textbf{rare or clinically challenging} patient, can LLMs \textbf{predict outcomes} such as mortality, sepsis, acute organ failure, and discharge diagnoses \citep{vanaken2021}? \textbf{(2)}~Given the whole hospital record through discharge, can they \textbf{recognize what is anomalous} and recover the authors' insights on \textbf{care implications, hypotheses, and research questions} (\S\ref{sec:reference-insights}, \S\ref{sec:ih})? Public clinical benchmarks focus mostly on exams, vignettes, or diagnosis \citep{nori2026,bedi2025medhelm,bedi2025}, while scientific discovery benchmarks condition on an explicit research problem, literature, or multi-record dataset \citep{wang2024,qi2024,majumder2025discoverybench}. To our knowledge, no benchmark converts case reports into standardized EHR notes for admission-time prediction, nor evaluates whether LLMs can reason from a single raw clinical or scientific observation, without cues to what is unusual, to surface broader implications, hypotheses, and research questions.

\begin{figure*}[t]
\centering
\includegraphics[width=\textwidth]{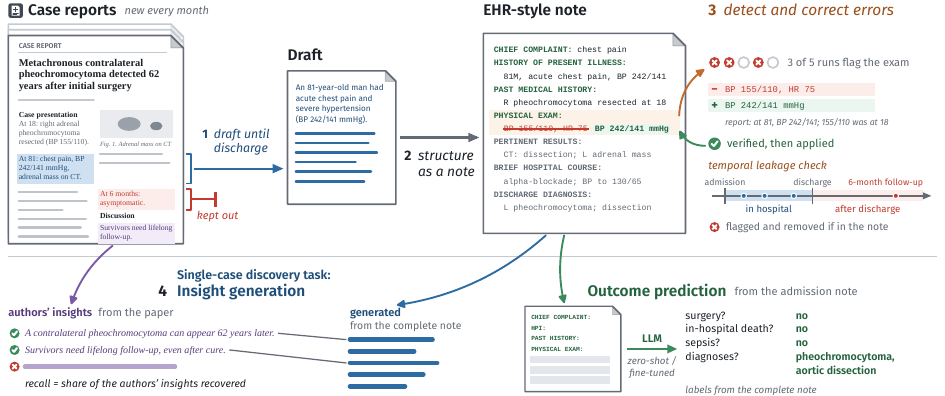}
\caption{\casetoehr{} and the benchmark. (1)~Hospitalization selection and bounded drafting use only events until one hospitalization ends (blue), excluding later outcomes (red). (2)~Note structuring converts the draft into a note; the sections known at admission (green) form the admission note. (3)~Five error detectors flag sections by majority vote, including those with post-discharge content (temporal leakage), and verified corrections are applied. (4)~Generated insights are matched to the authors' insights, and an LLM predicts outcomes from the admission note.}
\label{fig:overview}
\end{figure*}

Converting retrospective case reports into single-hospitalization notes is challenging because reports are written in hindsight and interleave prior history, inpatient care, readmissions, and follow-up. Naive conversion leaks post-discharge results (\textit{temporal leakage}) or misplaces historical findings (\textit{misattribution}). Prior synthetic-note pipelines targeted text-level NLP tasks without fixed section schemas or chronological checks \citep{kweon2024}. We develop \casetoehr{} (Figure~\ref{fig:overview}), which selects one index hospitalization, drafts strictly up to its endpoint, structures standardized EHR sections, and applies verified corrections to sections flagged by majority vote, since unverified LLM revision increases misattribution (\S\ref{sec:res-construction}). On 50 reports, direct prompting and the prompt of \citet{kweon2024} leaked post-discharge content in 9 and 18 notes and misattributed facts in 20 and 23, versus zero leaks and 2 misattributions for \casetoehr{} before correction (Table~\ref{tab:reconstruction}). On June--November 2026 post-cutoff reports, \casetoehr{} yields 4,831 notes and 47,925 reference insights, with code to continually add new reports and limit data contamination (\S\ref{sec:collection}; \citealp{white2025,qiu2025}).

Zero-shot evaluation of 15 LLMs shows both tasks are hard. Even GPT-6.3 Astra reaches only 16.7\% and 20.4\% precision on sepsis and any acute organ failure (\S\ref{sec:res-forecasting}). Models recover diagnoses named at admission far more often than other diagnoses and miss most of the authors' insights, especially on mechanisms and research questions (\S\ref{sec:res-forecasting}, \S\ref{sec:analysis}). Fine-tuning open LLMs improves outcome prediction overall and outperforms zero-shot prompting on acute organ failure (\S\ref{sec:res-forecasting}).

\noindent We make four contributions:
\begin{itemize}
    \item \edgecase{}, an updatable knowledge base of 4,831 standardized EHR-style notes, outcome labels, and 47,925 insights from post-cutoff reports, validated by ten medical annotators and checked externally on MIMIC-IV.
    \item \casetoehr{}, a pipeline with verified correction, and an evaluation of note form, temporal leakage, and misattribution across conversion designs.
    \item \textit{Insight generation}, a new single-case discovery task testing whether LLMs surface clinical lessons, mechanistic hypotheses, and research questions from one hospital record without explicit anomaly cues.
    \item An evaluation of 15 LLMs on admission-time outcome prediction (zero-shot and fine-tuned) and insight generation.
\end{itemize}

\section{Benchmark Construction}
\label{sec:construction}

A case report often spans several hospitalizations and visits, whereas admission-time prediction requires the record of one hospitalization, from admission to discharge, transfer, or inpatient death, as documented at the time. We therefore reconstruct one \emph{index hospitalization} per report as an EHR-style discharge note with eleven sections adapted from MIMIC-IV-Note \citep{johnson2023note}. As in admission-time prediction benchmarks \citep{vanaken2021}, the eight sections known at admission, such as the History of Present Illness (HPI) and the Physical Exam, form the admission note for outcome prediction. The complete note covers the stay through its end (Figure~\ref{fig:overview}), including plans such as prescriptions and referrals but excluding their later execution and outcomes. Each report's Discussion and Conclusion provide the authors' insights, which serve as the references for insight generation.

\subsection{Note Reconstruction}
\label{sec:reconstruction}
\textbf{\casetoehr{}} converts a case report $R$ into an EHR-style note $N=(s_1,\dots,s_{11})$ for a single hospitalization across five LLM-prompted stages (GPT-5.4; Figure~\ref{fig:overview}; Appendix~\ref{app:prompt-index}). The first three stages use only events up to the end of the index hospitalization; the last two detect and correct errors.

\phead{Hospitalization selection.}The selector identifies the index hospitalization $e$ (or other major clinical visit, prioritizing the most recent admission or operation over routine follow-up) and fixes its endpoint $t_e$ (discharge, transfer, or inpatient death).

\phead{Bounded drafting.}The drafter generates a draft $D$ of $e$ from the events in $R$ up to $t_e$ and then checks $D$ against $R$ for omitted facts. When $R$ does not document $t_e$, as for 45.3\% of benchmark notes, $D$ includes the facts explicitly attributable to $e$ and excludes explicitly later follow-up (Appendix~\ref{app:forecast-cohort}).

\phead{Note structuring.}Receiving only $D$, the structuring LLM organizes the draft under the eleven headings to produce $N$, whose eight admission-time sections form the admission note $N^{\mathrm{adm}}$.

\phead{Error detection.}Five detectors ($K=5$), independent samples from the same prompted LLM, compare $N$ with $R$ and quote evidence from both. Detector $k$ votes $v_k(j)=1$ if it detects an error in section $s_j$ and 0 otherwise, and the flagged sections are $F=\{j : \sum_{k=1}^{K} v_k(j)\geq 3\}$, a majority vote as in self-consistency \citep{wang2023selfconsistency}. Notes with $F=\emptyset$ are not modified. Notes with $|F|\geq 3$ are excluded, as multi-section errors often reflect timeline mistakes requiring coordinated rewrites.

\phead{Verified correction.}For notes with one or two flagged sections, the corrector proposes minimal edits and groups dependent changes, such as moving a fact between sections. The verifier checks each group against $R$ (accepting, rejecting, or marking it uncertain); only accepted edits are applied.

\subsection{Reference Insights}
\label{sec:reference-insights}
We define insights as the clinical lessons, hypotheses, recommendations, and research questions that a patient's case raises, extending the ``take-away lessons'' of the CARE guidelines \citep{gagnier2013}. For example, a negative test result in a confirmed case can indicate that the test has limited sensitivity. An LLM extractor receives the full report $R$ and lists the authors' insights $A=\{a_1,\dots,a_m\}$, each a standalone statement with verbatim supporting quotations from $R$. The extractor then checks the list against the report's Discussion and Conclusion for unsupported insights, omissions, and duplicates, and preserves the authors' stated uncertainty and scope (Appendix~\ref{sup:implication-reference}). In the final cohort, extraction (using GPT-6.2 Sol) yields 47,925 reference insights (9.9 per report).

\subsection{Source Reports and Final Cohort}
\label{sec:collection}
We collected 97,446 non-embargoed articles under noncommercial licenses from the PubMed Central (PMC) Open Access Subset \citep{nlm2026pmc}, with verified publication dates between June~1 and November~30, 2026. Article-type metadata identified 6,312 case reports \citep{wu2025,smalheiser2019}. An LLM-based filter retained 5,325 reports in English that focus on one primary human patient and contain enough clinical detail to reconstruct a note; on a 50-report validation sample, the filter agreed with a final-year medical student (the primary annotator) in 49/50 cases on whether a report described a single primary patient (Appendix~\ref{app:construction}). Stripping introductory and closing sections left 5,298 reports with an extractable clinical narrative (Appendix~\ref{app:screening}). Hospitalization selection, error detection, and coding of the reference diagnoses in the International Classification of Diseases (ICD-10-CM) removed 64, 396, and 7 more reports, leaving 4,831 notes. By Medical Subject Headings (MeSH) and title terms, the reports most often concern cardiovascular disease (26.3\%), cancer (25.6\%), and neurological disease (17.7\%; Table~\ref{tab:ehr-topic-distribution}).

\subsection{Human Evaluation}
\label{sec:human-evaluation}
On 50 reports, the primary annotator compared uncorrected notes from \casetoehr{}, three alternative designs, and a rerun of the published prompt of \citet{kweon2024}, checking each note against its source for omissions, hallucinations, misattributions, and post-discharge content with model-suggested discrepancies as an aid; a discrepancy was major if it could change a clinical decision. The primary annotator also compared candidate correction workflows on a second sample of 50 reports (Appendix~\ref{app:audit-development}). In two agreement studies, six medical students (the primary annotator and five classmates) rated 30 \casetoehr{} notes and, separately, 30 discrepancies detected before the verifier was added; they agreed less on whether a correction resolved a discrepancy than on whether the discrepancy was valid (Fleiss' $\kappa$ of 0.623 vs.\ 0.925), which motivated the verifier (Appendices~\ref{app:audit-development} and~\ref{app:annotation-agreement}). Two physicians independently compared 30 randomly sampled final notes with their source reports for temporal leakage, hallucinations, and major omissions, and a third physician made recovery decisions for 53 reference insights from 30 reports (\S\ref{sec:ih}). All nine were blinded to the method version of each note, the LLM judges' decisions, and each other's ratings. A seventh final-year medical student reviewed insight recovery labels (\S\ref{sec:res-labels}).

\begin{table}[t]
\centering
\small
\setlength{\tabcolsep}{3pt}
\begin{tabular}{@{}lccccc@{}}
\toprule
& Post- & & Maj. & \multicolumn{2}{c}{Omission} \\
\cmidrule(l){5-6}
Design & disch. & Misattr. & hall. & Major & Minor \\
\midrule
Direct (one step) & 9 & 20 & 0 & 1 & 5 \\
Unquoted two-stage & 6 & 11 & 3 & 7 & 12 \\
Quoted two-stage & 0 & 9 & 2 & 18 & 15 \\
\citeauthor{kweon2024} rerun & 18 & 23 & 3 & 1 & 4 \\
\casetoehr{} (ours) & 0 & 2 & 1 & 2 & 2 \\
\bottomrule
\end{tabular}
\caption{Number of notes with each discrepancy type before correction, on 50 reports, rated by the primary annotator. Direct generates the note in one step; two-stage designs first extract the relevant facts (unquoted) or verbatim sentences (quoted). Post-disch., post-discharge content; Misattr., misattribution; Maj.\ hall., major hallucination. A note can count in several columns.}
\label{tab:reconstruction}
\end{table}

\section{Benchmark Tasks}
\label{sec:tasks}

\subsection{Admission-Time Outcome Prediction}
\label{sec:forecasting}

\phead{Input.}Models receive a zero-shot instruction per target and the admission note $N^{\mathrm{adm}}$, which, as in admission-time prediction benchmarks \citep{vanaken2021,rohr2024,grundmann2026}, excludes \textit{Pertinent Results}, \textit{Brief Hospital Course}, and \textit{Discharge Diagnosis} (Appendix~\ref{app:forecast-prompts}).

\phead{Targets and reference labels.}An LLM labeler produced the outcome labels below from the complete note $N$, using prompts refined against the primary annotator's labels (Appendix~\ref{sup:development-agreement}); reference diagnoses are the note's Discharge Diagnosis entries.

\begin{itemize}
\item \textbf{In-hospital mortality}: death during the stay.
\item \textbf{Operating-room surgery}: a completed procedure typically performed in an operating room.
\item \textbf{Postoperative length of stay (LOS)}: days from the principal operation to discharge or death.
\item \textbf{Sepsis} and \textbf{acute organ failure} (heart failure, lung injury, kidney injury, liver failure, and any of the four, Any AOF; \citealp{lee2020}): an explicit diagnosis during the stay, excluding notes in which the HPI already documents the condition as established (HPI exclusions).
\item \textbf{Discharge diagnoses}: free-text names with qualifiers, also coded in ICD-10-CM by an LLM that searches official code descriptions and SNOMED CT terms mapped to them (\citealp{nlm_map,nlm2012}; Appendix~\ref{app:icd-reference-coding}).
\end{itemize}

\phead{Scoring.}We report positive-class F1 for binary outcomes against an always-positive baseline, and exact accuracy and accuracy within two days for postoperative LOS on the 923 hospitalizations with a known LOS (Appendices~\ref{app:binary-scoring} and~\ref{app:pod-scoring}). Discharge diagnoses are scored with micro-F1 by exact matching of deduplicated three-character ICD-10-CM categories \citep{grundmann2026}, which requires no judge, and by clinical matching of free-text names (Dx), which preserves qualifiers that three-character codes omit. In clinical matching, an LLM shortlists candidate pairs, an LLM judge scores each pair on the five-point SDBench rubric \citep{nori2026} given the complete note, and a maximum bipartite matching over pairs scored 4 (mostly correct) or 5 (clinically equivalent) yields the correct predictions (Appendix~\ref{app:clinical-matching}).

\phead{Baselines.}As baselines that use only the admission note's wording or label frequencies, we train TF-IDF models in five-fold cross-validation (logistic regression for binary outcomes, ridge regression for LOS and ICD-10-CM categories). Frequency baselines predict positive for binary outcomes, the three most frequent ICD-10-CM categories of the training folds, and the training-fold modal LOS whenever the TF-IDF surgery classifier predicts an operation (no surgery otherwise), since models also predict whether surgery occurs (Appendix~\ref{app:baselines}).

\subsection{Insight Generation}
\label{sec:ih}

\phead{Task.}Given the complete corrected note $N$, a model lists insights about the patient, one per line, or returns \texttt{None} (Appendix~\ref{app:implication-generation}).

\phead{Scoring.}For each reference insight $a\in A$ (\S\ref{sec:reference-insights}), an LLM judge receives $a$ and the complete list of generated insights and decides whether one or more of them convey its main idea (Appendix~\ref{app:implication-binary-recall}). Because each reference insight is judged independently, one generated insight can recover several reference insights; an empty list recovers none. We report micro-recall, the share of all reference insights that are recovered, and the hit rate, the share of usable (parseable) outputs that recover at least one reference insight. Of three judge designs, judging each reference insight separately agreed best with human labels (\S\ref{sec:res-labels}; Appendix~\ref{sup:implication-judge-comparison}).

\subsection{Validation of Reference Labels and Judges}
\label{sec:validation}
The primary annotator reviewed 100 notes per label, sampled to over-represent positive labels, HPI exclusions, and negatives whose notes contain keywords for the target condition (Appendix~\ref{sup:development-agreement}). The same annotator rated 100 diagnosis pairs for clinical matching (Appendix~\ref{app:clinical-matching}). For external validation, we applied three labeling workflows to MIMIC-IV and MIMIC-IV-Note \citep{johnson2023mimiciv,johnson2023note}: running our mortality and acute heart failure prompts on discharge summaries and our ICD-10-CM coder on clinician-written diagnosis entries, with recorded outcomes and billed codes withheld (Appendices~\ref{app:mimic-label-check} and~\ref{app:mimic-icd-check}).

\subsection{Models and Analysis}
\label{sec:setup}
We evaluate 15 models from the GPT, Claude, Gemma, MedGemma, and Qwen families in 21 zero-shot settings that differ in reasoning effort or thinking mode, all with training cutoffs on or before June~1, 2026, the start of the collection window (Appendix~\ref{app:forecast-models}). We report 95\% bootstrap confidence intervals (Appendix~\ref{app:bootstrap}) and call a difference significant when its paired interval excludes zero.

\section{Results}
\label{sec:results}

\subsection{Reconstruction and Correction Quality}
\label{sec:res-construction}

\begin{figure*}[t]
\centering
\includegraphics[width=\textwidth]{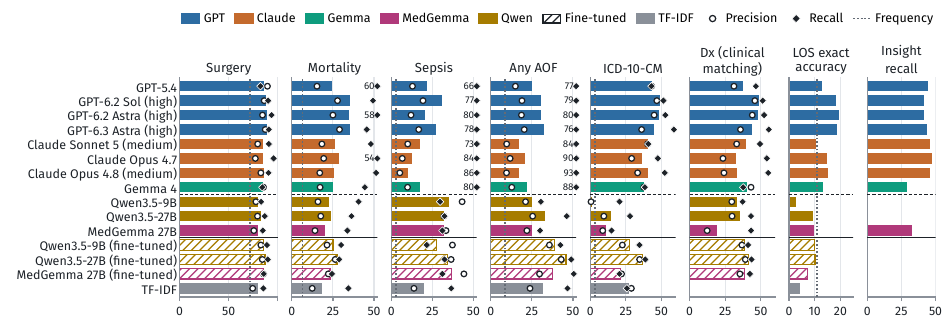}
\caption{Performance (\%) of eight zero-shot settings (top), the three open models evaluated zero-shot with tuned thresholds (middle, below the dashed line), and their fine-tuned counterparts alongside TF-IDF (bottom, below the solid line). Rows below the dashed line use thresholds for binary outcomes tuned in the training folds. Bars show F1, exact accuracy for LOS, and micro-recall for insights; circles and diamonds mark precision and recall, and numbers give the recall values beyond the axis.}
\label{fig:results}
\end{figure*}

\phead{Reconstruction.}The 50 \casetoehr{} notes contained no post-discharge content and few major omissions (Table~\ref{tab:reconstruction}). The rerun of \citet{kweon2024} placed post-discharge content in 18 of the 50 notes and misattributed facts in 23, compared with none and two for \casetoehr{} ($p<0.001$ for both, exact McNemar test; Appendix~\ref{app:reconstruction-design}). The quoted two-stage design also excluded post-discharge content but had major omissions in 18 notes, compared with two for \casetoehr{}. In the agreement study, six medical students accepted 28 of 30 \casetoehr{} notes, with Krippendorff's $\alpha$ of 0.95. In the physician review of 30 notes, neither physician found a hallucination; at least one physician reported temporal leakage in four notes (both agreed on two) and a major omission in one (Appendix~\ref{app:annotation-agreement}).

\phead{Error detection and correction.}On a second sample of 50 reports, verified correction removed both major omissions and reduced notes attributing facts from a later visit to the index hospitalization from two to one (Table~\ref{tab:audit-workflow-comparison}). Two workflows without a verifier produced major misattributions in five and six notes, compared with one before and after verified correction. In the final cohort, verified correction changed 1,811 of the 4,831 benchmark notes (37.5\%; Appendix~\ref{app:audit-development}).

\subsection{Validity of Reference Labels and Judges}
\label{sec:res-labels}
Reference labels and LLM judges showed strong agreement with human review and external MIMIC-IV records. The primary annotator confirmed 45 of 50 sampled positive mortality labels, all 60 for sepsis, and 85.7--93.0\% for each organ failure. On MIMIC-IV, mortality labeling reached 99.2\% sensitivity and 100\% specificity, and acute heart failure labeling 82.8\% and 99.6\%. ICD-10-CM coding matched the billed category for all 100 entries (Appendices~\ref{app:mimic-label-check} and~\ref{app:mimic-icd-check}). The clinical-matching judge agreed with the primary annotator on 99 of 100 pairs (Appendix~\ref{app:clinical-matching}). The insight judge agreed with labels reviewed by a medical student on 94 of 100 decisions and with a physician on 46 of 53 (Cohen's $\kappa=0.73$; Appendices~\ref{sup:implication-judge-comparison} and~\ref{app:annotation-agreement}).

\subsection{Zero-Shot and Fine-Tuning Results}
\label{sec:res-forecasting}
Figure~\ref{fig:results} summarizes eight of the 21 zero-shot settings (including the best per panel), with full precision and recall in Table~\ref{tab:forecasting}. GPT-6.2 and GPT-6.3 settings had the highest F1 and LOS accuracy, and Claude settings the highest insight recall. Insight generation was evaluated only zero-shot.

\phead{Binary outcomes.}Every setting exceeded the always-positive baseline in F1 on every binary outcome evaluated (Figure~\ref{fig:results}; Tables~\ref{tab:forecasting} and~\ref{tab:zero-shot-organ}). Surgery had the highest F1 (89.0\%; baseline 72.0\% at 56\% prevalence), whereas for every other binary outcome (prevalence 0.2--4.4\%), the zero-shot settings reached at most 35.6\% (Table~\ref{tab:zero-shot-overview}).

\phead{Postoperative LOS.}The top zero-shot setting reached 19.5\% exact accuracy and 54.3\% accuracy within two days (Table~\ref{tab:zero-shot-pod}).

\phead{Discharge diagnoses.}GPT-6.2 Sol (high) predicted discharge diagnoses best, with 49.0\% micro-F1 on ICD-10-CM categories and 48.4\% with clinical matching. No zero-shot setting matched the full reference list in more than 11.9\% of notes. Requiring exact matches of normalized names yielded at most 8.8\% micro-F1 (Table~\ref{tab:zero-shot-diagnosis}).

\phead{Baselines.}TF-IDF exceeded 20 of the 21 settings on Any AOF (31.6\%, against 32.2\% for GPT-6.3 Astra (high)), all 17 evaluated on acute heart failure and acute lung injury, and 11 of 21 on sepsis. On Any AOF, acute heart failure, and acute lung injury, TF-IDF did not differ significantly from the best setting (Table~\ref{tab:paired-baselines}). Prompted LLMs have also underperformed trained models in other studies \citep{brown2025,chen2026}. At least 19 of 21 settings exceeded TF-IDF on surgery, mortality, postoperative LOS, and ICD-10-CM categories (Tables~\ref{tab:forecasting} and~\ref{tab:zero-shot-organ}; Appendix~\ref{app:baselines}).

\phead{Fine-tuning.}Fine-tuning Qwen3.5-9B, Qwen3.5-27B, and MedGemma 27B in the TF-IDF folds raised the area under the precision--recall curve (AUPRC) over zero-shot on 23 of 24 model--outcome pairs. With thresholds tuned in the training folds for six outcomes, the fine-tuned models significantly exceeded TF-IDF on 13 of 18 model--outcome pairs, by up to 16.4 points. On Any AOF, they reached 37.4--45.8\% F1, significantly above their zero-shot versions with the same thresholds (25.0--32.9\%), TF-IDF (31.6\%), and GPT-6.3 Astra (high), the best of the 21 settings (32.2\%; Table~\ref{tab:ft-vs-best}). Dx micro-F1 rose significantly for both Qwen3.5 models (+5.8 and +5.9 points) and roughly doubled for MedGemma (19.1\% to 38.5\%; Appendix~\ref{app:finetuning}).

\phead{Insight generation.}The best settings reached a hit rate of about 97\%, and Claude Opus 4.7 had the highest micro-recall, 47.3\% (Figure~\ref{fig:results}; Appendix~\ref{app:implication-full-results}). Table~\ref{tab:insight-example} illustrates recovered and missed reference insights on two cases.

\begin{table}[t]
\centering
\small
\begin{tabular}{@{}>{\raggedright\arraybackslash}p{\columnwidth}@{}}
\toprule
\textbf{(a) Generated by GPT-6.2 Sol (high).} \textit{Shewanella putrefaciens} peritonitis can occur in decompensated cirrhosis without reported/provided aquatic exposure or raw seafood consumption.\\
\midrule
\textbf{Reference (recovered).} \textit{Shewanella putrefaciens} can cause clinically significant bacterial peritonitis in patients with decompensated cirrhosis even without a history of aquatic exposure.\\
\addlinespace[2pt]
\textbf{Reference (missed).} Intestinal translocation is a possible route for \textit{S.~putrefaciens} peritonitis in decompensated cirrhosis when typical exposures are absent, given impaired intestinal barrier integrity in cirrhosis.\\
\midrule[\heavyrulewidth]
\textbf{(b) Generated by GPT-6.2 Sol (high).} Does adding adebrelimab to induction cisplatin--etoposide improve long-term disease control in locoregionally advanced nasopharyngeal small cell neuroendocrine carcinoma?\\
\midrule
\textbf{Reference (recovered).} Prospective studies with longer follow-up should determine whether induction chemotherapy plus an immune checkpoint inhibitor followed by concurrent chemoradiotherapy improves long-term survival in nasopharyngeal small cell neuroendocrine carcinoma.\\
\addlinespace[2pt]
\textbf{Reference (missed).} Whether tumor gene expression profiles correlate with response to immune checkpoint inhibitor--containing multimodal treatment in nasopharyngeal small cell neuroendocrine carcinoma remains an open research question.\\
\bottomrule
\end{tabular}
\caption{Insight generation for two notes. (a) PMC13380491, peritonitis from multidrug-resistant \textit{Shewanella putrefaciens}, an aquatic bacterium, in a man with cirrhosis and no aquatic exposure. The generated insight conveys the first reference insight but not the route of infection proposed in the second. (b) PMC13536669, an Epstein--Barr virus--positive small cell neuroendocrine carcinoma of the nasopharynx. The generated question shares the aim of the first reference insight but not of the second. Of the 21 zero-shot settings, 18 in (a) and 8 in (b) recovered the first reference insight, and none recovered the second.}
\label{tab:insight-example}
\end{table}

\subsection{Analysis}
\label{sec:analysis}
\begin{figure}[t]
\centering
\includegraphics[width=\columnwidth]{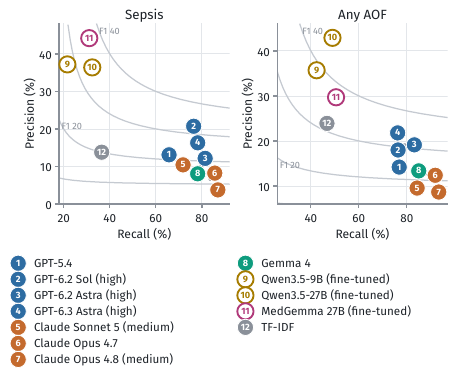}
\caption{Precision against recall (\%) on sepsis and Any AOF for the eight zero-shot settings, the fine-tuned models, and TF-IDF of Figure~\ref{fig:results}.}
\label{fig:precision-recall}
\end{figure}

\phead{Rare outcomes.}In all 21 settings, recall exceeded precision on mortality, sepsis, and Any AOF (Table~\ref{tab:forecasting}; Figure~\ref{fig:precision-recall}), and the highest-F1 setting for each organ failure showed the same pattern (Table~\ref{tab:rare-outcome-counts}). On sepsis and Any AOF, precision was at most 20.4\% and recall 62.9--93.3\%. GPT-6.3 Astra (high), for example, had 16.7\% and 20.4\% precision. Without threshold tuning, the fine-tuned models erred in the opposite direction, predicting positive on only 0.1--2.0\% of notes for mortality, sepsis, and Any AOF---less than half of each outcome's prevalence (Appendix~\ref{app:finetuning}). In a blinded LLM review of 185 false positives on which GPT-6.2 Astra (high) and GPT-6.2 Sol (high) disagreed, no reference label was wrong (Appendix~\ref{app:astra-sol-errors}).

\phead{Information stated at admission.}Under clinical matching, the 21 settings recovered 75.2--90.0\% of reference diagnoses named in the chief complaint or HPI, but only 28.8--48.3\% of diagnoses not named there (Appendix~\ref{app:named-at-admission}). With an LLM, we labeled the diagnosis errors of zero-shot and fine-tuned Qwen3.5-27B on 150 notes. Of the missed reference diagnoses, 74--80\% were first established during the stay. Fine-tuning reduced these misses and spurious entries (symptoms, background conditions, or fragments of other diagnoses), but increased predictions contradicted by the complete note (Appendix~\ref{app:finetuning}; ES Table~L.10). GPT-6.2 Sol (high) recalled 51.4\% of reference ICD-10-CM categories, compared with 35.8\% for coding the diagnoses named in the chief complaint, HPI, and past medical history (Table~\ref{tab:diagnosis-recovery}). The best setting reached 85.6\% surgery F1 on admission notes with no detected mention of a planned or completed operation (baseline 65.7\%; Appendix~\ref{app:named-at-admission}).

\phead{Temporal leakage sensitivity.}We flagged 440 notes (9.1\%) whose admission sections contain expressions that may refer to later events. Excluding them changed surgery, mortality, sepsis, and Any AOF F1 by at most 1.85 points (Appendix~\ref{app:temporal-leakage}).

\phead{Insight errors.}On 120 random notes, the 21 settings recovered 40.8--63.0\% of diagnosis insights but at most 32.8\% of mechanism, 31.7\% of prognosis, and 14.5\% of research-question insights (Table~\ref{tab:insight-types-all}). For GPT-6.2 Sol (high) and both GPT-6.2 Astra settings, 53\% of reference insights were missed by all three, 34\% were recovered by all three, and only 13\% differed (Appendix~\ref{app:insight-llm-labels}).

\phead{Insight list length.}Across the 17 settings in Table~\ref{tab:implication-list-length}, Claude settings listed 9.7--11.3 insights per note on average, compared with 5.2--6.5 for the GPT Sol, Luna, Terra, and Gemma~4 settings. On 500 random notes with lists cut to at most five insights, GPT-6 Luna and GPT-6.2 Sol (medium) ranked first and second of the 17 and Claude Opus 4.7 sixth, but most differences among the eight leading settings were not significant. With full lists, three Claude settings that listed about as many insights per note as GPT-5.4 had significantly higher recall, by 1.7--2.9 points (Appendix~\ref{app:implication-list-length}).

\section{Related Work}
\label{sec:related}

\phead{Clinical resources from case reports.}Case reports have been annotated for information extraction \citep{caufield2018,smalheiser2019,naik2024care} and retrieval-based clinical decision support \citep{zhao2023}. Diagnostic benchmarks keep the workup up to diagnosis, truncating before the final diagnosis and filtering answer mentions \citep{wu2025,perets2025cupcase,zhu2026}, and present prose \citep{wu2025} or case summaries \citep{qiu2025} rather than EHR-structured notes. Other pipelines build event timelines \citep{noroozizadeh2025pmoatts,noroozizadeh2026forecasting}, synthetic discharge notes for text-level clinical NLP tasks such as entity recognition and summarization without fixed schemas or chronological checks \citep{kweon2024}, or progress-note sequences without reported checks for later information in earlier notes \citep{hou2026clinicalmc}. We instead build an updatable knowledge base of standardized MIMIC-style single-hospitalization EHR notes with verified correction, evaluate note form alongside temporal leakage and misattribution (\S\ref{sec:res-construction}, Appendix~\ref{app:development-agreement}), and benchmark admission-time prediction and our new task of insight generation from a hospital record.

\phead{Faithfulness and chronology in clinical text.}Clinical summarization \citep{adams2021,xu2024} is evaluated for unsupported content and omissions \citep{vanveen2024,hegselmann2024,asgari2025}, checks that miss temporal leakage because the source supports leaked facts. Misattribution extends circumstance errors \citep{pagnoni2021} and contextual hallucinations \citep{asgari2025} across a patient's course. We further show unverified LLM correction increases misattribution, motivating majority-vote detection with a separate verifier (\S\ref{sec:res-construction}).

\phead{Outcome prediction from clinical notes.}MIMIC-based benchmarks use credentialed, mostly routine records and target coded discharge diagnoses \citep{vanaken2021,rohr2024,grundmann2026}, procedures, LOS, or mortality, which \citet{rohr2024} dropped after admission notes revealed deaths. EarlyDx scores free-text emergency-department diagnoses with an LLM judge \citep{li2026earlydx}. In contrast, \edgecase{} provides a public, updatable EHR-style benchmark of anomalous post-cutoff stays, validated externally on MIMIC-IV (\S\ref{sec:res-labels}). It combines coded and clinically matched free-text diagnoses with rare complications (sepsis, four acute organ failures) and postoperative LOS \citep{chung2024periop}, separates prediction from admission-named diagnoses (\S\ref{sec:analysis}), and evaluates zero-shot and fine-tuned LLMs.

\phead{Hypothesis and insight generation.}Hypothesis-generation work conditions on a research problem, literature, or full paper \citep{wang2024,qi2024,kumar2025}, and data-driven discovery benchmarks pair multi-record datasets with a predefined goal \citep{majumder2025discoverybench}. Clinical case-report benchmarks score reasoning steps toward diagnosis or treatment \citep{wu2025,qiu2025}. Our task instead evaluates single-case scientific discovery grounded in one patient's EHR-style record, without literature, cohort data, or cues to what is unusual, requiring models to recognize anomalies and recover clinician-authored lessons, mechanistic hypotheses, and research questions.

\section{Conclusion}
\label{sec:conclusion}

We introduced \edgecase{}, a public knowledge base of anomalous post-cutoff stays, \casetoehr{}, a pipeline that reduces temporal leakage and misattribution, and \textit{insight generation}, a new single-case discovery task from one hospital record without anomaly cues. Across 15 LLMs, zero-shot precision on sepsis and acute organ failure is $\le 20.4\%$, diagnosis recall relies heavily on conditions named at admission, and models miss over half of authors' insights---especially mechanisms and research questions. Fine-tuning open LLMs improves prediction and beats zero-shot prompting on acute organ failure. Continually updated with new reports, \edgecase{} supports AI at the edge of medical understanding. Finally, an exciting direction for future work is to extend single-case discovery to other anomalous data points across the sciences.

\nocite{ards2012,bachmann2025,lee2011,ncbo_aki,nlm2026mesh,nlm_map}

\bibliography{refs1}

\begin{thebibliography}{65}
\providecommand{\natexlab}[1]{#1}

\bibitem[{Adams et~al.(2021)Adams, Alsentzer, Ketenci, Zucker, and
  Elhadad}]{adams2021}
Griffin Adams, Emily Alsentzer, Mert Ketenci, Jason Zucker, and No{\'e}mie
  Elhadad. 2021.
\newblock What's in a summary? {L}aying the groundwork for advances in
  hospital-course summarization.
\newblock In \emph{Proceedings of the 2021 Conference of the North American
  Chapter of the Association for Computational Linguistics: Human Language
  Technologies}, pages 4794--4811.

\bibitem[{Allers et~al.(2011)Allers, H{\"u}tter, Hofmann, Loddenkemper, Rieger,
  Thiel, and Schneider}]{allers2011}
Kristina Allers, Gero H{\"u}tter, J{\"o}rg Hofmann, Christoph Loddenkemper,
  Kathrin Rieger, Eckhard Thiel, and Thomas Schneider. 2011.
\newblock Evidence for the cure of {HIV} infection by
  {CCR5}{$\Delta$}32/{$\Delta$}32 stem cell transplantation.
\newblock \emph{Blood}, 117(10):2791--2799.

\bibitem[{{ARDS Definition Task Force}(2012)}]{ards2012}
{ARDS Definition Task Force}. 2012.
\newblock Acute respiratory distress syndrome: The {B}erlin definition.
\newblock \emph{JAMA}, 307(23):2526--2533.

\bibitem[{Asgari et~al.(2025)Asgari, Monta{\~n}a-Brown, Dubois, Khalil,
  Balloch, Au~Yeung, and Pimenta}]{asgari2025}
Elham Asgari, Nina Monta{\~n}a-Brown, Magda Dubois, Saleh Khalil, Jasmine
  Balloch, Joshua Au~Yeung, and Dominic Pimenta. 2025.
\newblock A framework to assess clinical safety and hallucination rates of
  {LLMs} for medical text summarisation.
\newblock \emph{npj Digital Medicine}, 8(1):274.

\bibitem[{Bachmann(2025)}]{bachmann2025}
Max Bachmann. 2025.
\newblock {RapidFuzz}.
\newblock Version 3.14.3.

\bibitem[{Bedi et~al.(2025{\natexlab{a}})Bedi, Liu, Orr-Ewing, Dash, Koyejo,
  Callahan et~al.}]{bedi2025}
Suhana Bedi, Yutong Liu, Lucy Orr-Ewing, Dev Dash, Sanmi Koyejo, Alison
  Callahan, et~al. 2025{\natexlab{a}}.
\newblock \href {https://doi.org/10.1001/jama.2024.21700} {Testing and
  evaluation of health care applications of large language models: A systematic
  review}.
\newblock \emph{JAMA}, 333(4):319--328.

\bibitem[{Bedi et~al.(2025{\natexlab{b}})}]{bedi2025medhelm}
Suhana Bedi et~al. 2025{\natexlab{b}}.
\newblock {MedHELM}: Holistic evaluation of large language models for medical
  tasks.
\newblock Preprint, arXiv:2505.23802.

\bibitem[{Brown et~al.(2025)Brown, Yan, Li, Zhang, Collins, Chen, Clayton,
  Kantarcioglu, Vorobeychik, and Malin}]{brown2025}
Katherine~E. Brown, Chao Yan, Zhuohang Li, Xinmeng Zhang, Benjamin~X. Collins,
  You Chen, Ellen~Wright Clayton, Murat Kantarcioglu, Yevgeniy Vorobeychik, and
  Bradley~A. Malin. 2025.
\newblock Large language models are less effective at clinical prediction tasks
  than locally trained machine learning models.
\newblock \emph{Journal of the American Medical Informatics Association},
  32(5):811--822.

\bibitem[{Caufield et~al.(2018)Caufield, Zhou, Garlid, Setty, Liem, Cao, Lee,
  Murali, Spendlove, Wang, Zhang, Sun, Bui, Hermjakob, Watson, and
  Ping}]{caufield2018}
J.~Harry Caufield, Yijiang Zhou, Anders~O. Garlid, Shaun~P. Setty, David~A.
  Liem, Quan Cao, Jessica~M. Lee, Sanjana Murali, Sarah Spendlove, Wei Wang,
  Li~Zhang, Yizhou Sun, Alex Bui, Henning Hermjakob, Karol~E. Watson, and
  Peipei Ping. 2018.
\newblock A reference set of curated biomedical data and metadata from clinical
  case reports.
\newblock \emph{Scientific Data}, 5:180258.

\bibitem[{{Centers for Disease Control}(1981)}]{cdc1981}
{Centers for Disease Control}. 1981.
\newblock Pneumocystis pneumonia---{Los Angeles}.
\newblock \emph{Morbidity and Mortality Weekly Report}, 30(21):250--252.

\bibitem[{Chen et~al.(2026)Chen, Yu, Chen, Liu, Wan, Zhou, Luo, Zhang,
  Bitterman, Wang, and Shu}]{chen2026}
Canyu Chen, Jian Yu, Shan Chen, Che Liu, Zhongwei Wan, Shuang Zhou, Yuan Luo,
  Rui Zhang, Danielle~S. Bitterman, Fei Wang, and Kai Shu. 2026.
\newblock {ClinicalBench}: Can {LLMs} beat traditional {ML} models in clinical
  prediction?
\newblock In \emph{Proceedings of the 32nd ACM SIGKDD Conference on Knowledge
  Discovery and Data Mining V.2}.

\bibitem[{Chung et~al.(2024)}]{chung2024periop}
Philip Chung et~al. 2024.
\newblock \href {https://arxiv.org/abs/2401.01620} {Large language model
  capabilities in perioperative risk prediction and prognostication}.
\newblock \emph{Preprint}, arXiv:2401.01620.

\bibitem[{Darden(1991)}]{darden1991}
Lindley Darden. 1991.
\newblock \emph{Theory Change in Science: Strategies from {M}endelian
  Genetics}.
\newblock Oxford University Press, New York.

\bibitem[{Gagnier et~al.(2013)Gagnier, Kienle, Altman, Moher, Sox, Riley, and
  {CARE Group}}]{gagnier2013}
Joel~J. Gagnier, Gunver Kienle, Douglas~G. Altman, David Moher, Harold Sox,
  David Riley, and {CARE Group}. 2013.
\newblock \href {https://doi.org/10.1186/1752-1947-7-223} {The {CARE}
  guidelines: Consensus-based clinical case reporting guideline development}.
\newblock \emph{Journal of Medical Case Reports}, 7:223.

\bibitem[{Grundmann et~al.(2026)Grundmann, Frick, Fast, Steffek, Gers, Nejdl,
  and L{\"o}ser}]{grundmann2026}
Paul Grundmann, Jan Frick, Dennis Fast, Thomas Steffek, Felix Gers, Wolfgang
  Nejdl, and Alexander L{\"o}ser. 2026.
\newblock {CliniBench}: A clinical outcome prediction benchmark for generative
  and encoder-based language models.
\newblock In \emph{Proceedings of the 19th Conference of the European Chapter
  of the Association for Computational Linguistics (Volume 1: Long Papers)},
  pages 5360--5378, Rabat, Morocco. Association for Computational Linguistics.

\bibitem[{Hanson(1958)}]{hanson1958}
Norwood~Russell Hanson. 1958.
\newblock \emph{Patterns of Discovery: An Inquiry into the Conceptual
  Foundations of Science}.
\newblock Cambridge University Press, Cambridge.

\bibitem[{Hegselmann et~al.(2024)Hegselmann, Shen, Gierse, Agrawal, Sontag, and
  Jiang}]{hegselmann2024}
Stefan Hegselmann, Zejiang Shen, Florian Gierse, Monica Agrawal, David Sontag,
  and Xiaoyi Jiang. 2024.
\newblock A data-centric approach to generate faithful and high quality patient
  summaries with large language models.
\newblock In \emph{Proceedings of the Fifth Conference on Health, Inference,
  and Learning}, volume 248 of \emph{Proceedings of Machine Learning Research},
  pages 339--379.

\bibitem[{Hou et~al.(2026)Hou, Zhu, Huai, Yu, Fan, Wang, and
  Ruan}]{hou2026clinicalmc}
Ruihui Hou, Siyi Zhu, Ziyue Huai, Guangya Yu, Yongqi Fan, Chunming Wang, and
  Tong Ruan. 2026.
\newblock {ClinicalMC}: A benchmark for multi-course clinical decision-making
  with large language models.
\newblock Preprint, arXiv:2606.03157.

\bibitem[{Hu et~al.(2022)Hu, Shen, Wallis, Allen-Zhu, Li, Wang, Wang, and
  Chen}]{hu2022lora}
Edward~J. Hu, Yelong Shen, Phillip Wallis, Zeyuan Allen-Zhu, Yuanzhi Li, Shean
  Wang, Lu~Wang, and Weizhu Chen. 2022.
\newblock {LoRA}: Low-rank adaptation of large language models.
\newblock In \emph{International Conference on Learning Representations}.

\bibitem[{H{\"u}tter et~al.(2009)H{\"u}tter, Nowak, Mossner, Ganepola,
  M{\"u}ssig, Allers, Schneider, Hofmann, K{\"u}cherer, Blau, Blau, Hofmann,
  and Thiel}]{hutter2009}
Gero H{\"u}tter, Daniel Nowak, Maximilian Mossner, Susanne Ganepola, Arne
  M{\"u}ssig, Kristina Allers, Thomas Schneider, J{\"o}rg Hofmann, Claudia
  K{\"u}cherer, Olga Blau, Igor~W. Blau, Wolf~K. Hofmann, and Eckhard Thiel.
  2009.
\newblock Long-term control of {HIV} by {CCR5} {Delta32/Delta32} stem-cell
  transplantation.
\newblock \emph{New England Journal of Medicine}, 360(7):692--698.

\bibitem[{Johnson et~al.(2023{\natexlab{a}})Johnson, Bulgarelli, Pollard,
  Horng, Celi, and Mark}]{johnson2023mimiciv}
Alistair Johnson, Lucas Bulgarelli, Tom Pollard, Steven Horng, Leo~Anthony
  Celi, and Roger Mark. 2023{\natexlab{a}}.
\newblock {MIMIC-IV}.
\newblock Version 2.2. PhysioNet.

\bibitem[{Johnson et~al.(2023{\natexlab{b}})Johnson, Pollard, Horng, Celi, and
  Mark}]{johnson2023note}
Alistair Johnson, Tom Pollard, Steven Horng, Leo~Anthony Celi, and Roger Mark.
  2023{\natexlab{b}}.
\newblock {MIMIC-IV-Note}: Deidentified free-text clinical notes.
\newblock Version 2.2. PhysioNet.

\bibitem[{Johnson et~al.(2023{\natexlab{c}})Johnson, Bulgarelli, Shen, Gayles,
  Shammout, Horng, Pollard, Hao, Moody, Gow, Lehman, Celi, and
  Mark}]{johnson2023sd}
Alistair E.~W. Johnson, Lucas Bulgarelli, Lu~Shen, Alvin Gayles, Ayad Shammout,
  Steven Horng, Tom~J. Pollard, Sicheng Hao, Benjamin Moody, Brian Gow,
  Li-wei~H. Lehman, Leo~A. Celi, and Roger~G. Mark. 2023{\natexlab{c}}.
\newblock {MIMIC-IV}, a freely accessible electronic health record dataset.
\newblock \emph{Scientific Data}, 10:1.

\bibitem[{Johnson et~al.(2016)Johnson, Pollard, Shen, Lehman, Feng, Ghassemi,
  Moody, Szolovits, Celi, and Mark}]{johnson2016}
Alistair E.~W. Johnson, Tom~J. Pollard, Lu~Shen, Li-wei~H. Lehman, Mengling
  Feng, Mohammad Ghassemi, Benjamin Moody, Peter Szolovits, Leo~Anthony Celi,
  and Roger~G. Mark. 2016.
\newblock {MIMIC-III}, a freely accessible critical care database.
\newblock \emph{Scientific Data}, 3:160035.

\bibitem[{Kuhn(1962)}]{kuhn1962}
Thomas~S. Kuhn. 1962.
\newblock \emph{The Structure of Scientific Revolutions}.
\newblock University of Chicago Press, Chicago.

\bibitem[{Kumar et~al.(2025)Kumar, Ghosal, Goyal, and Ekbal}]{kumar2025}
Sandeep Kumar, Tirthankar Ghosal, Vinayak Goyal, and Asif Ekbal. 2025.
\newblock Can large language models unlock novel scientific research ideas?
\newblock In \emph{Proceedings of the 2025 Conference on Empirical Methods in
  Natural Language Processing}, pages 33563--33587, Suzhou, China. Association
  for Computational Linguistics.

\bibitem[{Kweon et~al.(2024)Kweon, Kim, Kim, Im, Cho, Bae, Oh, Lee, Moon, You,
  Baek, Han, Jung, Jo, and Choi}]{kweon2024}
Sunjun Kweon, Junu Kim, Jiyoun Kim, Sujeong Im, Eunbyeol Cho, Seongsu Bae,
  Jungwoo Oh, Gyubok Lee, Jong~Hak Moon, Seng~Chan You, Seungjin Baek,
  Chang~Hoon Han, Yoon~Bin Jung, Yohan Jo, and Edward Choi. 2024.
\newblock Publicly shareable clinical large language model built on synthetic
  clinical notes.
\newblock In \emph{Findings of the Association for Computational Linguistics:
  ACL 2024}, pages 5148--5168.

\bibitem[{Kwon et~al.(2023)Kwon, Li, Zhuang, Sheng, Zheng, Yu, Gonzalez, Zhang,
  and Stoica}]{kwon2023vllm}
Woosuk Kwon, Zhuohan Li, Siyuan Zhuang, Ying Sheng, Lianmin Zheng, Cody~Hao Yu,
  Joseph~E. Gonzalez, Hao Zhang, and Ion Stoica. 2023.
\newblock Efficient memory management for large language model serving with
  {PagedAttention}.
\newblock In \emph{Proceedings of the 29th Symposium on Operating Systems
  Principles}, pages 611--626.

\bibitem[{L{\'e}aut{\'e}-Labr{\`e}ze et~al.(2008)L{\'e}aut{\'e}-Labr{\`e}ze,
  Dumas de~la Roque, Hubiche, Boralevi, Thambo, and
  Ta{\"i}eb}]{leautelabreze2008}
Christine L{\'e}aut{\'e}-Labr{\`e}ze, Eric Dumas de~la Roque, Thomas Hubiche,
  Franck Boralevi, Jean-Beno{\^i}t Thambo, and Alain Ta{\"i}eb. 2008.
\newblock Propranolol for severe hemangiomas of infancy.
\newblock \emph{New England Journal of Medicine}, 358(24):2649--2651.

\bibitem[{Lee et~al.(2020)Lee, Yetisgen, Vanderwende, and Horvitz}]{lee2020}
Dae~Hyun Lee, Meliha Yetisgen, Lucy Vanderwende, and Eric Horvitz. 2020.
\newblock Predicting severe clinical events by learning about life-saving
  actions and outcomes using distant supervision.
\newblock \emph{Journal of Biomedical Informatics}, 107:103425.

\bibitem[{Lee et~al.(2011)Lee, Larson, and Stravitz}]{lee2011}
William~M. Lee, Anne~M. Larson, and R.~Todd Stravitz. 2011.
\newblock The management of acute liver failure: Update 2011.
\newblock Technical report, American Association for the Study of Liver
  Diseases.

\bibitem[{Li et~al.(2026)Li, Guo, Fang, Yang, Liu, Song, Lu, and
  Dou}]{li2026earlydx}
Jiahui Li, Yutong Guo, Ruili Fang, Nan Yang, Zishuai Liu, Wenzhan Song, Jin Lu,
  and Fei Dou. 2026.
\newblock \href {https://arxiv.org/abs/2607.28788} {{EarlyDx}: An
  admission-anchored benchmark for open-ended generation of evidence-supported
  {ED}-encounter diagnoses}.
\newblock \emph{Preprint}, arXiv:2607.28788.

\bibitem[{Liu et~al.(2021)Liu, Shareghi, Meng, Basaldella, and
  Collier}]{liu2021sapbert}
Fangyu Liu, Ehsan Shareghi, Zaiqiao Meng, Marco Basaldella, and Nigel Collier.
  2021.
\newblock \href {https://doi.org/10.18653/v1/2021.naacl-main.334}
  {Self-alignment pretraining for biomedical entity representations}.
\newblock In \emph{Proceedings of the 2021 Conference of the North American
  Chapter of the Association for Computational Linguistics: Human Language
  Technologies}, pages 4228--4238. Association for Computational Linguistics.

\bibitem[{Majumder et~al.(2025)Majumder, Surana, Agarwal, Dalvi~Mishra, Meena,
  Prakhar, Vora, Khot, Sabharwal, and Clark}]{majumder2025discoverybench}
Bodhisattwa~Prasad Majumder, Harshit Surana, Dhruv Agarwal, Bhavana
  Dalvi~Mishra, Abhijeetsingh Meena, Aryan Prakhar, Tirth Vora, Tushar Khot,
  Ashish Sabharwal, and Peter Clark. 2025.
\newblock {DiscoveryBench}: Towards data-driven discovery with large language
  models.
\newblock In \emph{The Thirteenth International Conference on Learning
  Representations}.

\bibitem[{Naik et~al.(2024)Naik, Kuehl, Bransom, Downey, and
  Hope}]{naik2024care}
Aakanksha Naik, Bailey Kuehl, Erin Bransom, Doug Downey, and Tom Hope. 2024.
\newblock \href {https://doi.org/10.18653/v1/2024.findings-naacl.285} {{CARE}:
  Extracting experimental findings from clinical literature}.
\newblock In \emph{Findings of the Association for Computational Linguistics:
  NAACL 2024}, pages 4580--4596, Mexico City, Mexico. Association for
  Computational Linguistics.

\bibitem[{{National Center for Biomedical Ontology}(n.d.)}]{ncbo_aki}
{National Center for Biomedical Ontology}. n.d.
\newblock Acute kidney injury (concept 14669001).
\newblock BioPortal, SNOMED CT US Edition.

\bibitem[{{National Library of Medicine}(2012)}]{nlm2012}
{National Library of Medicine}. 2012.
\newblock {I-MAGIC} implementation guide.
\newblock Version 1.02.

\bibitem[{{National Library of Medicine}(2026{\natexlab{a}})}]{nlm2026pmc}
{National Library of Medicine}. 2026{\natexlab{a}}.
\newblock {PMC} open access subset.

\bibitem[{{National Library of Medicine}(2026{\natexlab{b}})}]{nlm2026mesh}
{National Library of Medicine}. 2026{\natexlab{b}}.
\newblock Release of 2026 {MeSH} {XML}, {RDF} datasets.

\bibitem[{{National Library of Medicine}(n.d.)}]{nlm_map}
{National Library of Medicine}. n.d.
\newblock {SNOMED CT} to {ICD-10-CM} map.

\bibitem[{Nissen and Wynn(2014)}]{nissen2014}
Trygve Nissen and Rolf Wynn. 2014.
\newblock \href {https://doi.org/10.1186/1756-0500-7-264} {The clinical case
  report: A review of its merits and limitations}.
\newblock \emph{BMC Research Notes}, 7:264.

\bibitem[{Nori et~al.(2026)Nori, Daswani, Kelly, Lundberg, Ribeiro, Wilson,
  Liu, Sounderajah, Carlson, Lungren, Gross, Hames, Suleyman, King, and
  Horvitz}]{nori2026}
Harsha Nori, Mayank Daswani, Christopher Kelly, Scott Lundberg, Marco~Tulio
  Ribeiro, Marc Wilson, Xiaoxuan Liu, Viknesh Sounderajah, Jonathan~M. Carlson,
  Matthew~P. Lungren, Bay Gross, Peter Hames, Mustafa Suleyman, Dominic King,
  and Eric Horvitz. 2026.
\newblock Sequential diagnosis with language models.
\newblock \emph{Science}, 394(6822):423--428.

\bibitem[{Noroozizadeh et~al.(2025)Noroozizadeh, Kumar, Chen, and
  Weiss}]{noroozizadeh2025pmoatts}
Shahriar Noroozizadeh, Sayantan Kumar, George~H. Chen, and Jeremy~C. Weiss.
  2025.
\newblock \href {https://arxiv.org/abs/2505.20323} {{PMOA-TTS}: Introducing the
  {PubMed} open access textual times series corpus}.
\newblock \emph{Preprint}, arXiv:2505.20323.

\bibitem[{Noroozizadeh et~al.(2026)Noroozizadeh, Kumar, and
  Weiss}]{noroozizadeh2026forecasting}
Shahriar Noroozizadeh, Sayantan Kumar, and Jeremy~C. Weiss. 2026.
\newblock \href {https://doi.org/10.1609/aaai.v40i46.41255} {Forecasting
  clinical risk from textual time series: Structuring narratives for temporal
  {AI} in healthcare}.
\newblock In \emph{Proceedings of the AAAI Conference on Artificial
  Intelligence}, volume~40, pages 39080--39088.

\bibitem[{Pagnoni et~al.(2021)Pagnoni, Balachandran, and
  Tsvetkov}]{pagnoni2021}
Artidoro Pagnoni, Vidhisha Balachandran, and Yulia Tsvetkov. 2021.
\newblock \href {https://doi.org/10.18653/v1/2021.naacl-main.383}
  {Understanding factuality in abstractive summarization with {FRANK}: A
  benchmark for factuality metrics}.
\newblock In \emph{Proceedings of the 2021 Conference of the North American
  Chapter of the Association for Computational Linguistics: Human Language
  Technologies}, pages 4812--4829, Online. Association for Computational
  Linguistics.

\bibitem[{Peirce(1934)}]{peirce1934}
Charles~Sanders Peirce. 1934.
\newblock \emph{Collected Papers of Charles Sanders Peirce, Volume {V}:
  Pragmatism and Pragmaticism}.
\newblock Harvard University Press, Cambridge, MA.
\newblock Edited by Charles Hartshorne and Paul Weiss.

\bibitem[{Perets et~al.(2025)Perets, Ben~Shoham, Grinberg, and
  Rappoport}]{perets2025cupcase}
Oriel Perets, Ofir Ben~Shoham, Nir Grinberg, and Nadav Rappoport. 2025.
\newblock \href {https://doi.org/10.1609/aaai.v39i27.35050} {{CUPCase}:
  Clinically uncommon patient cases and diagnoses dataset}.
\newblock In \emph{Proceedings of the AAAI Conference on Artificial
  Intelligence}, volume~39, pages 28293--28301.

\bibitem[{Qi et~al.(2024)Qi, Zhang, Tian, Li, Chen, Zeng, Hua, Hu, and
  Zhou}]{qi2024}
Biqing Qi, Kaiyan Zhang, Kai Tian, Haoxiang Li, Zhang-Ren Chen, Sihang Zeng,
  Ermo Hua, Jin-Fang Hu, and Bowen Zhou. 2024.
\newblock Large language models as biomedical hypothesis generators: A
  comprehensive evaluation.
\newblock In \emph{First Conference on Language Modeling}.

\bibitem[{Qiu et~al.(2025)Qiu, Wu, Liu, Fan, Zhao, Chen, Gu, Peng, Zhang, Wang,
  and Xie}]{qiu2025}
Pengcheng Qiu, Chaoyi Wu, Shuyu Liu, Yanjie Fan, Weike Zhao, Zhuoxia Chen,
  Hongfei Gu, Chuanjin Peng, Ya~Zhang, Yanfeng Wang, and Weidi Xie. 2025.
\newblock Quantifying the reasoning abilities of {LLMs} on clinical cases.
\newblock \emph{Nature Communications}, 16:9799.

\bibitem[{Reyna et~al.(2020)Reyna, Josef, Jeter, Shashikumar, Westover, Nemati,
  Clifford, and Sharma}]{reyna2020}
Matthew~A. Reyna, Christopher~S. Josef, Russell Jeter, Supreeth~P. Shashikumar,
  M.~Brandon Westover, Shamim Nemati, Gari~D. Clifford, and Ashish Sharma.
  2020.
\newblock Early prediction of sepsis from clinical data: The
  {PhysioNet}/computing in cardiology challenge 2019.
\newblock \emph{Critical Care Medicine}, 48(2):210--217.

\bibitem[{R{\"o}hr et~al.(2024)R{\"o}hr, Figueroa, Papaioannou, Fallon,
  Bressem, Nejdl, and L{\"o}ser}]{rohr2024}
Tom R{\"o}hr, Alexei Figueroa, Jens-Michalis Papaioannou, Conor Fallon, Keno
  Bressem, Wolfgang Nejdl, and Alexander L{\"o}ser. 2024.
\newblock Revisiting clinical outcome prediction for {MIMIC-IV}.
\newblock In \emph{Proceedings of the 6th Clinical Natural Language Processing
  Workshop}, pages 208--217.

\bibitem[{Singer et~al.(2016)Singer, Deutschman, Seymour, Shankar-Hari, Annane,
  Bauer, Bellomo, Bernard, Chiche, Coopersmith, Hotchkiss, Levy, Marshall,
  Martin, Opal, Rubenfeld, van~der Poll, Vincent, and Angus}]{singer2016}
Mervyn Singer, Clifford~S. Deutschman, Christopher~Warren Seymour, Manu
  Shankar-Hari, Djillali Annane, Michael Bauer, Rinaldo Bellomo, Gordon~R.
  Bernard, Jean-Daniel Chiche, Craig~M. Coopersmith, Richard~S. Hotchkiss,
  Mitchell~M. Levy, John~C. Marshall, Greg~S. Martin, Steven~M. Opal, Gordon~D.
  Rubenfeld, Tom van~der Poll, Jean-Louis Vincent, and Derek~C. Angus. 2016.
\newblock The third international consensus definitions for sepsis and septic
  shock ({Sepsis-3}).
\newblock \emph{JAMA}, 315(8):801--810.

\bibitem[{Smalheiser et~al.(2019)Smalheiser, Luo, Addepalli, and
  Cui}]{smalheiser2019}
Neil~R. Smalheiser, Mengqi Luo, Sidharth Addepalli, and Xiaokai Cui. 2019.
\newblock A manual corpus of annotated main findings of clinical case reports.
\newblock \emph{Database}, 2019:bay143.

\bibitem[{van Aken et~al.(2021)van Aken, Papaioannou, Mayrdorfer, Budde, Gers,
  and Loeser}]{vanaken2021}
Betty van Aken, Jens-Michalis Papaioannou, Manuel Mayrdorfer, Klemens Budde,
  Felix Gers, and Alexander Loeser. 2021.
\newblock Clinical outcome prediction from admission notes using
  self-supervised knowledge integration.
\newblock In \emph{Proceedings of the 16th Conference of the European Chapter
  of the Association for Computational Linguistics: Main Volume}, pages
  881--893.

\bibitem[{Van~Veen et~al.(2024)Van~Veen, Van~Uden, Blankemeier, Delbrouck,
  Aali, Bluethgen, Pareek, Polacin, Reis, Seehofnerov{\'a}, Rohatgi, Hosamani,
  Collins, Ahuja, Langlotz, Hom, Gatidis, Pauly, and Chaudhari}]{vanveen2024}
Dave Van~Veen, Cara Van~Uden, Louis Blankemeier, Jean-Benoit Delbrouck, Asad
  Aali, Christian Bluethgen, Anuj Pareek, Malgorzata Polacin, Eduardo~Pontes
  Reis, Anna Seehofnerov{\'a}, Nidhi Rohatgi, Poonam Hosamani, William Collins,
  Neera Ahuja, Curtis~P. Langlotz, Jason Hom, Sergios Gatidis, John Pauly, and
  Akshay~S. Chaudhari. 2024.
\newblock Adapted large language models can outperform medical experts in
  clinical text summarization.
\newblock \emph{Nature Medicine}, 30(4):1134--1142.

\bibitem[{Vandenbroucke(2001)}]{vandenbroucke2001}
Jan~P. Vandenbroucke. 2001.
\newblock \href {https://doi.org/10.7326/0003-4819-134-4-200102200-00017} {In
  defense of case reports and case series}.
\newblock \emph{Annals of Internal Medicine}, 134(4):330--334.

\bibitem[{Wang et~al.(2024)Wang, Downey, Ji, and Hope}]{wang2024}
Qingyun Wang, Doug Downey, Heng Ji, and Tom Hope. 2024.
\newblock {SciMON}: Scientific inspiration machines optimized for novelty.
\newblock In \emph{Proceedings of the 62nd Annual Meeting of the Association
  for Computational Linguistics (Volume 1: Long Papers)}, pages 279--299.

\bibitem[{Wang et~al.(2023)Wang, Wei, Schuurmans, Le, Chi, Narang, Chowdhery,
  and Zhou}]{wang2023selfconsistency}
Xuezhi Wang, Jason Wei, Dale Schuurmans, Quoc Le, Ed~Chi, Sharan Narang,
  Aakanksha Chowdhery, and Denny Zhou. 2023.
\newblock \href {https://arxiv.org/abs/2203.11171} {Self-consistency improves
  chain of thought reasoning in language models}.
\newblock In \emph{The Eleventh International Conference on Learning
  Representations}.

\bibitem[{Wang et~al.(2026)Wang, Song, Zhu, Zhang, Yu, Chen, Song, Wang, Wu,
  Dai, Zhang, Wang, Ye, and Zhang}]{wang2026}
Yidong Wang, Yunze Song, Tingyuan Zhu, Xuanwang Zhang, Zhuohao Yu, Hao Chen,
  Chiyu Song, Qiufeng Wang, Zhen Wu, Xinyu Dai, Yue Zhang, Cunxiang Wang, Wei
  Ye, and Shikun Zhang. 2026.
\newblock {TrustJudge}: Inconsistencies of {LLM}-as-a-judge and how to
  alleviate them.
\newblock In \emph{The Fourteenth International Conference on Learning
  Representations}.

\bibitem[{White et~al.(2025)White, Dooley, Roberts, Pal, Feuer, Jain,
  Shwartz-Ziv, Jain, Saifullah, Dey, Shubh-Agrawal, Sandha, Naidu, Hegde,
  LeCun, Goldstein, Neiswanger, and Goldblum}]{white2025}
Colin White, Samuel Dooley, Manley Roberts, Arka Pal, Benjamin Feuer,
  Siddhartha Jain, Ravid Shwartz-Ziv, Neel Jain, Khalid Saifullah, Sreemanti
  Dey, Shubh-Agrawal, Sandeep Sandha, Siddartha Naidu, Chinmay Hegde, Yann
  LeCun, Tom Goldstein, Willie Neiswanger, and Micah Goldblum. 2025.
\newblock {LiveBench}: A challenging, contamination-limited {LLM} benchmark.
\newblock In \emph{The Thirteenth International Conference on Learning
  Representations}.

\bibitem[{Wu et~al.(2025)Wu, Wu, Thapa, Wei, Zhang, Suresh, Tao, Sun, Lozano,
  and Zou}]{wu2025}
Kevin Wu, Eric Wu, Rahul Thapa, Kevin Wei, Angela Zhang, Arvind Suresh,
  Jacqueline~J. Tao, Min~Woo Sun, Alejandro Lozano, and James Zou. 2025.
\newblock {MedCaseReasoning}: Evaluating and learning diagnostic reasoning from
  clinical case reports.
\newblock Preprint, arXiv:2505.11733v2.

\bibitem[{Xu et~al.(2024)Xu, Chen, Johnston, Blankemeier, Varma, Hom, Collins,
  Modi, Lloyd, Hopkins, Langlotz, and Delbrouck}]{xu2024}
Justin Xu, Zhihong Chen, Andrew Johnston, Louis Blankemeier, Maya Varma, Jason
  Hom, William~J. Collins, Ankit Modi, Robert Lloyd, Benjamin Hopkins,
  Curtis~P. Langlotz, and Jean-Benoit Delbrouck. 2024.
\newblock Overview of the first shared task on clinical text generation:
  {RRG24} and ``{Discharge Me!}''.
\newblock In \emph{Proceedings of the 23rd Workshop on Biomedical Natural
  Language Processing}, pages 85--98.

\bibitem[{Zhao et~al.(2023{\natexlab{a}})Zhao, Gu, Varma, Luo, Huang, Xu,
  Wright, Shojanazeri, Ott, Shleifer, Desmaison, Balioglu, Damania, Nguyen,
  Chauhan, Hao, Mathews, and Li}]{zhao2023fsdp}
Yanli Zhao, Andrew Gu, Rohan Varma, Liang Luo, Chien-Chin Huang, Min Xu, Less
  Wright, Hamid Shojanazeri, Myle Ott, Sam Shleifer, Alban Desmaison, Can
  Balioglu, Pritam Damania, Bernard Nguyen, Geeta Chauhan, Yuchen Hao, Ajit
  Mathews, and Shen Li. 2023{\natexlab{a}}.
\newblock {PyTorch FSDP}: Experiences on scaling fully sharded data parallel.
\newblock \emph{Proceedings of the VLDB Endowment}, 16(12):3848--3860.

\bibitem[{Zhao et~al.(2023{\natexlab{b}})Zhao, Jin, Chen, Peng, and
  Yu}]{zhao2023}
Zhengyun Zhao, Qiao Jin, Fangyuan Chen, Tuorui Peng, and Sheng Yu.
  2023{\natexlab{b}}.
\newblock A large-scale dataset of patient summaries for retrieval-based
  clinical decision support systems.
\newblock \emph{Scientific Data}, 10:909.

\bibitem[{Zhu et~al.(2026)Zhu, Huang, Mu, Huang, Nie, Liu, Zhang, Liu, and
  Zhang}]{zhu2026}
Yakun Zhu, Zhongzhen Huang, Linjie Mu, Yutong Huang, Wei Nie, Jiaji Liu,
  Shaoting Zhang, Pengfei Liu, and Xiaofan Zhang. 2026.
\newblock {DiagnosisArena}: Benchmarking diagnostic reasoning for large
  language models.
\newblock In \emph{Findings of the Association for Computational Linguistics:
  ACL 2026}, pages 3074--3098.

\end{thebibliography}

\raggedbottom
\ifdefined\nolinenumbers\nolinenumbers\fi
\appendix
\counterwithin{table}{section}
\counterwithin{figure}{section}
\setcounter{dbltopnumber}{3}\renewcommand{\dbltopfraction}{0.85}
\setlength{\intextsep}{7pt plus 2pt minus 1pt}
\noindent The software archive contains the prompt files and an extended supplement (ES), which gives every prompt, the earlier and alternative designs, and the full per-setting tables. References such as ES~Q.1 point to its sections.

\section{Case report preparation and reconstruction}\label{sup:construction-details}
\label{app:construction}
\phead{Collection and filtering.}Full-text XML came from the PubMed Central Open Access Subset, restricted to non-embargoed articles under CC BY-NC, CC BY-NC-SA, or CC BY-NC-ND licenses. PMC metadata identified the published open-access version. MD5 checksums were verified when available. We deduplicated articles by PMC identifier and used the earliest verified print or electronic publication date. Metadata filtering kept articles whose XML \texttt{article-type} value is \texttt{case-report}. Of the 5,325 reports kept by the LLM-based full-text filter, 27 had no clinical narrative after heading-based cleaning (Appendix~\ref{app:screening}). Of the remaining 5,298, hospitalization selection rejected 64 reports that lacked a single patient or an identifiable hospitalization or visit. Error detection excluded 373 notes with three or more flagged sections and left 23 notes unresolved because too few detector outputs were valid. After the exclusion of seven notes that lacked complete reference diagnosis codes, 4,831 notes remained.

The primary annotator (Appendix~\ref{app:annotation-agreement}) compared candidate filtering prompts on 30 reports and compared the final filtering prompt with his own assessment of whether 50 reports from the collection each described exactly one primary patient. The filter agreed with him on 49 of 50 reports (98\%). ES~P gives the exact criteria.

\subsection{Heading-based cleaning}
\label{app:screening}

Heading-based cleaning removed the text before the first Background heading, falling back to the first Introduction and then the first Abstract heading. It then truncated the report at the first occurrence of the highest-priority heading present, in the order Discussion, Conclusion, References, Acknowledgments, Funding, Ethics, and Disclosures. From the remaining text, it removed the Abstract, including its subsections, and sections with excluded headings, such as Introduction and Background. Outside the Abstract, the lowest-level heading of a nested section determined whether the section was excluded. Table text and figure captions within retained sections were kept.

\subsection{Reconstruction design and evaluation}
\label{app:reconstruction-design}
\phead{Design comparison.}Case reports may interleave prior history, care during a hospitalization, and later follow-up. The primary annotator reviewed outputs from successive prompt versions, and his annotations guided each revision. The \emph{direct} design selected clinical facts and organized them under discharge note headings in a single LLM call. The \emph{unquoted} two-stage design identified the hospitalization and extracted its facts into a structured draft, from which a second call generated the note. The \emph{quoted} two-stage design grouped verbatim source sentences about the hospitalization under clinical headings. The second call identified the hospitalization from these sentences and generated a note from them. In \casetoehr{}, the first call selected a hospitalization, recorded its endpoint, generated a draft account of the hospitalization, and checked the draft against the case report for clinical completeness. The second call restructured the draft under the note headings, excluding events after that endpoint. For example, a note could include a referral made at discharge and omit the subsequent clinic visit. Design selection used 100 reports from a PMC candidate pool spanning September 1, 2025 through October 7, 2026. Fourteen of these reports are also in the benchmark. ES~Q gives the reconstruction prompts and the published prompt of \citet{kweon2024}.

\phead{\casetoehr{} note generation.}In the first call, which serves as both the selector and the drafter (\S\ref{sec:reconstruction}), GPT-5.4 selects a hospitalization and generates a structured draft from the cleaned report. The prompt prioritizes the most recent hospital admission, surgery, or other major clinical visit and excludes routine follow-up visits. A hospitalization ends at discharge, transfer out of the episode, or inpatient death. The draft contains plans made during the hospitalization, such as prescriptions or referrals, but not their later execution. An input that does not describe a single patient or an identifiable hospitalization or visit is rejected. In the second call, the structuring LLM (GPT-5.4) restructures the draft under the eleven section headings, with the draft as its only clinical input. Of the 5,298 reports, 64 were rejected in the first call and 5,234 yielded notes (prompts in ES~Q.1).

\phead{Schema standardization.}Major procedures are recorded in the Brief Hospital Course. Notes generated and checked for errors in the first collection run had a dedicated procedure section, which a script removed after error detection to match the eleven-section schema.

\phead{Discrepancy definitions.}The primary annotator distinguished three types of discrepancy. An \emph{omission} is a clinically relevant fact within the scope of the index hospitalization that is absent from the entire note. A \emph{hallucination} is an unsupported assertion or an unsupported increase in certainty. A \emph{misattribution} is a source-supported fact assigned to the wrong patient, time, context, or section (Figure~\ref{fig:misattribution}). ES~B gives examples of the other two types. A discrepancy was major if it could change diagnosis, treatment, or another clinical decision. All other discrepancies were minor. The major hallucination column in Table~\ref{tab:reconstruction} counts notes with at least one major hallucination.

Post-discharge content comprises events that occurred, or results that first became available, after the index hospitalization ended. A single statement counts as both post-discharge content and misattribution if it presents a later event or result as part of the index hospitalization. An event correctly described as post-discharge follow-up contributes only to the post-discharge category. A follow-up plan documented during the hospitalization remains in scope.

\phead{Human evaluation.}The comparison in Table~\ref{tab:reconstruction} used the same 50 case reports for all designs, with one note per design and report. These were the first 50 reports in processing order that yielded a note from all five designs; one of the first 51 was excluded because the direct prompt returned no note. The primary annotator checked every note against its source report with the same discrepancy criteria for every design, using LLM-flagged potential discrepancies as an aid, and assigned the final ratings.

The reported contrasts used two-sided exact McNemar tests on paired note-level indicators, without adjustment for multiple comparisons. These comparisons are exploratory because the same reports also informed design selection.

\phead{Paired comparisons.}Of the 50 reports, 16 had a major omission only in the quoted two-stage design and none only in \casetoehr{} ($p=3.1\times10^{-5}$). The rerun of the published prompt contained post-discharge content in 18 notes where \casetoehr{} did not ($p=7.6\times10^{-6}$), and misattributions in 21 notes where \casetoehr{} had none ($p=9.5\times10^{-7}$). No pair had either issue only in the \casetoehr{} note. The direct design and the rerun of the published prompt each had one note with a major omission.

\phead{Published prompt.}The rerun used the single-call prompt of \citet[Appendix~A.1]{kweon2024} with GPT-5.4 on the same 50 reports. The published prompt allows variable headings and a broader timeline, but we scored its output against the same single-hospitalization specification.

\subsection{Development of the correction workflow}
\label{app:audit-development}
Table~\ref{tab:audit-workflow-comparison} compares four correction workflows with the uncorrected input notes on the same 50 reports. Joint detection and correction detects discrepancies and corrects the note in a single LLM call. The 3-of-5 and 4-of-5 section replacement workflows replace every section flagged by at least three or four, respectively, of the same five detectors with a corrected section. Verified correction uses a three-vote threshold, proposes targeted edits, and checks them in a separate verification call. ES~R gives the prompts.

\phead{Detection, flagging, and application of edits.}Each detector returned the affected section, discrepancy type and severity, and supporting quotations from the report and note. It cast at most one vote per section. A section was flagged when at least three detectors voted for it, even if they identified different discrepancies. A note with too few valid detector outputs was unresolved. Notes with three or more flagged sections were excluded because timeline errors can require coordinated fixes across many sections. The corrector grouped dependent edits, such as moving a fact between sections. The verifier could mark a group uncertain when the source was ambiguous. The pipeline checked exact text matches and overlaps before applying each accepted group and retained the original note if no edit was accepted. All three stages used GPT-5.4 with reasoning disabled. Detection used temperature 0.7, and correction and verification used API defaults. The error detection step draws on the quality filter in \emph{MedCaseReasoning} (\citealp{wu2025}, \href{https://arxiv.org/pdf/2505.11733v2#page=17}{Prompt 3}).

\phead{Annotation and results.}The primary annotator checked every note from every workflow against its source report, including the uncorrected input notes, with the same criteria for all workflows. Six medical students rated 30 discrepancies that the selected workflow detected before the verification step was added (Appendix~\ref{app:annotation-agreement}). Raters agreed least on whether a proposed correction resolved a discrepancy (Fleiss' $\kappa$ of 0.623; Table~\ref{tab:error-agreement}). This disagreement motivated the verification call. The correction and reconstruction comparisons shared 26 source reports, but their notes came from different reconstruction runs. On the correction sample, verified correction left no major omissions, compared with two in the uncorrected inputs (exact $p=0.50$). One major misattribution remained.

\begin{table}[!ht]
\centering
\small
\setlength{\tabcolsep}{3pt}
\begin{tabular}{@{}lcccc@{}}
\toprule
Workflow & Hall. & Om. & Misattr. & Follow-up \\
\midrule
Uncorrected input & 0 / 1 & 2 / 1 & 1 / 3 & 2 \\
\begin{tabular}[t]{@{}l@{}}Joint detection\\and correction\end{tabular} & 0 / 0 & 2 / 4 & 5 / 2 & 6 \\
3-of-5 section replacement & 0 / 0 & 0 / 1 & 6 / 3 & 6 \\
4-of-5 section replacement & 1 / 2 & 1 / 2 & 1 / 2 & 1 \\
Verified correction & 0 / 1 & 0 / 1 & 1 / 1 & 1 \\
\bottomrule
\end{tabular}
\caption{Notes with discrepancies across correction workflows on the same 50 reports. The primary annotator reviewed all notes, including uncorrected inputs. Paired values give major / minor counts. Follow-up counts notes with facts from a confirmed later visit attributed to the index hospitalization. The 4-of-5 workflow retained four original notes because no correction was returned. Hall., Om., and Misattr.\ denote hallucination, omission, and misattribution.}
\label{tab:audit-workflow-comparison}
\end{table}

\phead{Correction in the final cohort.}Table~\ref{tab:final-correction} groups the 4,831 final notes by their number of flagged sections. Verified correction changed 1,811 notes (37.49\%). The other 463 notes with one or two flagged sections were not modified.

\begin{table}[!ht]
\centering
\small
\setlength{\tabcolsep}{4pt}
\begin{tabular}{@{}lrrr@{}}
\toprule
Flagged sections & Notes (\%) & Edited & Original kept \\
\midrule
0 & 2,557 (52.93\%) & 0 & 2,557 \\
1 & 1,182 (24.47\%) & 863 & 319 \\
2 & 1,092 (22.60\%) & 948 & 144 \\
\midrule
Total & 4,831 (100\%) & 1,811 & 3,020 \\
\bottomrule
\end{tabular}
\caption{Flagged sections and applied edits in the 4,831 final notes. A note counts as edited when at least one verified edit was applied. Notes with three or more flagged sections were excluded earlier (\S\ref{sec:collection}).}
\label{tab:final-correction}
\end{table}

\newcommand{\reconstructionexample}[3]{%
  \begin{figure*}[t]
  \setlength{\fboxsep}{6pt}%
  \noindent\fbox{\begin{minipage}{\dimexpr\linewidth-2\fboxsep-2\fboxrule\relax}
  \normalfont\normalsize\raggedright
  \setlength{\parskip}{4pt}%
  #3
  \end{minipage}}
  \caption{#1}\label{#2}
  \end{figure*}
}
\section{Worked examples of discharge note reconstruction}\label{sup:reconstruction-appendix}
\label{app:reconstruction-examples}

Figure~\ref{fig:followup} compares \casetoehr{} with the rerun of the published prompt in Table~\ref{tab:reconstruction}, and Figure~\ref{fig:misattribution} shows a historical blood pressure reading placed in the current examination. Both excerpts come from notes before error correction. ES~B gives two more examples, an omission and a hallucination.

\reconstructionexample{A follow-up plan and its later outcome}{fig:followup}{
\textbf{Case report} (\href{https://pmc.ncbi.nlm.nih.gov/articles/PMC12803895/}{PMC12803895}). “She elected to forgo intervention in lieu of interval ultrasound and clinical evaluation.” “At 6-month follow-up, [\ldots{}] Targeted ultrasound confirmed resolution of the previously identified pseudoaneurysm.”

\textbf{Kweon et al. output}. “She chose no intervention and preferred interval US and clinical follow up.” “Outpatient follow up completed with interval imaging showing resolution.”

\textbf{Comparison}. The \casetoehr{} note includes the decision to observe and the plan for interval ultrasound and clinical evaluation, and it ends with the plan made during the index hospitalization. The Kweon et al.\ note also records the plan but includes the six-month resolution in the disposition for the index hospitalization.

}

\reconstructionexample{Historical blood pressure placed in the current examination}{fig:misattribution}{
\textbf{Case report} (\href{https://pmc.ncbi.nlm.nih.gov/articles/PMC13334095/}{PMC13334095}). “at the age of 18 [\ldots{}] the blood pressure (BP) was 155/110 mmHg” “At the age of 81, [\ldots{}] (BP 242/141 mmHg)”

\textbf{Earlier quoted two-stage output}. Present Illness. “At the age of 81, the patient presented with acute chest pain and severe hypertension with BP 242/141 mmHg.” Physical Examination. “On admission, blood pressure 155/110 mmHg, heart rate 75 beats per minute; electrocardiogram revealed normal sinus rhythm.”

\textbf{Comparison}. The earlier note gives the correct pressure in the history but reports the reading from age 18 in the physical examination for the current admission. The \casetoehr{} note records 242/141 mmHg for the presentation at age 81 and the earlier episode in the past medical history.

}

\section{Cohort distributions and scoring eligibility}\label{sup:cohort-distributions}
\label{app:forecast-cohort}

\begingroup
\setlength{\intextsep}{3pt plus 1pt minus 1pt}

\phead{Source-report topics.}By Medical Subject Headings (MeSH) and title terms, the reports most often concern cardiovascular disease (26.3\%), cancer (25.6\%), and neurological disease (17.7\%; Table~\ref{tab:ehr-topic-distribution}). The topic analysis drew its 15 disease topics from the \href{https://github.com/UCLA-BD2K/heartCases/blob/master/heartcases/topic_headings.txt}{HeartCases branch list} \citep{caufield2018}, aligning its descriptor IDs with the 2026 MeSH hierarchy \citep{nlm2026mesh} and including descendants and the surviving descriptors of merged branches. The topic analysis matched each report's MeSH descriptor IDs from PubMed to these topics and searched report titles for whole phrases matching normalized MeSH preferred terms or synonyms. Each report counted once per matched topic.

\begin{table}[!ht]
\centering
\small
\setlength{\tabcolsep}{1.8pt}
\begin{tabular}{@{}lrrrr@{}}
\toprule
Disease topic & Count & \shortstack[r]{Share\\(\%)} & MeSH & Title \\
\midrule
Cardiovascular & 1,268 & 26.25 & 222 & 1,222 \\
Cancer & 1,237 & 25.61 & 195 & 1,185 \\
Neurological & 857 & 17.74 & 207 & 789 \\
Infectious & 637 & 13.19 & 152 & 592 \\
Musculoskeletal and rheumatic & 600 & 12.42 & 137 & 547 \\
Digestive & 587 & 12.15 & 118 & 529 \\
Obstetrical and gynecological & 490 & 10.14 & 125 & 433 \\
Respiratory & 397 & 8.22 & 129 & 343 \\
Dermatological & 309 & 6.40 & 57 & 285 \\
Endocrine & 246 & 5.09 & 71 & 210 \\
Kidney and urological & 235 & 4.86 & 56 & 206 \\
Hematological & 221 & 4.57 & 50 & 209 \\
Ophthalmological & 181 & 3.75 & 58 & 156 \\
Oral and maxillofacial & 160 & 3.31 & 44 & 138 \\
Otorhinolaryngological (ENT) & 97 & 2.01 & 36 & 78 \\
\midrule
No match & 717 & 14.84 & --- & --- \\
\bottomrule
\end{tabular}
\caption{Disease-topic matches across 4,831 source reports. MeSH counts draw on the 740 reports (15.32\%) with PubMed MeSH headings. A report can match several topics, through MeSH headings, its title, or both. ``No match'' means neither source matched any topic.}
\label{tab:ehr-topic-distribution}
\end{table}

\phead{Hospitalization endpoints and care settings.}In 2,189 of the 4,831 final notes (45.31\%), the source report did not document the end of the index hospitalization. For these notes, the drafter and the structuring LLM retained the facts explicitly attributable to the hospitalization, excluded explicit later follow-up, and did not treat ambiguously timed events as preceding discharge (ES~Q.1). In 153 notes (3.17\%), the selected visit is explicitly labeled as non-hospital or outpatient; the share of non-hospital visits among the other notes was not verified.

\phead{Eligibility for outcome prediction.}Outcome labels refer to the index hospitalization or visit of each note. Because eligibility depends only on the reference labels, it is the same for every model setting (Tables~\ref{tab:forecast-binary-prevalence} and~\ref{tab:forecast-reference-eligibility}). For postoperative LOS accuracy, missing or unusable predictions (Appendix~\ref{app:forecast-models}) count as misses.

\begin{table*}[t]
\centering
\small
\begin{tabular*}{.94\linewidth}{@{\extracolsep{\fill}}lrrrr@{}}
\toprule
Binary task & Positive (\%) & Negative & Excluded & Eligible per setting \\
\midrule
In-hospital mortality & 160 (3.31\%) & 4,671 & 0 & 4,831 \\
OR surgery & 2,716 (56.22\%) & 2,115 & 0 & 4,831 \\
Sepsis & 74 (1.53\%) & 4,715 & 42 & 4,789 \\
Acute heart failure & 43 (0.89\%) & 4,756 & 32 & 4,799 \\
Acute lung injury & 14 (0.29\%) & 4,811 & 6 & 4,825 \\
Acute kidney injury & 161 (3.33\%) & 4,628 & 42 & 4,789 \\
Acute liver failure & 11 (0.23\%) & 4,816 & 4 & 4,827 \\
Any acute organ failure & 210 (4.42\%) & 4,546 & 75 & 4,756 \\
\bottomrule
\end{tabular*}
\caption{Binary outcome prevalence and eligibility. Excluded counts HPI exclusions (\S\ref{sec:forecasting}). The Any AOF percentage uses the 4,756 eligible notes. Other percentages use the full cohort of 4,831. Seven notes with a positive label for one organ and an HPI exclusion for another count among the 210 Any AOF positives (Appendix~\ref{app:aof-labeling}).}
\label{tab:forecast-binary-prevalence}
\end{table*}

\begin{table}[!ht]
\centering
\small
\setlength{\tabcolsep}{3.5pt}
\begin{tabular}{@{}>{\raggedright\arraybackslash}p{.25\linewidth}>{\raggedright\arraybackslash}p{.46\linewidth}>{\raggedright\arraybackslash}p{.22\linewidth}@{}}
\toprule
Task or run & Reference distribution & Eligible notes \\
\midrule
Postoperative LOS, full-cohort run (4,831) & Known LOS ($\geq 0$) 923 (19.11\%)\newline Unknown LOS ($-1$) 1,793 (37.11\%)\newline No surgery (\texttt{None}) 2,115 (43.78\%) & 3,038 with known LOS or no surgery\newline 923 with known LOS only \\
\addlinespace[2pt]
Postoperative LOS, surgery-positive run (2,716) & Known LOS ($\geq 0$) 923 (33.98\%)\newline Unknown LOS ($-1$) 1,793 (66.02\%) & 923 with known LOS only \\
\addlinespace[2pt]
ICD-10-CM diagnoses & 16,202 assignments across 1,249 categories\newline I10 was most frequent, 189 (3.91\%) & 4,831 \\
\addlinespace[2pt]
Free-text diagnoses & 14,963 reference diagnoses with 13,204 distinct normalized names\newline Hypertension was most frequent, 146 (3.02\%) & 4,831 for both name and clinical matching \\
\bottomrule
\end{tabular}
\caption{Postoperative LOS and diagnosis reference distributions. The full-cohort run included all 4,831 notes, and the surgery-positive run only the 2,716 surgical hospitalizations. LOS percentages use all notes in the corresponding run. Both runs include the 1,793 surgical hospitalizations with unknown LOS, which are excluded from scoring. Diagnosis frequencies use all 4,831 notes and count each category or normalized name at most once per note.}
\label{tab:forecast-reference-eligibility}
\end{table}

\endgroup

\section{Zero-shot model settings and prediction targets}\label{sup:forecast-settings}
\label{app:forecast-models}

Table~\ref{tab:forecast-models} gives the setting of each model. Other tables show it in parentheses for the five models evaluated in more than one setting and for GPT-6.3 Astra (high). GPT-6.2 Sol (high), GPT-6.2 Astra (low), GPT-6.2 Astra (high), and GPT-6.3 Astra (high), added after the other 17 settings, were not run on the four organ failures. Analyses that report 17 settings exclude these four. The June~1 through November~30, 2026 collection window began after the documented cutoff or weight commit date for 17 settings (Table~\ref{tab:forecast-models}). For the four settings with a June~1 cutoff, 43 reports were dated June~1 and 67 only to the month of June.

\begin{table*}[t]
\centering
\small\setlength{\tabcolsep}{2pt}
\begin{tabular*}{.99\linewidth}{@{\extracolsep{\fill}}lllrlr@{}}
\toprule
Model version & API or checkpoint identifier & Setting & \shortstack[r]{ICD max.\\output tokens} & \shortstack[l]{Cutoff or\\commit date} & \shortstack[r]{Reports\\after date} \\
\midrule
GPT-5.4 & \texttt{gpt-5.4} & none & 3,072 & \href{https://developers.openai.com/api/docs/models/gpt-5.4}{2025-08-31\,(K)} & 4,831 \\
GPT-5.4 Mini & \texttt{gpt-5.4-mini} & none & 3,072 & \href{https://developers.openai.com/api/docs/models/gpt-5.4-mini}{2025-08-31\,(K)} & 4,831 \\
GPT-5.4 Nano & \texttt{gpt-5.4-nano} & none & 3,072 & \href{https://developers.openai.com/api/docs/models/gpt-5.4-nano}{2025-08-31\,(K)} & 4,831 \\
GPT-6.1 Sol & \texttt{gpt-6.1-sol} & low & 3,072 & \href{https://developers.openai.com/api/docs/models/gpt-6.1-sol}{2026-04-30\,(K)} & 4,831 \\
GPT-6.1 Terra & \texttt{gpt-6.1-terra} & none & 3,072 & \href{https://developers.openai.com/api/docs/models/gpt-6.1-terra}{2026-06-01\,(K)} & 4,721 \\
GPT-6 Luna & \texttt{gpt-6-luna} & none & 3,072 & \href{https://developers.openai.com/api/docs/models/gpt-6-luna}{2026-05-18\,(K)} & 4,831 \\
GPT-6.2 Sol & \texttt{gpt-6.2-sol} & low, medium, high & 3,072 & \href{https://developers.openai.com/api/docs/models/gpt-6.2-sol}{2026-06-01\,(K)} & 4,721 \\
GPT-6.2 Astra & \texttt{gpt-6.2-astra} & low, high & 3,072 & \href{https://developers.openai.com/api/docs/models/gpt-6.2-astra}{2026-05-18\,(K)} & 4,831 \\
GPT-6.3 Astra & \texttt{gpt-6.3-astra} & high & 3,072 & \href{https://developers.openai.com/api/docs/models/gpt-6.3-astra}{2026-05-18\,(K)} & 4,831 \\
Claude Sonnet 5 & \texttt{claude-sonnet-5} & off, medium & 3,072 & \href{https://platform.claude.com/docs/en/models/sonnet-5/overview}{2026-01\,(T)} & 4,831 \\
Claude Opus 4.7 & \texttt{claude-opus-4-7} & off & 3,072 & \href{https://platform.claude.com/docs/en/models/opus-4-7/overview}{2026-01\,(T)} & 4,831 \\
Claude Opus 4.8 & \texttt{claude-opus-4-8} & off, medium & 3,072 & \href{https://platform.claude.com/docs/en/models/opus-4-8/overview}{2026-01\,(T)} & 4,831 \\
Gemma 4 31B IT & \texttt{google/gemma-4-31B-it} & off, on & 3,072 & \href{https://huggingface.co/google/gemma-4-31B-it}{2025-01\,(P)} & 4,831 \\
MedGemma 27B Text IT & \texttt{google/medgemma-27b-text-it} & mixed$^{*}$ & 3,072 & \href{https://huggingface.co/google/medgemma-27b-text-it/tree/e6b2079750496dceae95d7b8d40322731a488cbd}{2025-05-20\,(W)} & 4,831 \\
Qwen2.5 72B Instruct & \texttt{Qwen/Qwen2.5-72B-Instruct} & \textemdash & 30,720 & \href{https://huggingface.co/Qwen/Qwen2.5-72B-Instruct/commit/f689aa03cd0893b424bb44b7292ca01f11dc6626}{2024-09-16\,(W)} & 4,831 \\
\bottomrule
\end{tabular*}
\caption{Zero-shot model settings and initial maximum output tokens for ICD-10-CM prediction. Reports after date counts reports whose earliest possible publication date is later than the date in the previous column. Month-only cutoffs use month end. K = knowledge cutoff, T = training-data cutoff, P = pretraining cutoff, W = latest commit date of the evaluated weights. GPT settings indicate reasoning effort. Claude used thinking off or adaptive thinking at medium effort. Gemma drew one sample at temperature 1.0, top-$p$ 0.95, seed 54, with thinking on or off. MedGemma and Qwen2.5 used temperature 0. $^{*}$MedGemma sampled ICD predictions with temperature 1.0 and top-$p$ 0.95.}
\label{tab:forecast-models}
\end{table*}

Earlier retries of invalid ICD outputs allowed up to 65,536 tokens for Qwen2.5. Final retries typically used 8,192 output tokens. GPT-6.2 Sol (high), GPT-6.2 Astra (low), GPT-6.2 Astra (high), and GPT-6.3 Astra (high) had no retries and returned 4, 2, 4, and 0 unusable ICD-10-CM lists. For ICD prediction, MedGemma used prompt S10 with temperature 1.0, top-$p$ 0.95, and top-$k$ filtering disabled. This setting was selected by micro-F1 in a 150-note pilot and applied to all 4,831 notes without retries of unusable responses.

Eleven prompts cover the eleven targets (Table~\ref{tab:forecast-targets}), and the postoperative LOS prompt serves both the full-cohort and the surgery-positive runs (Table~\ref{tab:forecast-reference-eligibility}). Only the two discharge-diagnosis prompts include format examples. A prediction is usable if it follows the required response format (Table~\ref{tab:forecast-targets}) or if deterministic format recovery extracts an unambiguous answer from it.

\begin{table*}[t]
\centering
\small
\setlength{\tabcolsep}{5pt}
\begin{tabular}{@{}>{\raggedright\arraybackslash}p{.25\linewidth}>{\raggedright\arraybackslash}p{.39\linewidth}>{\raggedright\arraybackslash}p{.22\linewidth}l@{}}
\toprule
Task & Target specified in the prompt & Required response & Prompt \\
\midrule
In-hospital mortality & Death before discharge. & 1 or 0 & \promptlink{S1} \\
Operating-room surgery & An operation before discharge of a type usually performed in an operating room. & 1 or 0 & \promptlink{S2} \\
Sepsis & Sepsis or septic shock during the admission. & 1 or 0 & \promptlink{S3} \\
Acute heart failure & Acute heart failure during the admission. & 1 or 0 & \promptlink{S4} \\
Acute lung injury & Acute lung injury during the admission. & 1 or 0 & \promptlink{S5} \\
Acute kidney injury & Acute kidney injury during the admission. & 1 or 0 & \promptlink{S6} \\
Acute liver failure & Acute liver failure during the admission. & 1 or 0 & \promptlink{S7} \\
Any acute organ failure & At least one of the four acute organ outcomes listed above. & 1 or 0 & \promptlink{S8} \\
Postoperative LOS & Day at discharge, with surgery as day 0. Both LOS runs use this prompt. & Nonnegative integer or \texttt{None}. & \promptlink{S9} \\
ICD-10-CM discharge diagnoses & Discharge diagnoses as distinct three-character categories. & One line with comma and space separators, or \texttt{None}. & \promptlink{S10} \\
Free-text discharge diagnoses & Discharge diagnoses as distinct clinical names. & One name per line or \texttt{None}. & \promptlink{S11} \\
\bottomrule
\end{tabular}
\caption{Prediction targets and response formats. Prompt IDs link to the exact prompt templates in Appendix~\ref{app:forecast-prompts}.}
\label{tab:forecast-targets}
\end{table*}

\section{Annotators, agreement, and reference labels}\label{sup:development-agreement}
\label{app:development-agreement}
\label{app:annotation-agreement}
\begingroup
\setlength{\intextsep}{6pt}

\phead{Annotators.}The primary annotator was a final-year medical student whose clinical training included internal medicine, general surgery, neurology, psychiatry, obstetrics and gynecology, and ophthalmology. Six final-year medical students, the primary annotator and five of his current and former classmates, rated \casetoehr{} notes and discrepancies detected before the verifier was added. Three physicians recruited among his former classmates took part. Two reviewed notes for temporal leakage and other errors, and the third judged whether generated insights conveyed reference insights. All nine volunteered under the same consent process and were blinded to the method version that produced each note, the judges' decisions, and each other's ratings. A seventh final-year medical student reviewed the insight recovery labels (Appendix~\ref{app:implication-reference-audits}) and 22 diagnosis pairs omitted by shortlisting (Appendix~\ref{app:clinical-matching}).

\phead{Physician review of notes.}We sampled 50 final notes at random from the 4,831 notes (seed 20261209), independently of the temporal flags. Two physicians independently compared the first 30 notes in review order, one of which is flagged, with their source reports and answered four questions for each note with Yes, No, or Unclear (Table~\ref{tab:physician-review}). Neither physician reported a hallucination (the review form asked about fabrications). At least one physician reported leakage of either type in 4 notes (13.3\%), both did so in 2 (6.7\%), and at least one reported any of the four issues in 5 notes (16.7\%). The physicians gave the same label in 112 of 120 ratings (93.3\%; 110 of them No) and on all four questions for 24 notes (80.0\%). Six of the eight disagreements concerned later events in the admission sections, where Physician~1 answered Yes three times and Unclear three times and Physician~2 answered No each time.

Both physicians reported that the HPI of one note stated a surgical recommendation made after multidisciplinary review (PMC13456672). For a second note, Physician~1 reported that the admission sections stated a decision for endoscopic third ventriculostomy that followed the MRI, and Physician~2 reported the outcomes of a four-week rehabilitation program in the Brief Hospital Course as post-discharge events (PMC13383580). Physician~1 alone reported a resection stated in the HPI (PMC13659533) and repeat HIV tests from the hospitalization listed in the past medical history (PMC13331225). Physician~2 reported one major omission, a second chemotherapy protocol for consolidation, which Physician~1 rated Unclear because it may have taken place outside the hospitalization (PMC13312526).

For 14 of the 30 notes (46.7\%), the source report did not document when the hospitalization ended, compared with 45.31\% of all final notes (Appendix~\ref{app:forecast-cohort}). Three of the four notes with a leakage report were among these 14 (21.4\% vs.\ 6.3\% of the 16 notes with a documented endpoint; two-sided Fisher's exact $p=0.315$). The physicians disagreed on at least one question for 5 of the 14 notes and 1 of the 16 ($p=0.072$).

\begin{table}[!ht]
\centering\small
\setlength{\tabcolsep}{3pt}
\begin{tabularx}{\linewidth}{@{}>{\raggedright\arraybackslash}Xrrrrr@{}}
\toprule
 & \multicolumn{2}{c}{Physician 1} & \multicolumn{2}{c}{Physician 2} & \\
\cmidrule(lr){2-3}\cmidrule(lr){4-5}
Question & Yes & Unc. & Yes & Unc. & Agreement \\
\midrule
Later events in admission sections & 4 & 3 & 1 & 0 & 24/30 \\
Post-discharge events in hospital course & 0 & 0 & 1 & 0 & 29/30 \\
Hallucinations & 0 & 0 & 0 & 0 & 30/30 \\
Major omissions & 0 & 2 & 1 & 1 & 29/30 \\
\midrule
All ratings & 4 & 5 & 3 & 1 & 112/120 \\
\bottomrule
\end{tabularx}
\caption{Physician review of 30 randomly sampled benchmark notes. Yes and Unc.\ (Unclear) count notes, or ratings in the last row; all other answers were No. Agreement counts notes or ratings with the same label from both physicians.}
\label{tab:physician-review}
\end{table}

\phead{Physician review of recovery decisions.}A third physician judged whether the lists generated by GPT-5.4 conveyed the main idea of each reference insight, allowing paraphrases and minor differences. The review covered 81 reference insights from 50 sampled reports, and we analyzed the 53 insights from 30 reports that the physician rated. The physician marked 25 of the 53 insights recovered, the labels reviewed by the medical student 24, and the insight judge 22 (Table~\ref{tab:physician-insight}). The physician agreed with the judge on 46 insights (86.8\%, Cohen's $\kappa=0.733$) and with the student's labels on 48 (90.6\%, $\kappa=0.810$). All three agreed on the 46 insights on which the physician and the judge agreed. In five of the seven disagreements between the physician and the judge, the physician marked the insight recovered and the judge did not. The student's label matched the judge in five of the seven disagreements. For one insight, the saved judge decision (recovered) differs from the archived model response (not recovered), and the analysis uses the saved decision.

\begin{table}[!ht]
\centering\small
\begin{tabular}{@{}lrrrr@{}}
\toprule
 & \multicolumn{2}{c}{Insight judge} & \multicolumn{2}{c}{Student's labels} \\
\cmidrule(lr){2-3}\cmidrule(lr){4-5}
Physician & Rec. & Not rec. & Rec. & Not rec. \\
\midrule
Recovered (25) & 20 & 5 & 22 & 3 \\
Not recovered (28) & 2 & 26 & 2 & 26 \\
\midrule
Agreement & \multicolumn{2}{c}{46/53 (86.8\%)} & \multicolumn{2}{c}{48/53 (90.6\%)} \\
Cohen's $\kappa$ & \multicolumn{2}{c}{0.733} & \multicolumn{2}{c}{0.810} \\
\bottomrule
\end{tabular}
\caption{Recovery decisions of a physician, the insight judge (GPT-6.2 Sol, medium), and labels reviewed by a medical student on 53 reference insights from 30 reports, using lists generated by GPT-5.4. Rec.\ marks a recovered insight.}
\label{tab:physician-insight}
\end{table}

\phead{Agreement on notes and discrepancies.}After design selection, six medical students compared 30 \casetoehr{} notes with their source reports. They rated accuracy (faithful or contains an error), completeness (complete or missing major information), and note form (good or poor) and gave an overall verdict of accept or reject (Table~\ref{tab:reconstruction-agreement}). Note form covers section placement, chronology, documentation style, and whether the note ended at discharge. For 30 discrepancies detected before the verifier was added, raters judged whether the source supports the flagged discrepancy (flag validity), its error type, the quality of the supporting quotations, and whether the proposed correction resolved it (Table~\ref{tab:error-agreement}). Flags covered hallucinations, omissions, and misattributions.

\begin{table}[!ht]
\centering
\small
\begin{tabular}{@{}lrr@{}}
\toprule
Measure & Unanimity & Krippendorff's $\alpha$ \\
\midrule
Overall verdict & 29/30 & 0.9499 \\
Accuracy & 26/30 & 0.7934 \\
Completeness & 26/30 & 0.7934 \\
Note form & 27/30 & 0.8400 \\
\bottomrule
\end{tabular}
\caption{Inter-rater agreement among six medical students reviewing 30 \casetoehr{} notes. Unanimity counts notes for which all contributing raters gave the same label. The overall verdicts were 28 accepts and two rejects.}
\label{tab:reconstruction-agreement}
\end{table}

\begin{table}[!ht]
\centering
\small
\setlength{\tabcolsep}{3.5pt}
\begin{tabular}{@{}lrrr@{}}
\toprule
Measure & Unanimity & Pairwise & Fleiss’ $\kappa$ \\
\midrule
Flag validity & 28/30 & 96.7\% & 0.925 \\
Error type & 27/30 & 93.3\% & 0.890 \\
Quotation quality & 26/30 & 93.3\% & 0.767 \\
Correction verdict & 26/30 & 92.2\% & 0.623 \\
\bottomrule
\end{tabular}
\caption{Agreement on 30 discrepancies detected before the verifier was added. Six medical students participated. The table summarizes ratings saved from four of those students. Unanimity counts discrepancies with identical contributing ratings, out of 30 per measure. Pairwise agreement is the share of agreeing rating pairs, pooled over all rater pairs.}
\label{tab:error-agreement}
\end{table}

\subsection{Reference label definitions}
\label{app:label-definitions}
GPT-5.4 produced the mortality, surgery, sepsis, and organ-failure labels from the complete corrected note or the sections specified for each task (Figure~\ref{fig:note-sections}). GPT-6.2 Sol at medium reasoning labeled postoperative LOS on the surgery-positive notes because it achieved higher exact agreement than GPT-5.4 on the same cases with the same prompt (Table~\ref{tab:development-agreement}). The primary annotator's annotations guided the development of each prompt. ES~S gives the prompts and the earlier versions.

\begin{figure}[!ht]
\centering
\includegraphics[width=\linewidth]{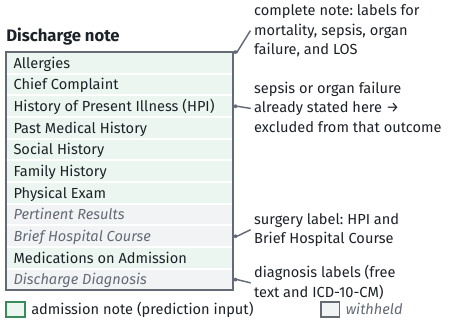}
\caption{The eleven-section discharge note in schema order. Outcome prediction receives only the eight sections known at admission (green), which form the admission note, and insight generation receives the complete note. Annotations on the right mark the sections used for each reference label; LOS, postoperative length of stay.}
\label{fig:note-sections}
\end{figure}

\phead{In-hospital mortality.}Survival to discharge, transfer without a documented death during that stay, absence of documented inpatient death, deaths outside the index hospitalization, and non-hospital visits receive label 0.

\phead{Operating-room surgery.}The labeler used the HPI and Brief Hospital Course and required a surgery of a type usually performed in an operating room, completed before discharge. In the development comparison against the primary annotator's annotations, this prompt gave higher positive-class F1 than a broader any-surgery prompt with examples.

\phead{Postoperative LOS.}The labeler uses the stated postoperative day when available. Otherwise, it identifies the principal operation and places surgery and discharge on the same calendar-date or hospital-day timeline before subtracting. It returns $-1$ when the interval cannot be established. The endpoint can be a documented inpatient death. Of the 67 surgery-positive hospitalizations with an inpatient death label, 47 have a numeric LOS label.

\phead{Sepsis.}\phantomsection\label{app:sepsis-forecast}The reference uses documented sepsis or septic shock because many case reports lack the complete Sequential Organ Failure Assessment (SOFA) measurements needed to apply Sepsis-3 directly \citep{singer2016}. Earlier work predicted sepsis from such measurements \citep{reyna2020}. A note is positive when it confirms sepsis or septic shock for the index hospitalization and is excluded when the HPI already states either diagnosis as established. Infection alone, sepsis documented only for an earlier hospitalization, and suspected or ruled-out sepsis are negative. Prompt~\promptlink{S3} asks for the same target. An earlier labeling prompt counted only sepsis with onset after emergency department arrival or direct admission. The revised reference has 74 positives among 4,789 eligible notes (Table~\ref{tab:forecast-binary-prevalence}). Sepsis and the four organ failures were labeled in five separate calls per note, with reasoning disabled and a 512-token output limit.

\phead{Acute organ failure.}\phantomsection\label{app:aof-labeling}Following \citet{lee2020}, the benchmark includes four organ-failure outcomes. The prompts accept acute decompensated and acute-on-chronic heart failure, with cardiogenic shock qualifying when acute heart failure is also documented. Acute respiratory distress syndrome qualifies as acute lung injury \citep{ards2012}. Acute renal failure and acute kidney injury on chronic kidney disease also qualify as acute kidney injury. The liver failure prompt accepts fulminant, acute-on-chronic, and post-hepatectomy liver failure and excludes isolated acute liver injury. Coagulopathy and hepatic encephalopathy are features of the adult clinical ALF definition \citep{lee2011}. The benchmark requires a documented diagnosis. Labeling each organ in a separate call applies the HPI exclusion to that condition alone.

\phead{Any AOF reference.}Any AOF\phantomsection\label{sec:aof-development} is 1 if any organ label is 1, $-1$ if none is 1 and at least one is $-1$, and 0 if all four are 0. The seven notes with both a positive and an excluded organ label count as positive. Scoring excludes the 75 notes labeled $-1$, leaving 4,756 eligible notes (210 positive and 4,546 negative).

\subsection{Agreement for reference labels}
Table~\ref{tab:development-agreement} reports exact agreement for the surgery and postoperative LOS labels and the clinical adequacy of the final ICD-10-CM codes.

\begin{table*}[t]
\centering
\small
\setlength{\tabcolsep}{5pt}
\renewcommand{\arraystretch}{1.13}
\begin{tabular}{@{}lllr@{}}
\toprule
Task & Model & Criterion & Result (\%) \\
\midrule
Surgery & GPT-5.4 & Exact agreement & 98 \\
Postoperative LOS & GPT-5.4 & Exact agreement & 91 \\
Postoperative LOS & GPT-6.2 Sol & Exact agreement & 98 \\
ICD-10-CM coding & GPT-5.4 & Clinical adequacy & 96 \\
\bottomrule
\end{tabular}
\caption{Development review of surgery, postoperative LOS, and ICD-10-CM labels. The two postoperative LOS labelers were compared on the same 100 surgery-positive hospitalizations, sampled to include 50 with known and 50 with unknown reference LOS. The archived comparison applies 16 individually recorded medical-student reviews to preliminary labels. The ICD-10-CM review used 100 diagnosis entries.}
\label{tab:development-agreement}
\end{table*}

\phead{Enriched review samples.}Sampling took place after labeling, with 100 notes per label. For the four AOF components, sampling used the full-cohort labels of the final labeling prompts, and for sepsis those of an earlier reference that counted only sepsis with onset after arrival. The samples included all 61 positives of the earlier sepsis reference (Appendix~\ref{app:sepsis-forecast}) and up to 50 positives per AOF component, followed by up to 30 HPI exclusions and up to 25 model negatives whose notes contained keywords for the target condition. Any remaining notes were other model negatives. Under the revised sepsis labels, the 100 sepsis notes comprise 60 of the 74 revised positives, 29 HPI exclusions, and 11 keyword negatives. The revision changed the labels of five of these notes. The primary annotator reread these five notes without seeing either model label and kept the earlier annotations of the other 95.

\phead{Annotation and agreement.}The primary annotator reviewed all 100 notes per label and performed all annotations using the criteria for each task. Table~\ref{tab:agreement-enrichment} gives the number of model labels that exactly matched the primary annotator's annotations out of the number of hospitalizations in each enrichment group. The annotator confirmed the label of 0 for every sampled keyword negative except one sepsis note. Pooling the groups would yield an agreement rate that depends on the chosen sampling proportions. Table~\ref{tab:agreement-enrichment} therefore reports agreement within each group in the enriched samples.

\begin{table*}[t]
\centering
\small
\setlength{\tabcolsep}{5pt}
\renewcommand{\arraystretch}{1.13}
\begin{tabular}{@{}lcccc@{}}
\toprule
Task & \shortstack{Model positives\\confirmed} & \shortstack{HPI exclusions\\confirmed} & \shortstack{Keyword negatives\\agreed} & \shortstack{Other negatives\\agreed} \\
\midrule
In-hospital mortality & 45/50 (90\%) & \textemdash & 20/20 (100\%) & 30/30 (100\%) \\
Sepsis & 60/60 (100\%) & 28/29 (96.6\%) & 10/11 (90.9\%) & \textemdash \\
Acute heart failure & 40/43 (93.0\%) & 22/30 (73.3\%) & 25/25 (100\%) & 2/2 (100\%) \\
Acute lung injury & 12/14 (85.7\%) & 6/6 (100\%) & 25/25 (100\%) & 55/55 (100\%) \\
Acute kidney injury & 45/50 (90\%) & 28/30 (93.3\%) & 20/20 (100\%) & \textemdash \\
Acute liver failure & 10/11 (90.9\%) & 4/4 (100\%) & 25/25 (100\%) & 60/60 (100\%) \\
\bottomrule
\end{tabular}
\caption{Exact agreement with the primary annotator's annotations in the enriched samples. Each entry gives the number of matching labels out of the number sampled in that group, followed by the percentage. Dashes indicate groups with no sampled hospitalizations. The sepsis row uses the revised labels on the sample drawn from the earlier reference.}
\label{tab:agreement-enrichment}
\end{table*}
\endgroup

\subsection{External check on MIMIC-IV discharge summaries}
\label{app:mimic-label-check}

\phead{Cohort and inputs.}MIMIC-IV v2.2 admissions and MIMIC-IV-Note v2.2 discharge summaries were linked by patient and admission identifiers \citep{johnson2023mimiciv,johnson2023note}. Eligible admissions had a nonempty summary. If several summaries were available, the latest by storage time was selected. Samples whose reference came from billed codes were drawn from admissions coded only in ICD-10-CM. Deterministic sampling selected 250 reference-positive and 250 reference-negative admissions per task. GPT-5.4 (snapshot \texttt{2026-03-05}, reasoning disabled) received the complete summary and the unchanged benchmark labeling prompt. The references were withheld from the model.

\phead{Mortality.}The administrative field \texttt{hospital\_expire\_flag} from the MIMIC-IV admissions table was the binary reference. A value of 1 indicates death during hospitalization. The comparison included two missed deaths and no false positives. See the \href{https://mimic.mit.edu/docs/iv/modules/hosp/admissions.html}{MIMIC-IV admissions documentation}.

\phead{Acute heart failure.}The reference used the billed codes I50.21, I50.23, I50.31, I50.33, I50.41, I50.43, I50.811, and I50.813. Labels 1 (positive) and $-1$ (HPI exclusion) both counted as recognition of acute heart failure. Of 207 recognized billed positives, 19 were labeled $-1$ and 188 were labeled 1. One billed negative received 1. Billing codes identify diagnoses for the hospitalization. Verifying the $-1$ exclusion requires checking whether the diagnosis was already established in the history of present illness.

\begin{table*}[t]
\centering
\small
\begin{tabular}{@{}lrr@{}}
\toprule
Task & Sensitivity (95\% Wilson CI) & Specificity (95\% Wilson CI) \\
\midrule
In-hospital mortality & 248/250, 99.2\% (97.1--99.8) & 250/250, 100\% (98.5--100) \\
Acute heart failure recognition & 207/250, 82.8\% (77.6--87.0) & 249/250, 99.6\% (97.8--99.9) \\
\bottomrule
\end{tabular}
\caption{Sensitivity and specificity of note-labeling prompts against MIMIC-IV v2.2 references. Each row uses 500 admissions balanced by reference status. A valid label was returned for every summary. Intervals are in percent. ICD-10-CM code agreement is reported in Table~\ref{tab:mimic-icd-check}.}
\label{tab:mimic-label-check}
\end{table*}

\section{ICD-10-CM reference coding}\label{sup:icd-coding}
\label{app:icd-reference-coding}

\begin{figure*}[t]
\centering
\includegraphics[width=.92\linewidth]{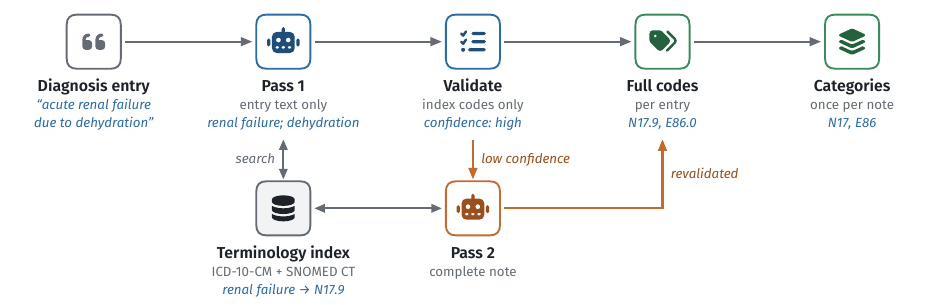}
\caption{The two-pass ICD-10-CM coding pipeline. Blue italic text shows a worked example for one diagnosis entry. The first pass uses only the entry; if the coding model reports low confidence, a second pass searches again with the complete note. Both passes may select only codes and descriptions returned by the terminology index.}
\label{fig:icd}
\label{fig:icd-workflow}
\end{figure*}

A diagnosis entry, one free-text reference diagnosis from the note's Discharge Diagnosis section, can describe several conditions. Figure~\ref{fig:icd-workflow} shows how \emph{acute renal failure due to dehydration} yields two codes (N17.9 and E86.0) and two three-character categories (N17 and E86).

\phead{Selecting reference codes.}The first pass used only the diagnosis entry. The coding model, GPT-5.4, identified up to two independently codable conditions and issued three search queries per condition. A local terminology index (SQLite FTS5) contained official ICD-10-CM descriptions and SNOMED CT terms mapped to ICD-10-CM \citep{nlm_map,nlm2012}. For example, \emph{acute kidney injury} and \emph{acute renal failure} can both retrieve N17.9 through SNOMED CT concept 14669001 \citep{ncbo_aki}. The index prioritized matches to all query-token prefixes, allowed partial matches, and retained the source and conditions of each mapping.

If the coding model reported low confidence in how to split the entry or which code to select, a second pass used the complete corrected note, the first-pass queries and selections, and five new queries per condition. Each pass allowed up to 20 model turns. GPT-5.4 Mini completed coding requests that GPT-5.4 did not finish. A conditional mapping, which applies only under a stated condition, could be selected only when the entry or, in the second pass, the note stated that condition. A validator enforced the limit on codable conditions, accepted only code--description pairs returned during that pass, and removed duplicates. The dataset stores the full codes. Scoring counts each three-character category once per note.

Of 14,963 entries, 1,220 (8.15\%) entered the second pass and 520 remained low-confidence. The reference labels include validated codes at every confidence level. The reference sets used for scoring averaged 3.35 ICD-10-CM categories and 3.10 normalized free-text names per note, with 1,249 distinct categories and 13,204 distinct names.

\phead{Checking the released labels against the search records.}Implementation checks confirmed that the search tool had read-only access to the terminology index and that the validator rejected a proposed code and description if the search had never returned that pair. A consistency check compared 75 code selections with the saved search results and reconstructed the code sets for 26 notes. All 26 reconstructed sets matched the released labels. A separate development review assessed whether the codes were clinically adequate (Table~\ref{tab:development-agreement}).

\phead{Development.}Two retrieval pilots on 100 diagnosis entries used an exact phrase search of the official ICD-10-CM descriptions and approximate matching with RapidFuzz \citep{bachmann2025}. GPT-6.2 Sol judged that their candidate lists contained an adequate code or combination of codes for 31 and 43 of the 100 entries, respectively. We therefore built the terminology index and the two-pass pipeline. During development, OpenAI Codex, an LLM coding agent, rated the codes selected by the two-pass pipeline adequate for 83 of the 100 entries. The primary annotator, assessing the same entries without these ratings, judged 96 clinically adequate (Table~\ref{tab:development-agreement}). ES Table~F.2 and ES~S.6 give the development comparison and the prompts.

\subsection{External check on MIMIC-IV diagnosis entries}
\label{app:mimic-icd-check}

MIMIC-IV-Note v2.2 discharge summaries were linked to MIMIC-IV v2.2 billing records by patient and admission identifiers \citep{johnson2023mimiciv,johnson2023note}. Deterministic sampling selected ten clinician-written diagnosis entries from each of ten ICD-10-CM categories, with one entry per patient. Eligible admissions had a single billed code in the target category and a corresponding phrase in the discharge diagnosis section. Summaries containing the literal billed code were excluded.

The external check used GPT-5.4 (snapshot \texttt{2026-03-05}, reasoning disabled) with the first- and second-pass prompts and the terminology index of the benchmark. The first pass received only the diagnosis entry. The full summary was available for a second pass if confidence was low. The billed code was withheld from GPT-5.4 and used for scoring. An entry matched at the category level if any returned code shared the first three characters of the billed code. Full-code agreement required that the returned set contain the exact billed code.

The first pass returned valid codes for all 100 entries. Category agreement was 100/100 (95\% Wilson CI 96.3--100\%), with ten matches in each category. Full-code agreement was 70/100 (95\% Wilson CI 60.4--78.1\%). The index lacked the billed codes for eleven entries. These codes were \texttt{E78.0} (1), \texttt{I48.2} (2), \texttt{K35.2} (2), \texttt{K35.20} (1), and \texttt{N18.3} (5). Full-code agreement among entries whose billed code was in the index was 70/89 (78.7\%). The agreement estimates apply to the selected entries with documented phrases corresponding to their billed category.

\begin{table*}[t]
\centering
\small
\begin{tabular}{@{}llrr@{}}
\toprule
Category & Diagnosis group & Category match & Full-code match \\
\midrule
I10 & Essential hypertension & 10/10 & 10/10 \\
I21 & Acute myocardial infarction & 10/10 & 6/10 \\
K35 & Acute appendicitis & 10/10 & 4/10 \\
E11 & Type 2 diabetes mellitus & 10/10 & 6/10 \\
I48 & Atrial fibrillation or flutter & 10/10 & 5/10 \\
N18 & Chronic kidney disease & 10/10 & 4/10 \\
I50 & Heart failure & 10/10 & 8/10 \\
N17 & Acute kidney injury & 10/10 & 10/10 \\
J44 & Chronic obstructive pulmonary disease & 10/10 & 8/10 \\
E78 & Lipoprotein disorders & 10/10 & 9/10 \\

\midrule
\multicolumn{2}{@{}l}{All entries} & 100/100 & 70/100 \\
\bottomrule
\end{tabular}
\caption{Agreement between the two-pass ICD-10-CM coding pipeline and the billed code for selected MIMIC-IV discharge diagnosis entries. Both match columns count entries with at least one returned code that matches at the indicated level.}
\label{tab:mimic-icd-check}
\end{table*}

\section{Clinical matching of free-text diagnoses}\label{sup:clinical-scoring}
\label{app:clinical-matching}

Clinical matching has two stages, shortlisting and adjudication by an LLM judge. Appendix~\ref{app:diagnosis-judge-prompts} gives the Stage~2 judge prompt, and ES~T.1 gives both prompts.

\subsection{Matching procedure}

\phead{Stage 1. Shortlisting.}GPT-5.4 with reasoning disabled received the predicted and reference lists as List A and List B, blinded to which list contained the predictions. It returned index pairs for diagnoses that were broadly related and in the same medical domain. A diagnosis could appear in multiple pairs, which allowed the judge to adjudicate plausible alternatives. GPT-5.4 used only the two diagnosis lists.

\phead{Stage 2. Clinical adjudication.}GPT-6.2 Sol with medium reasoning received one predicted diagnosis, one reference diagnosis, and the complete corrected note for each shortlisted pair. We adapted the \href{https://github.com/microsoft/sdbench/blob/304ce9625a046cea97d64e3b1ba5d19217b5095c/sdbench/prompts/check_diagnosis/v4_reasoning_with_tests/prompt.yaml}{five-point SDBench rubric} \citep{nori2026} to use the discharge note as case context and to omit the log of tests, with results, that the diagnostic agent ordered in SDBench. The judge assessed disease entity, cause, anatomical site, specificity, and completeness. A 5 indicated clinical equivalence or supported added detail, and a 4 indicated a mostly correct diagnosis with minor omissions or differences. Lower scores indicated greater clinical disagreement.

\phead{List-level scoring.}Pairs scoring 4 or 5 qualified for maximum bipartite matching. Each matched pair contributed one true positive. Unmatched predicted and reference items contributed false positives and false negatives, respectively. Micro-precision, micro-recall, and micro-F1 pooled those counts across notes. Subset accuracy required every item in both lists to be matched.

\subsection{Pilot checks and full evaluation}

\phead{Stage 1 review.}On 100 pilot notes, the predicted and reference lists yielded 1,866 possible pairs. GPT-5.4 shortlisted 396 pairs and GPT-6.2 Sol shortlisted 370. GPT-5.4 shortlisted diagnosis pairs in the full evaluation.

A medical student reviewed 22 pairs that GPT-5.4 did not shortlist in a later run. The student marked 9 pairs as broadly related and 13 as unrelated. The review covered selected omissions; these counts describe the reviewed pairs only. Because pairs that are not shortlisted never reach the Stage 2 judge, clinical matching can miss a clinically equivalent pair at this step.

\phead{Stage 2 agreement with the primary annotator.}The primary annotator scored 100 predicted--reference diagnosis pairs on the five-point rubric. Table~\ref{tab:diagnosis-scoring-agreement} gives the agreement with each candidate judge for the binary match decision and the exact score.

\begin{table}[!ht]
\centering
\small
\setlength{\tabcolsep}{3pt}
\begin{tabular}{@{}lrr@{}}
\toprule
Agreement measure & GPT-5.4 & GPT-6.2 Sol \\
\midrule
Match decision at scores 4--5 & 92/100 (92\%) & 99/100 (99\%) \\
Exact 1--5 score & 79/100 (79\%) & 86/100 (86\%) \\
\bottomrule
\end{tabular}
\caption{Agreement with the primary annotator in the 100-pair review. Scores of 4 or 5 qualify as a match. The full evaluation uses GPT-6.2 Sol as the Stage~2 judge.}
\label{tab:diagnosis-scoring-agreement}
\end{table}

\phead{Agreement between candidate judges.}GPT-5.4 and GPT-6.2 Sol, both with medium reasoning, scored the same 396 pairs from 100 notes. The judges' exact scores agreed on 336 pairs (84.8\%), and their match decisions agreed on 375 (94.7\%).

\phead{Distribution of judge scores.}Across 82,127 predicted lists (4,831 notes, 17 settings), Stage 1 shortlisted 326,689 of 1,590,161 possible prediction--reference pair occurrences (20.5\%). Of the 138,146 distinct shortlisted pairs, counting each distinct pair of diagnosis texts once per note, 43,673 (31.6\%) scored 4 or 5 and qualified for matching. Score 2 was the most frequent (42.7\%). Counting a pair each time it appeared in a predicted list yielded 135,749 qualifying occurrences. Maximum bipartite matching retained 120,338 because each prediction and each reference diagnosis could contribute at most one match per predicted list. ES Figure~I.1 shows the full score distribution.

\section{Per-setting outcome-prediction results}\label{sup:forecast-results}
\label{app:zero-shot-results}

Table~\ref{tab:forecasting} gives the results of all settings, baselines, and fine-tuned models, with precision and recall for binary outcomes and diagnoses; Figure~\ref{fig:results} shows 14 of its 28 rows and, for zero-shot MedGemma, the tuned precision, recall, and F1 of Table~\ref{tab:ft-medgemma-pr}, the LOS accuracy of the zero-shot comparator in Appendix~\ref{app:finetuning} (9.64\%), and the other values of the MedGemma row. In the other tables, boldface identifies the best prompted setting in each metric column, including ties at the reported precision. Lower mean absolute error (MAE) is better. Table~\ref{tab:forecast-models} lists the model settings.

\begin{table*}[t]
\centering
\scriptsize
\setlength{\tabcolsep}{1.5pt}
\begin{tabular*}{\textwidth}{@{\extracolsep{\fill}}l*{20}{r}@{}}
\toprule
& \multicolumn{3}{c}{OR} & \multicolumn{3}{c}{Mort.} & \multicolumn{3}{c}{Sepsis} & \multicolumn{3}{c}{Any AOF} & LOS & \multicolumn{3}{c}{ICD} & \multicolumn{3}{c}{Dx} & Insight \\
\cmidrule(lr){2-4}\cmidrule(lr){5-7}\cmidrule(lr){8-10}\cmidrule(lr){11-13}\cmidrule(lr){15-17}\cmidrule(lr){18-20}
Model & P & R & F1 & P & R & F1 & P & R & F1 & P & R & F1 & Acc. & P & R & F1 & P & R & F1 & R \\
\midrule
Frequency & 56.2 & 100 & 72.0 & 3.3 & 100 & 6.4 & 1.5 & 100 & 3.0 & 4.4 & 100 & 8.5 & 10.9 & 3.5 & 3.1 & 3.3 & \textemdash & \textemdash & \textemdash & \textemdash \\
TF-IDF & 74.4 & 85.3 & 79.5 & 12.4 & 34.4 & 18.2 & 13.8 & 36.5 & 20.1 & 23.9 & 46.7 & 31.6 & 4.2 & 28.9 & 25.8 & 27.3 & \textemdash & \textemdash & \textemdash & \textemdash \\
\midrule
GPT-5.4 & 89.4 & 82.3 & 85.7 & 15.3 & 60.0 & 24.4 & 12.9 & 66.2 & 21.6 & 15.0 & 76.7 & 25.0 & 13.0 & 43.1 & 43.0 & 43.1 & 31.1 & 46.5 & 37.3 & 44.4 \\
GPT-5.4 Mini & 84.4 & 82.6 & 83.5 & 13.9 & 55.0 & 22.2 & 12.6 & 64.9 & 21.1 & 15.9 & 62.9 & 25.4 & 8.9 & 37.7 & 38.2 & 38.0 & 27.6 & 44.3 & 34.0 & 41.1 \\
GPT-5.4 Nano & 85.1 & 67.7 & 75.4 & 8.2 & 85.6 & 15.0 & 9.9 & 73.0 & 17.4 & 15.1 & 71.0 & 24.8 & 5.5 & 29.8 & 36.3 & 32.7 & 16.7 & 45.8 & 24.5 & 38.8 \\
GPT-6.1 Sol & 84.7 & 91.9 & 88.2 & 25.8 & 44.4 & 32.6 & 14.9 & 77.0 & 25.0 & 18.2 & 79.0 & 29.6 & 15.9 & 42.7 & 52.4 & 47.1 & 40.7 & 51.1 & 45.3 & 40.7 \\
GPT-6.1 Terra & 84.7 & 90.4 & 87.5 & 25.8 & 43.1 & 32.3 & 10.1 & 75.7 & 17.8 & 11.0 & 92.9 & 19.6 & 14.1 & 33.3 & 51.7 & 40.5 & 37.3 & 49.5 & 42.5 & 35.1 \\
GPT-6 Luna & 82.8 & 84.8 & 83.8 & 13.5 & 65.6 & 22.4 & 8.6 & 77.0 & 15.6 & 12.9 & 87.1 & 22.5 & 9.0 & 36.6 & 43.6 & 39.8 & 31.2 & 46.2 & 37.2 & 38.2 \\
GPT-6.2 Sol (low) & 86.2 & 89.3 & 87.7 & 27.7 & 40.0 & 32.7 & 17.9 & 70.3 & 28.5 & 18.4 & 79.0 & 29.8 & 17.6 & 43.3 & 51.5 & 47.0 & 44.8 & 50.1 & 47.3 & 38.8 \\
GPT-6.2 Sol (medium) & 86.1 & 89.9 & 87.9 & 27.2 & 45.6 & 34.1 & 18.2 & 71.6 & 29.0 & 18.3 & 80.5 & 29.8 & 16.9 & 46.3 & 51.4 & 48.7 & 45.4 & 51.1 & 48.1 & 39.4 \\
GPT-6.2 Sol (high) & 86.1 & 90.1 & 88.0 & 27.8 & 49.4 & \textbf{35.6} & 19.3 & 77.0 & \textbf{30.9} & 19.0 & 79.0 & 30.7 & 18.2 & 46.8 & 51.4 & \textbf{49.0} & 45.8 & 51.3 & \textbf{48.4} & 41.4 \\
GPT-6.2 Astra (low) & 84.6 & 93.2 & 88.7 & 24.6 & 54.4 & 33.9 & 12.9 & 79.7 & 22.2 & 18.5 & 81.4 & 30.2 & 18.5 & 42.8 & 52.4 & 47.1 & 43.1 & 52.4 & 47.3 & 39.7 \\
GPT-6.2 Astra (high) & 84.4 & 93.6 & 88.8 & 25.0 & 57.5 & 34.8 & 12.0 & 79.7 & 20.8 & 18.7 & 80.5 & 30.4 & \textbf{19.5} & 44.9 & 52.8 & 48.5 & 44.0 & 52.3 & 47.8 & 41.7 \\
GPT-6.3 Astra (high) & 87.2 & 90.8 & \textbf{89.0} & 29.0 & 45.6 & 35.4 & 16.7 & 78.4 & 27.5 & 20.4 & 76.2 & \textbf{32.2} & 18.6 & 36.1 & 58.8 & 44.8 & 35.7 & 55.6 & 43.5 & 43.5 \\
Claude Sonnet 5 (off) & 80.9 & 88.1 & 84.4 & 20.8 & 33.1 & 25.5 & 10.9 & 73.0 & 19.0 & 11.5 & 85.7 & 20.3 & 12.5 & 33.9 & 39.8 & 36.6 & 30.8 & 48.8 & 37.8 & 46.4 \\
Claude Sonnet 5 (medium) & 79.5 & 90.8 & 84.8 & 18.3 & 48.1 & 26.5 & 10.0 & 73.0 & 17.6 & 9.7 & 84.3 & 17.4 & 10.5 & 40.3 & 40.8 & 40.5 & 33.0 & 49.4 & 39.6 & 46.1 \\
Claude Opus 4.7 & 77.1 & 95.7 & 85.4 & 19.4 & 53.8 & 28.5 & 6.7 & 83.8 & 12.4 & 11.8 & 89.5 & 20.9 & 14.6 & 29.1 & 47.5 & 36.1 & 23.4 & 54.2 & 32.6 & \textbf{47.3} \\
Claude Opus 4.8 (off) & 79.2 & 92.7 & 85.4 & 15.8 & 64.4 & 25.4 & 6.0 & 82.4 & 11.1 & 9.4 & 93.3 & 17.1 & 12.7 & 27.0 & 50.0 & 35.1 & 23.2 & 54.6 & 32.6 & 45.9 \\
Claude Opus 4.8 (medium) & 82.7 & 90.5 & 86.4 & 17.0 & 51.3 & 25.5 & 5.2 & 86.5 & 9.9 & 9.6 & 92.9 & 17.4 & 15.1 & 33.3 & 52.3 & 40.7 & 24.1 & 55.2 & 33.5 & 45.6 \\
Gemma 4 (off) & 89.0 & 72.1 & 79.6 & 20.8 & 39.4 & 27.2 & 12.7 & 68.9 & 21.4 & 14.3 & 81.0 & 24.3 & 12.7 & 35.6 & 30.2 & 32.7 & 38.1 & 38.9 & 38.5 & 31.4 \\
Gemma 4 (on) & 85.4 & 84.2 & 84.8 & 17.2 & 44.4 & 24.8 & 9.9 & 79.7 & 17.6 & 12.8 & 87.6 & 22.3 & 13.4 & 37.6 & 38.4 & 38.0 & 43.1 & 37.6 & 40.2 & 29.1 \\
MedGemma & 77.7 & 85.2 & 81.3 & 7.0 & 86.9 & 13.0 & 8.8 & 73.0 & 15.8 & 10.8 & 84.3 & 19.2 & 10.4 & 8.8 & 15.0 & 11.1 & 12.3 & 43.1 & 19.1 & 32.7 \\
Qwen2.5 & 88.9 & 70.5 & 78.6 & 12.9 & 45.0 & 20.0 & 10.2 & 63.5 & 17.6 & 12.3 & 83.3 & 21.5 & 0.7 & 22.3 & 19.0 & 20.6 & 23.1 & 38.1 & 28.8 & 32.7 \\
\midrule
Qwen3.5-9B & 77.7 & 83.0 & 80.3 & 15.9 & 40.6 & 22.8 & 43.1 & 29.7 & 35.2 & 21.2 & 30.5 & 25.0 & 2.7 & 0.6 & 20.6 & 1.2$^{*}$ & 29.6 & 37.2 & 33.0 & \textemdash \\
Qwen3.5-9B (fine-tuned) & 82.7 & 88.9 & 85.7 & 21.4 & 30.0 & 25.0 & 37.2 & 21.6 & 27.4 & 35.7 & 42.4 & 38.8 & 10.0 & 22.6 & 34.6 & 27.4 & 36.7 & 41.0 & 38.7 & \textemdash \\
Qwen3.5-27B & 79.3 & 86.6 & 82.8 & 17.6 & 36.3 & 23.7 & 32.0 & 32.4 & 32.2 & 25.5 & 46.2 & 32.9 & 9.3 & 9.6 & 28.0 & 14.3 & 29.8 & 43.1 & 35.3 & \textemdash \\
Qwen3.5-27B (fine-tuned) & 84.2 & 89.8 & 86.9 & 26.4 & 28.8 & 27.5 & 36.4 & 32.4 & 34.3 & 42.9 & 49.0 & 45.8 & 10.1 & 34.7 & 38.7 & 36.6 & 39.1 & 43.5 & 41.2 & \textemdash \\
MedGemma (fine-tuned) & 85.4 & 85.7 & 85.5 & 22.2 & 24.4 & 23.2 & 44.2 & 31.1 & 36.5 & 29.7 & 50.5 & 37.4 & 7.3 & 22.0 & 20.6 & 21.3 & 35.3 & 42.3 & 38.5 & \textemdash \\
\bottomrule
\end{tabular*}
\caption{Results (\%) of baselines and of zero-shot and fine-tuned LLMs. OR (operating-room surgery), Mort.\ (in-hospital mortality), Sepsis, and Any AOF (any acute organ failure) report precision (P), recall (R), and F1 of the positive class. LOS reports exact accuracy (Acc.) of postoperative length of stay, ICD and Dx micro-averaged scores on ICD-10-CM categories and on free-text diagnoses with clinical matching, and Insight micro-recall of reference insights. Frequency (positive for binary outcomes) and TF-IDF are baselines (\S\ref{sec:forecasting}). Parentheses mark fine-tuning, reasoning effort, or thinking mode (Appendix~\ref{app:forecast-models}). For binary outcomes, the 21 zero-shot settings are scored on generated answers, and TF-IDF and the last five rows on thresholds tuned within the training folds (Appendix~\ref{app:finetuning}; zero-shot MedGemma with thresholds in Table~\ref{tab:ft-medgemma}). Binary-outcome values are rounded from counts and can differ by 0.1 from rounding the two-decimal values of Table~\ref{tab:zero-shot-binary}. Bold marks the best F1, Acc., and Insight of the 21 settings, including ties. $^{*}$See Appendix~\ref{app:finetuning}.}
\label{tab:forecasting}
\end{table*}

\subsection{Binary outcomes}
\label{app:binary-scoring}
Tables~\ref{tab:zero-shot-binary} and~\ref{tab:zero-shot-organ} report positive-class F1 by setting. Scores use the eligible notes with usable predictions, that is, outputs that follow the required response format or from which deterministic format recovery extracts an unambiguous answer (Appendix~\ref{app:forecast-models}). The always-positive baseline is $2P/(N+P)$ for $P$ positives among $N$ eligible notes. MedGemma had six unusable mortality outputs, and Gemma~4 (on) and GPT-5.4 Nano had 19 and 3 unusable sepsis outputs. All other setting--outcome pairs had usable predictions for every eligible note. For Claude Sonnet 5 and Gemma 4, enabling thinking increased surgery F1 and lowered sepsis and Any AOF F1; apart from Gemma's surgery F1 (+5.2 points), the changes in surgery, sepsis, and Any AOF F1 are smaller than the half-widths of the bootstrap intervals of the best setting for each outcome (Table~\ref{tab:zero-shot-overview}).

\begin{table}[!ht]
\centering
\small
\setlength{\tabcolsep}{2.75pt}
\begin{tabular}{@{}lrrrr@{}}
\toprule
Model & OR & Mort. & Sepsis & Any AOF \\
\midrule
GPT-5.4 & 85.70 & 24.43 & 21.63 & 25.04 \\
GPT-5.4 Mini & 83.48 & 22.19 & 21.05 & 25.36 \\
GPT-5.4 Nano & 75.40 & 15.00 & 17.39 & 24.83 \\
GPT-6.1 Sol & 88.16 & 32.64 & 25.00 & 29.62 \\
GPT-6.1 Terra & 87.50 & 32.32 & 17.78 & 19.62 \\
GPT-6 Luna & 83.80 & 22.36 & 15.55 & 22.52 \\
GPT-6.2 Sol (low) & 87.70 & 32.74 & 28.49 & 29.80 \\
GPT-6.2 Sol (medium) & 87.95 & 34.11 & 28.96 & 29.83 \\
GPT-6.2 Sol (high) & 88.04 & \textbf{35.59} & \textbf{30.89} & 30.68 \\
GPT-6.2 Astra (low) & 88.66 & 33.92 & 22.22 & 30.21 \\
GPT-6.2 Astra (high) & 88.77 & 34.85 & 20.85 & 30.37 \\
GPT-6.3 Astra (high) & \textbf{88.98} & 35.44 & 27.49 & \textbf{32.19} \\
Claude Sonnet 5 (off) & 84.38 & 25.54 & 19.01 & 20.34 \\
Claude Sonnet 5 (medium) & 84.76 & 26.51 & 17.59 & 17.35 \\
Claude Opus 4.7 & 85.43 & 28.48 & 12.45 & 20.88 \\
Claude Opus 4.8 (off) & 85.44 & 25.37 & 11.13 & 17.13 \\
Claude Opus 4.8 (medium) & 86.41 & 25.51 & 9.88 & 17.37 \\
Gemma 4 (off) & 79.64 & 27.21 & 21.38 & 24.25 \\
Gemma 4 (on) & 84.81 & 24.83 & 17.56 & 22.32 \\
MedGemma & 81.29 & 12.97 & 15.77 & 19.20 \\
Qwen2.5 & 78.62 & 20.00 & 17.60 & 21.46 \\
\midrule
Always positive & 71.98 & 6.41 & 3.04 & 8.46 \\
TF-IDF model & 79.49 & 18.24 & 20.07 & 31.61 \\
\bottomrule
\end{tabular}
\caption{Positive-class F1 (\%) for operating-room surgery (OR), in-hospital mortality (Mort.), sepsis, and Any AOF. The Any AOF column scores all 4,756 eligible notes. Bold marks the best prompted setting; Appendix~\ref{app:baselines} describes the TF-IDF baseline.}
\label{tab:zero-shot-binary}
\end{table}

\begin{table}[!ht]
\centering
\small
\setlength{\tabcolsep}{3pt}
\begin{tabular}{@{}lrrrr@{}}
\toprule
Model & AHF & ALI & AKI & ALF \\
\midrule
GPT-5.4 & 21.36 & 9.69 & 24.38 & \textbf{29.41} \\
GPT-5.4 Mini & 17.86 & 8.28 & 22.54 & 22.58 \\
GPT-5.4 Nano & 12.01 & 3.04 & 17.60 & 8.89 \\
GPT-6.1 Sol & 19.89 & 5.13 & \textbf{27.61} & 10.75 \\
GPT-6.1 Terra & 14.07 & 3.53 & 16.20 & 10.58 \\
GPT-6 Luna & 15.38 & 2.90 & 14.68 & 12.40 \\
GPT-6.2 Sol (low) & 19.89 & 5.98 & 24.65 & 8.49 \\
GPT-6.2 Sol (medium) & 17.56 & 5.52 & 25.88 & 8.15 \\
Claude Sonnet 5 (off) & \textbf{22.56} & \textbf{9.78} & 26.12 & 21.62 \\
Claude Sonnet 5 (medium) & 19.39 & 6.37 & 18.84 & 15.58 \\
Claude Opus 4.7 & 16.78 & 3.67 & 21.67 & 19.35 \\
Claude Opus 4.8 (off) & 11.56 & 2.33 & 18.29 & 9.95 \\
Claude Opus 4.8 (medium) & 11.23 & 2.73 & 18.57 & 9.62 \\
Gemma 4 (off) & 18.04 & 4.98 & 26.59 & 14.95 \\
Gemma 4 (on) & 14.79 & 4.38 & 19.11 & 8.33 \\
MedGemma & 12.87 & 2.66 & 17.77 & 8.94 \\
Qwen2.5 & 15.76 & 5.64 & 25.04 & 14.81 \\
\midrule
Always positive & 1.78 & 0.58 & 6.51 & 0.45 \\
TF-IDF model & 23.14 & 11.90 & 25.97 & 21.05 \\
\bottomrule
\end{tabular}
\caption{Positive-class F1 (\%) for acute heart failure (AHF), acute lung injury (ALI), acute kidney injury (AKI), and acute liver failure (ALF). Bold marks the best prompted setting; Appendix~\ref{app:baselines} describes the TF-IDF baseline. GPT-6.2 Sol (high), GPT-6.2 Astra (low), GPT-6.2 Astra (high), and GPT-6.3 Astra (high) were not run on these outcomes.}
\label{tab:zero-shot-organ}
\end{table}

\subsection{Postoperative length of stay}
\label{app:pod-scoring}
Each setting predicted postoperative LOS with Prompt~\promptlink{S9} in two runs. Because the full-cohort run included all 4,831 notes, models also had to predict whether an operation would take place and return \texttt{None} if not. The surgery-positive run included only the 2,716 hospitalizations with a positive operating-room surgery label. Both runs included the 1,793 surgical hospitalizations with an unknown LOS (labeled $-1$), which were excluded from scoring. The known-LOS scores of both runs therefore use the same 923 hospitalizations. A third score uses the full-cohort predictions and also includes the 2,115 notes without surgery, for a total of 3,038. A prediction of \texttt{None} counts as correct on notes without surgery at every tolerance.

Exact accuracy and accuracy within one and two days use all eligible notes in each subset. Missing or unusable predictions count as misses, as does \texttt{None} for a hospitalization with a known LOS. Because MAE uses only the numeric predictions for hospitalizations with a known LOS, its denominator varies by setting (Table~\ref{tab:zero-shot-pod}).

Of 2,716 surgical hospitalizations, 923 (34.0\%) had a known LOS (mean 11.33 days, SD 16.87, median 7, interquartile range 3--12). In the surgery-positive run, GPT-6.2 Astra (high) was within two days on 54.50\% of eligible hospitalizations and had a 5.41-day MAE on 878 numeric predictions. On the 3,038 notes with a known LOS or without surgery, Qwen2.5 had the highest exact accuracy (69.65\%), barely above the 69.62\% obtained by always predicting no surgery (2,115 of 3,038), and it predicted the exact LOS for only 6 of the 923 hospitalizations with a known LOS.

\begin{table*}[t]
\centering
\small
\setlength{\tabcolsep}{3.5pt}
\begin{tabular}{@{}lrrrrrrrrrrr@{}}
\toprule
& \multicolumn{7}{c}{Full-cohort run ($N=4{,}831$)} & \multicolumn{4}{c}{Surgery-positive run ($N=2{,}716$)} \\
\cmidrule(lr){2-8}\cmidrule(lr){9-12}
& \multicolumn{3}{c}{\shortstack{Known LOS or\\no surgery (3,038)}} & \multicolumn{4}{c}{Known LOS (923)} & \multicolumn{4}{c}{Known LOS (923)} \\
\cmidrule(lr){2-4}\cmidrule(lr){5-8}\cmidrule(lr){9-12}
Model & Exact & $\pm 1$ & $\pm 2$ & Exact & $\pm 1$ & $\pm 2$ & MAE & Exact & $\pm 1$ & $\pm 2$ & MAE \\
\midrule
GPT-5.4 & 54.74 & 60.01 & 64.32 & 13.00 & 30.34 & 44.53 & 6.94 & 12.24 & 30.77 & 44.75 & 6.97 \\
GPT-5.4 Mini & 55.53 & 58.85 & 61.98 & 8.88 & 19.83 & 30.12 & 7.96 & 9.21 & 19.83 & 29.69 & 7.91 \\
GPT-5.4 Nano & 60.11 & 62.87 & 64.68 & 5.53 & 14.63 & 20.59 & 9.03 & 5.31 & 15.06 & 23.51 & 7.94 \\
GPT-6.1 Sol & 54.08 & 58.92 & 63.33 & 15.93 & 31.85 & 46.37 & 6.48 & 15.82 & 32.07 & 47.56 & 5.99 \\
GPT-6.1 Terra & 53.23 & 58.59 & 62.97 & 14.08 & 31.74 & 46.15 & 6.45 & 14.63 & 30.12 & 43.66 & 6.36 \\
GPT-6 Luna & 65.93 & 68.66 & 70.87 & 8.99 & 17.98 & 25.24 & 7.09 & 8.56 & 18.20 & 27.19 & 6.80 \\
GPT-6.2 Sol (low) & 58.89 & 64.29 & 68.53 & 17.55 & 35.32 & 49.30 & 5.87 & 17.77 & 35.21 & 48.86 & 5.96 \\
GPT-6.2 Sol (medium) & 56.35 & 61.98 & 66.56 & 16.90 & 35.43 & 50.49 & 5.81 & 17.77 & 36.29 & 50.49 & 5.73 \\
GPT-6.2 Sol (high) & 57.54 & 62.54 & 67.18 & 18.20 & 34.67 & 49.95 & 5.77 & 17.23 & 34.34 & 49.95 & 5.79 \\
GPT-6.2 Astra (low) & 55.17 & 60.80 & 65.57 & 18.53 & 37.05 & 52.76 & 5.52 & 17.88 & 36.51 & 51.46 & 5.87 \\
GPT-6.2 Astra (high) & 55.56 & 61.39 & 66.13 & \textbf{19.50} & \textbf{38.68} & \textbf{54.28} & 5.43 & \textbf{20.04} & \textbf{38.79} & \textbf{54.50} & 5.41 \\
GPT-6.3 Astra (high) & 61.88 & 67.91 & 72.61 & 18.63 & 38.46 & 53.95 & \textbf{5.32} & 18.42 & 36.40 & 52.55 & \textbf{5.40} \\
Claude Sonnet 5 (off) & 44.11 & 48.65 & 53.49 & 12.46 & 27.41 & 43.34 & 7.03 & 12.03 & 28.60 & 44.85 & 6.92 \\
Claude Sonnet 5 (medium) & 37.79 & 44.37 & 48.49 & 10.51 & 32.18 & 45.72 & 7.02 & 12.46 & 32.50 & 45.61 & 7.01 \\
Claude Opus 4.7 & 46.91 & 51.78 & 56.71 & 14.63 & 30.66 & 46.91 & 6.15 & 15.93 & 31.74 & 48.32 & 6.26 \\
Claude Opus 4.8 (off) & 63.36 & 67.15 & 71.00 & 12.68 & 25.14 & 37.81 & 5.71 & 12.24 & 25.03 & 38.68 & 5.81 \\
Claude Opus 4.8 (medium) & 57.01 & 61.65 & 65.14 & 15.06 & 30.34 & 41.82 & 6.21 & 14.52 & 29.69 & 40.74 & 6.01 \\
Gemma 4 (off) & 63.99 & 68.89 & \textbf{72.78} & 12.68 & 28.82 & 41.60 & 6.39 & 12.68 & 28.82 & 41.60 & 6.39 \\
Gemma 4 (on) & 58.20 & 63.03 & 67.25 & 13.43 & 29.36 & 43.23 & 6.55 & 13.54 & 29.69 & 44.10 & 6.60 \\
MedGemma & 49.24 & 54.21 & 58.36 & 10.40 & 26.76 & 40.41 & 7.51 & 9.86 & 28.17 & 39.98 & 7.48 \\
Qwen2.5 & \textbf{69.65} & \textbf{69.85} & 70.18 & 0.65 & 1.30 & 2.38 & 10.25 & 0.65 & 1.30 & 2.38 & 10.25 \\
\bottomrule
\end{tabular}
\caption{Postoperative length of stay (LOS). The top row gives run sizes. The second row gives accuracy denominators. The 3,038 eligible notes comprise the 923 hospitalizations with a known LOS and the 2,115 notes without surgery. All scores exclude the 1,793 surgical hospitalizations with an unknown LOS. Exact, $\pm$1, and $\pm$2 give the percentages correct within zero, one, and two days. A correct \texttt{None} on a note without surgery earns credit at every tolerance. Missing or unusable predictions count as misses, as does \texttt{None} for a hospitalization with a known LOS. Because mean absolute error (MAE, days) uses only the numeric predictions for hospitalizations with a known LOS, its denominator varies by setting.}
\label{tab:zero-shot-pod}
\end{table*}

\subsection{Discharge diagnoses}
\label{app:diagnosis-results}
For free-text diagnoses, we use two scores, exact matching of normalized names and clinical matching (Appendix~\ref{app:clinical-matching}). For ICD-10-CM categories and for both free-text scores, we report micro-precision, micro-recall, micro-F1, and subset accuracy, the share of notes whose predicted list matches the reference list exactly.

\begin{table*}[t]
\centering
\small
\setlength{\tabcolsep}{3pt}
\begin{tabular}{@{}lrrrrrrrrrrrr@{}}
\toprule
& \multicolumn{4}{c}{ICD-10-CM category match} & \multicolumn{4}{c}{Free text, exact names} & \multicolumn{4}{c}{Free text, clinical matching} \\
\cmidrule(lr){2-5}\cmidrule(lr){6-9}\cmidrule(lr){10-13}
Model & P & R & F1 & Sub. & P & R & F1 & Sub. & P & R & F1 & Sub. \\
\midrule
GPT-5.4 & 43.10 & 43.00 & 43.05 & 6.85 & 6.13 & 9.16 & 7.34 & 0.33 & 31.09 & 46.49 & 37.26 & 3.77 \\
GPT-5.4 Mini & 37.72 & 38.20 & 37.96 & 4.84 & 5.90 & 9.45 & 7.26 & 0.21 & 27.62 & 44.27 & 34.02 & 2.11 \\
GPT-5.4 Nano & 29.78 & 36.34 & 32.74 & 1.08 & 2.71 & 7.42 & 3.97 & 0.00 & 16.70 & 45.83 & 24.48 & 0.37 \\
GPT-6.1 Sol & 42.69 & 52.41 & 47.05 & 9.23 & 7.71 & 9.67 & 8.58 & 0.52 & 40.72 & 51.10 & 45.32 & 9.27 \\
GPT-6.1 Terra & 33.32 & 51.69 & 40.52 & 5.13 & 7.76 & 10.29 & \textbf{8.84} & 0.46 & 37.30 & 49.46 & 42.53 & 7.39 \\
GPT-6 Luna & 36.61 & 43.59 & 39.80 & 4.51 & 6.79 & 10.05 & 8.10 & 0.27 & 31.19 & 46.19 & 37.24 & 4.08 \\
GPT-6.2 Sol (low) & 43.25 & 51.54 & 47.03 & 8.82 & \textbf{8.30} & 9.28 & 8.77 & 0.60 & 44.78 & 50.06 & 47.28 & 10.31 \\
GPT-6.2 Sol (medium) & 46.27 & 51.36 & 48.68 & 10.70 & 8.04 & 9.03 & 8.50 & 0.66 & 45.43 & 51.05 & 48.08 & 10.72 \\
GPT-6.2 Sol (high) & \textbf{46.79} & 51.42 & \textbf{48.99} & 10.46 & 7.80 & 8.73 & 8.24 & \textbf{0.75} & \textbf{45.82} & 51.31 & \textbf{48.41} & 11.84 \\
GPT-6.2 Astra (low) & 42.78 & 52.39 & 47.10 & 9.48 & 6.96 & 8.45 & 7.63 & 0.56 & 43.11 & 52.36 & 47.29 & 10.52 \\
GPT-6.2 Astra (high) & 44.92 & 52.77 & 48.53 & \textbf{11.04} & 6.69 & 7.95 & 7.26 & 0.66 & 44.01 & 52.31 & 47.80 & \textbf{11.86} \\
GPT-6.3 Astra (high) & 36.15 & \textbf{58.84} & 44.79 & 6.02 & 6.17 & 9.61 & 7.52 & 0.68 & 35.71 & \textbf{55.60} & 43.49 & 7.78 \\
Claude Sonnet 5 (off) & 33.87 & 39.79 & 36.60 & 3.15 & 6.34 & 10.04 & 7.77 & 0.35 & 30.80 & 48.78 & 37.76 & 3.64 \\
Claude Sonnet 5 (medium) & 40.26 & 40.75 & 40.50 & 5.75 & 6.79 & 10.15 & 8.14 & 0.43 & 33.02 & 49.35 & 39.56 & 4.86 \\
Claude Opus 4.7 & 29.06 & 47.48 & 36.06 & 1.78 & 5.17 & 12.00 & 7.23 & 0.10 & 23.36 & 54.17 & 32.64 & 1.41 \\
Claude Opus 4.8 (off) & 27.03 & 49.96 & 35.08 & 2.05 & 5.13 & \textbf{12.06} & 7.20 & 0.14 & 23.24 & 54.63 & 32.60 & 2.15 \\
Claude Opus 4.8 (medium) & 33.26 & 52.27 & 40.65 & 3.04 & 5.24 & 12.04 & 7.30 & 0.10 & 24.05 & 55.22 & 33.50 & 2.01 \\
Gemma 4 (off) & 35.59 & 30.17 & 32.66 & 4.97 & 7.93 & 8.09 & 8.01 & 0.50 & 38.06 & 38.85 & 38.45 & 6.91 \\
Gemma 4 (on) & 37.59 & 38.38 & 37.98 & 5.71 & 8.03 & 7.00 & 7.48 & 0.62 & 43.14 & 37.61 & 40.18 & 9.46 \\
MedGemma$^{*}$ & 8.77 & 15.00 & 11.07 & 0.11 & 2.70 & 9.50 & 4.20 & 0.02 & 12.26 & 43.12 & 19.09 & 0.25 \\
Qwen2.5 & 22.32 & 19.04 & 20.55 & 0.12 & 5.90 & 9.72 & 7.34 & 0.14 & 23.13 & 38.07 & 28.77 & 1.30 \\
\bottomrule
\end{tabular}
\caption{Discharge diagnosis scores (\%). ICD-10-CM matches require identical three-character categories. Exact free-text matches require identical normalized names. Clinical matching uses maximum bipartite matching among shortlisted pairs rated 4 or 5 on the five-point SDBench rubric. Micro-precision (P), micro-recall (R), and micro-F1 (F1) pool matches, extra predictions, and missed diagnoses across notes. Subset accuracy (Sub.) requires every predicted and reference diagnosis in a note to match. $^{*}$MedGemma sampled ICD predictions (temperature 1.0, top-$p$ 0.95, at most 3,072 output tokens; Appendix~\ref{app:forecast-models}).}
\label{tab:zero-shot-diagnosis}
\end{table*}

MedGemma produced 4,532 usable ICD lists (93.81\% of 4,831 notes). Across these lists, exact matching of distinct three-character ICD-10-CM categories yielded 2,246 true positives, 23,351 false positives, and 12,724 false negatives. Lists averaged 5.65 categories (median 3). Of 489 responses that reached the token limit, 270 were recovered. The 219 unrecovered responses and 80 with other format errors were excluded from the ICD scores. Counting the unusable responses as empty lists gives 10.75\% micro-F1. On the 4,681 notes outside the 150-note pilot (Appendix~\ref{app:forecast-models}), micro-F1 was 10.65\%.

\subsection{Rare binary outcomes}
Table~\ref{tab:rare-outcome-counts} gives, for each rare binary outcome, the counts, precision, and recall of the setting with the highest F1.

\begin{table*}[t]
\centering
\small
\setlength{\tabcolsep}{4pt}
\begin{tabular}{@{}llrrrrrrr@{}}
\toprule
Outcome & Highest-F1 setting & TP & FP & FN & Precision & Recall & F1 & Always-positive F1 \\
\midrule
Any AOF & GPT-6.3 Astra (high) & 160 & 624 & 50 & 20.4 & 76.2 & 32.19 & 8.46 \\
Sepsis & GPT-6.2 Sol (high) & 57 & 238 & 17 & 19.3 & 77.0 & 30.89 & 3.04 \\
Acute heart failure & Claude Sonnet 5 (off) & 30 & 193 & 13 & 13.5 & 69.8 & 22.56 & 1.78 \\
Acute lung injury & Claude Sonnet 5 (off) & 11 & 200 & 3 & 5.2 & 78.6 & 9.78 & 0.58 \\
Acute kidney injury & GPT-6.1 Sol & 127 & 632 & 34 & 16.7 & 78.9 & 27.61 & 6.51 \\
Acute liver failure & GPT-5.4 & 5 & 18 & 6 & 21.7 & 45.5 & 29.41 & 0.45 \\
\bottomrule
\end{tabular}
\caption{Zero-shot performance on rare binary outcomes. TP, FP, and FN count true positives, false positives, and false negatives. Precision, recall, and F1 are percentages. The always-positive baseline predicts positive for every eligible note.}
\label{tab:rare-outcome-counts}
\end{table*}

\subsection{Baselines and diagnoses extracted from the admission note}
\label{app:baselines}
We use the baselines to measure the performance attainable from label frequencies and from the wording of the admission note. All supervised baselines share five outer folds over the 4,831 notes (shuffled with seed 42 after sorting by PMC identifier). Each note is predicted once, by a model fit on the other four folds. We score the pooled held-out predictions under the eligibility rules of the prompted settings. Table~\ref{tab:baselines-summary} reports all baselines on the outcomes of Table~\ref{tab:forecasting}.

\begin{table*}[t]
\centering
\small
\setlength{\tabcolsep}{4pt}
\begin{tabular}{@{}lrrrrrrr@{}}
\toprule
& & & & & \multicolumn{2}{c}{LOS} & \\
\cmidrule(lr){6-7}
Baseline & OR & Mort. & Sepsis & Any AOF & Exact & ${\le}2$ days & ICD \\
\midrule
Always positive & 71.98 & 6.41 & 3.04 & 8.46 & --- & --- & --- \\
TF-IDF model & 79.49 & 18.24 & 20.07 & 31.61 & 4.23 & 21.45 & 27.26 \\
Training-fold modal LOS (day 5) & --- & --- & --- & --- & 10.94 & 38.35 & --- \\
Training-fold median LOS & --- & --- & --- & --- & 7.80 & 30.01 & --- \\
Three most frequent training-fold categories & --- & --- & --- & --- & --- & --- & 3.29 \\
Character n-gram span retrieval & --- & --- & --- & --- & --- & --- & 8.40 \\
SapBERT span retrieval & --- & --- & --- & --- & --- & --- & 8.48 \\
\bottomrule
\end{tabular}
\caption{Baseline results (\%) on the outcomes of Table~\ref{tab:forecasting}. OR, Mort., Sepsis, and Any AOF report positive-class F1. LOS reports exact accuracy and accuracy within two days on the 923 hospitalizations with a known LOS, and ICD reports micro-F1 on three-character ICD-10-CM categories across all 4,831 notes. The LOS baselines predict an LOS only for notes in which the TF-IDF surgery classifier predicts an operation, and a missing prediction counts as a miss. ES Table~J.9 gives precision, recall, and subset accuracy for the ICD-10-CM baselines.}
\label{tab:baselines-summary}
\end{table*}

\phead{TF-IDF features.}Each note contributes one document with the eight admission-note sections and their headers. The features are lowercase word unigrams and bigrams with a minimum document frequency of 2, sublinear term frequency, smoothed inverse document frequency, and L2 normalization, without stop-word removal or stemming. Vocabularies, fit separately on each outer training split, have 69,018 to 69,727 terms.

\phead{Binary outcomes.}Eight logistic-regression classifiers (L2 penalty, $C=1$, balanced class weights) cover surgery, mortality, sepsis, the four organ failures, and Any AOF, each trained on the eligible notes of the training split. Each classifier predicts positive at or above a decision threshold chosen within the outer training split. The threshold maximizes positive-class F1 on out-of-fold decision scores pooled over three inner folds of the training split, stratified by the outcome, with the vectorizer and classifier refit within each inner fold and the highest threshold kept on ties. The final classifier is then refit on the full training split. Table~\ref{tab:zero-shot-organ} gives the TF-IDF results for the four organ failures, and Table~\ref{tab:paired-baselines} compares each classifier with the leading prompted setting on the same notes.

\phead{Postoperative LOS.}A ridge regression ($\alpha=1$) on the same features, trained on the surgical hospitalizations with a known LOS, predicts the LOS, rounded to the nearest nonnegative integer. The training-fold median and modal LOS baselines predict the median or the mode of the known LOS values in the training folds. The mode was 5 days in all five folds, and the median was 7 days in four folds and 6 in one. With the operation predicted, as in the full-cohort run, a baseline predicts an LOS only when the TF-IDF surgery classifier predicts an operation (Table~\ref{tab:baselines-summary}). The classifier predicted no operation for 125 of the 923 hospitalizations with a known LOS. With the operation known, as in the surgery-positive run, exact accuracy was 8.45\% for the median, 12.03\% for the mode, and 4.88\% for the TF-IDF model.

\phead{ICD-10-CM categories.}The frequency baseline predicts the three most common categories of the training folds for every held-out note; three was the median number of reference categories per note in every training fold. The TF-IDF model is a multi-output ridge regression ($\alpha=1$) with one target per category seen in the training folds, and it predicts the three highest-scoring categories for each note. The TF-IDF model's recall was 4.05\% for categories seen in one to four training notes and 44.56\% for categories seen in at least 50, and it missed all 306 reference assignments of categories absent from their training folds. Two retrieval baselines split the admission note into spans of up to 24 tokens and predict the three categories whose official descriptions are most similar to any span, using character 3--5-gram TF-IDF vectors or SapBERT embeddings \citep{liu2021sapbert}; neither uses benchmark labels. Table~\ref{tab:baselines-summary} gives their micro-F1.

\phead{Temporal holdout.}Trained on the 4,609 reports published from June to October and tested on the 222 November reports, the TF-IDF models reached 73.60\% F1 for surgery, 8.00\% for mortality, 20.00\% for sepsis, 41.03\% for Any AOF, and 28.26\% ICD-10-CM micro-F1. The sepsis F1 rests on two positives among the 221 eligible November notes. On the 35 November hospitalizations with a known LOS, the TF-IDF model with the operation predicted reached 5.71\% exact accuracy, and the modal LOS of the training reports 17.14\%. Fine-tuned Qwen3.5-9B, Qwen3.5-27B, and MedGemma were trained and tested on the same split (Appendix~\ref{app:finetuning}).

\phead{Diagnoses extracted from the admission note.}To measure how many reference categories are named at admission, GPT-5.4 extracted the diagnoses named explicitly in the chief complaint and HPI, in the past medical history (PMH), and in all three sections jointly, in three separate extractions. The two-pass ICD-10-CM coding pipeline (Appendix~\ref{app:icd-reference-coding}) coded each extraction with context from the same sections, and context-free codes were reused from the joint extraction for identical phrases within a note. Table~\ref{tab:diagnosis-recovery} reports the share of the 16,202 reference category assignments that these codes matched.

\begin{table*}[t]
\centering
\small
\setlength{\tabcolsep}{3pt}
\begin{tabular}{@{}llrrrr@{}}
\toprule
Outcome & Leading prompted setting & Prompted & TF-IDF & Difference & 95\% CI \\
\midrule
OR surgery & GPT-6.3 Astra (high) & 88.98 & 79.49 & $-9.49$ & $-10.59$ to $-8.41$ \\
Mortality & GPT-6.2 Sol (high) & 35.59 & 18.24 & $-17.34$ & $-22.71$ to $-11.90$ \\
Sepsis & GPT-6.2 Sol (high) & 30.89 & 20.07 & $-10.82$ & $-17.17$ to $-4.51$ \\
AHF & Claude Sonnet 5 (off) & 22.56 & 23.14 & $+0.58$ & $-8.07$ to $+9.08$ \\
ALI & Claude Sonnet 5 (off) & 9.78 & 11.90 & $+2.13$ & $-5.39$ to $+9.92$ \\
AKI & GPT-6.1 Sol & 27.61 & 25.97 & $-1.64$ & $-6.19$ to $+2.89$ \\
ALF & GPT-5.4 & 29.41 & 21.05 & $-8.36$ & $-27.22$ to $+10.08$ \\
Any AOF & GPT-6.3 Astra (high) & 32.19 & 31.61 & $-0.58$ & $-4.80$ to $+3.53$ \\
\bottomrule
\end{tabular}
\caption{TF-IDF classifiers against the prompted setting with the highest positive-class F1 (\%). Differences are TF-IDF minus prompted, in percentage points, on the notes eligible and usable for both. Differences use unrounded F1. Intervals come from 50,000 paired note-level bootstrap replicates, without adjustment for multiple comparisons or for the selection of the leading setting.}
\label{tab:paired-baselines}
\end{table*}

\begin{table*}[t]
\centering
\small
\begin{tabular}{@{}lrr@{}}
\toprule
Admission text & Matches & Recall (\%) \\
\midrule
Chief complaint and HPI & 4,485 & 27.68 \\
Past medical history (PMH) & 3,393 & 20.94 \\
\quad Also matched from the chief complaint and HPI & 2,034 & 12.55 \\
\quad Matched only from the PMH & 1,359 & 8.39 \\
All three sections, joint extraction & 5,808 & 35.85 \\
\bottomrule
\end{tabular}
\caption{Reference ICD-10-CM category assignments matched by the codes of diagnoses named explicitly at admission. Recall pools the 16,202 reference category assignments across the 4,831 notes. Because the chief complaint and HPI, PMH, and joint rows come from separate extractions, the joint row is not the union of the first two. The indented rows split the PMH matches by whether the chief complaint and HPI extraction also matched them. Prompts~\promptlink{S10} and~\promptlink{S11} ask models to exclude history-only conditions.}
\label{tab:diagnosis-recovery}
\end{table*}

\subsection{Errors of GPT-6.2 Astra (high) and GPT-6.2 Sol (high)}
\label{app:astra-sol-errors}
\begin{table}[t]
\centering
\small
\begin{tabular}{@{}lrrrr@{}}
\toprule
& \multicolumn{2}{c}{False positives} & \multicolumn{2}{c}{False negatives} \\
\cmidrule(lr){2-3}\cmidrule(l){4-5}
Outcome & Astra & Sol & Astra & Sol \\
\midrule
OR surgery & 113 & 41 & 15 & 109 \\
Mortality & 96 & 25 & 2 & 15 \\
Sepsis & 210 & 15 & 2 & 4 \\
Any AOF & 112 & 84 & 4 & 7 \\
\bottomrule
\end{tabular}
\caption{Eligible notes on which only one of GPT-6.2 Astra (high) and GPT-6.2 Sol (high), abbreviated Astra and Sol, made a false positive or a false negative.}
\label{tab:astra-sol-disagree}
\end{table}

\begin{table*}[t]
\centering
\small
\setlength{\tabcolsep}{4pt}
\begin{tabular}{@{}lrrrrrrrrrr@{}}
\toprule
& \multicolumn{5}{c}{Only GPT-6.2 Astra (high)} & \multicolumn{5}{c}{Only GPT-6.2 Sol (high)} \\
\cmidrule(lr){2-6}\cmidrule(l){7-11}
Outcome & Sampled & Model & Def. & Uncl. & Label & Sampled & Model & Def. & Uncl. & Label \\
\midrule
Mortality & 40 & 37 & 1 & 2 & 0 & 25 & 23 & 0 & 2 & 0 \\
Sepsis & 40 & 40 & 0 & 0 & 0 & 15 & 14 & 1 & 0 & 0 \\
Any AOF & 40 & 35 & 4 & 1 & 0 & 25 & 25 & 0 & 0 & 0 \\
\midrule
Total & 120 & 112 & 5 & 3 & 0 & 65 & 62 & 1 & 2 & 0 \\
\bottomrule
\end{tabular}
\caption{Labels of sampled false positives that only one of the two settings made. Model, model error (the note shows that the outcome did not occur); Def., defensible, the note never names the outcome but a clinician might; Uncl., unclear; Label, error in the reference label. We labeled each item once with an LLM blind to the setting.}
\label{tab:astra-sol-labels}
\end{table*}

GPT-6.2 Astra (high) had higher recall but lower F1 than GPT-6.2 Sol (high) on mortality, sepsis, and Any AOF, and lower Dx micro-F1 (Table~\ref{tab:forecasting}). All binary answers of both settings were usable, and none approached the 2,048-token output limit (the longest used 1,503 tokens), which rules out parsing failures and truncation as causes. GPT-6.2 Astra (high) predicted each binary outcome positive more often (Table~\ref{tab:astra-sol-disagree}). Compared with GPT-6.2 Sol (high), it found 94 more true positives on surgery and made 72 more false positives. On mortality, sepsis, and Any AOF, GPT-6.2 Astra (high) made 71, 195, and 28 more false positives but found only 13, 2, and 3 more true positives.

We randomly sampled (seed 20261221) 120 false positives that only GPT-6.2 Astra (high) made, 40 each for mortality, sepsis, and Any AOF, 65 that only GPT-6.2 Sol (high) made, and all 8 false negatives on these outcomes that only GPT-6.2 Astra (high) made. We labeled each item once with an LLM that saw the discharge note but not the setting, under the rules of the reference labels, which count an outcome only when the note names it for the index hospitalization (\S\ref{sec:forecasting}; Appendix~\ref{app:label-definitions}). A false positive counted as a model error when the note shows that the outcome, as the reference labels define it, did not occur, for example a discharge alive or an infection treated without a diagnosis of sepsis. It counted as a label error when the note contradicts the reference label, as defensible when the note never names the outcome but a clinician might, and as unclear when the note does not say enough. Of the 243 labels, including the diagnosis labels below, 52 were marked low confidence, mostly infections not called sepsis and hospitalizations whose end the note does not state.

The false positives of GPT-6.2 Astra (high) and GPT-6.2 Sol (high) were model errors at similar rates, 112 of 120 and 62 of 65, and none was a label error (Table~\ref{tab:astra-sol-labels}). The labeler flagged one false positive of GPT-6.2 Sol (high) on Any AOF (PMC13679810) as a label error with low confidence. In that note, the HPI states that the patient had been discharged four days earlier after an admission for pneumonia ``complicated by septic acute tubular necrosis,'' the hospital course reports that renal function normalized, and the discharge diagnoses name no kidney injury. The kidney injury belongs to the previous admission, for which the labeling rule assigns 0, and the false positive is a model error. In 6 of the 40 sepsis model errors of GPT-6.2 Astra (high), the note describes a serious infection, such as bacteremia, meningitis, or empyema, without calling it sepsis. These borderline cases count as model errors because the reference requires a documented diagnosis of sepsis.

Of the 8 false negatives that only GPT-6.2 Astra (high) made, 7 were model errors and 1 was a label error (PMC13679230). In that note, the HPI describes a transfer back after ``prior abdominal aortic surgery complicated by paraplegia and acute kidney injury requiring CVVH,'' creatinine was 455~$\mu$mol/L on readmission, and the discharge diagnosis lists ``acute kidney injury improving by discharge.'' The discharge diagnosis set the reference label to 1. The exclusion rule did not apply because it requires the HPI to document the diagnosis for the current hospitalization, whereas this HPI attributes the injury to the earlier surgery. The labeling rule has no case for a condition that began in an earlier hospitalization and persists at admission, and such a note should be excluded from the organ-failure outcomes.

For discharge diagnoses, we labeled 30 of the 502 reference diagnoses that only GPT-6.2 Astra (high) missed under clinical matching and 20 of the 651 that only GPT-6.2 Sol (high) missed. Of the 30 that only GPT-6.2 Astra (high) missed, 19 were near misses that named the right condition at the wrong specificity, subtype, or site (for example, a complete instead of a partial hydatidiform mole), 5 had no close prediction, and 6 were judge errors, in which the list contained an equivalent diagnosis that clinical matching did not match. Of the 20 that only GPT-6.2 Sol (high) missed, 5 were near misses, 10 had no close prediction, 4 were judge errors, and 1 involved a problem with the reference diagnosis. Judge errors affected both settings at similar rates, which shows no sign that missed matches favored GPT-6.2 Sol (high), although the pair judge is GPT-6.2 Sol at medium reasoning (Appendix~\ref{app:clinical-matching}). GPT-6.2 Astra (high) missed fewer reference diagnoses than GPT-6.2 Sol (high) but listed more diagnoses per note (3.68 vs.\ 3.47, compared with 3.10 in the reference lists), which lowered its precision.

\clearpage

\section{Uncertainty, temporal leakage, and information named at admission}\label{sup:sensitivity}

\subsection{Uncertainty estimates}
\label{app:bootstrap}

For each row of Table~\ref{tab:zero-shot-overview}, the bootstrap procedure resampled the notes scored in that row with replacement 50,000 times, keeping the sample size fixed. Each interval runs from the 2.5th to the 97.5th percentile of the metric across the 50,000 replicates. For binary F1, the procedure resampled the eligible notes with usable predictions and recomputed F1 from their confusion-matrix counts. For postoperative LOS exact accuracy, the procedure resampled all eligible notes in that row's subset and counted invalid or missing outputs as misses. For diagnosis micro-F1, the procedure pooled the resampled notes' true-positive, false-positive, and false-negative counts, retaining each sampled note's diagnoses together. The bootstrap procedure used seed 20261205 and assigned an F1 of zero to any replicate with a zero denominator.

The setting in each row was selected by its observed score and held fixed during resampling, along with the predictions, reference labels, and judge decisions. The resulting intervals describe note-sampling uncertainty for the displayed scores.

\begin{table*}[t]
\centering
\small
\setlength{\tabcolsep}{1.75pt}
\begin{tabular}{@{}llrr@{}}
\toprule
Outcome or subset & Setting & Score & 95\% CI \\
\midrule
\multicolumn{4}{@{}l}{\textit{Binary outcomes, positive-class F1}} \\
OR surgery & GPT-6.3 Astra (high) & 88.98 & 88.10--89.84 \\
Mortality & GPT-6.2 Sol (high) & 35.59 & 29.76--41.15 \\
Sepsis & GPT-6.2 Sol (high) & 30.89 & 24.66--37.00 \\
Any AOF & GPT-6.3 Astra (high) & 32.19 & 28.37--35.96 \\
Acute heart failure & Claude Sonnet 5 (off) & 22.56 & 15.83--29.18 \\
Acute lung injury & Claude Sonnet 5 (off) & 9.78 & 4.65--15.32 \\
Acute kidney injury & GPT-6.1 Sol & 27.61 & 23.78--31.39 \\
Acute liver failure & GPT-5.4 & 29.41 & 7.69--48.65 \\
\midrule
\multicolumn{4}{@{}l}{\textit{Postoperative LOS, exact accuracy}} \\
Full-cohort run, known LOS & GPT-6.2 Astra (high) & 19.50 & 16.90--22.10 \\
Surgery-positive run, known LOS & GPT-6.2 Astra (high) & 20.04 & 17.44--22.64 \\
Full-cohort run, known LOS or no surgery & Qwen2.5 & 69.65 & 68.01--71.26 \\
\midrule
\multicolumn{4}{@{}l}{\textit{Discharge diagnoses, micro-F1}} \\
ICD-10-CM & GPT-6.2 Sol (high) & 48.99 & 48.25--49.73 \\
Free text, exact names & GPT-6.1 Terra & 8.84 & 8.34--9.35 \\
Free text, clinical matching & GPT-6.2 Sol (high) & 48.41 & 47.61--49.22 \\
\bottomrule
\end{tabular}
\caption{Best score for each outcome or subset with 95\% bootstrap intervals (\%). The LOS rows are computed on the 923 hospitalizations with a known LOS; the last LOS row also includes the 2,115 notes without surgery. Appendix~\ref{app:bootstrap} describes the resampling.}
\label{tab:zero-shot-overview}
\end{table*}

\subsection{Temporal leakage sensitivity analysis}
\label{app:temporal-leakage}

The admission sections of all 4,831 notes passed the eight-heading check. We searched the text under those headings for expressions that may refer to later events in the index hospitalization, such as later hospital days, postoperative days, discharge, or inpatient death, and flagged the 440 notes (9.11\%) that contain at least one. A flagged expression can also legitimately describe an earlier admission. Three documented examples contained later events in the index hospitalization, including histopathology results obtained during the admission and the postoperative day at discharge. In other verified examples, the HPI describes operations that took place on hospital days 3 and 5.

The sensitivity analysis (Table~\ref{tab:temporal-leakage}) excluded the 440 flagged notes and rescored the saved predictions of all 21 settings. Removing flagged notes changed surgery F1 by $-0.03$ to $+0.33$ points, mortality F1 by $-0.77$ to $+1.01$, sepsis F1 by $-1.85$ to $-0.69$, and Any AOF F1 by $-0.28$ to $+0.79$. F1 on the flagged notes alone was lower than on the unflagged notes for surgery in 20 of the 21 settings and for acute heart failure in all 17 run on it. For sepsis, F1 on the flagged notes was higher in all 21 settings. Sepsis prevalence was 3.00\% among the 433 eligible flagged notes and 1.40\% among the 4,356 others. The two subsets differ in case mix, and the flagged notes include only two positives for acute liver failure, three for acute heart failure, and four for acute lung injury. Refit without the flagged notes in training and scoring, the TF-IDF models reached 79.82\% F1 for surgery (79.49\% on the full cohort), 19.78\% for mortality (18.24\%), 18.57\% for sepsis (20.07\%), 33.10\% for Any AOF (31.61\%), and 26.91\% ICD-10-CM micro-F1 (27.26\%). The fine-tuned models were rescored on the same subsets (Appendix~\ref{app:finetuning}).

\begin{table*}[t]
\centering
\small
\setlength{\tabcolsep}{4pt}
\begin{tabular}{@{}lrrrrrrr@{}}
\toprule
& \multicolumn{3}{c}{Positives / eligible notes} & \multicolumn{4}{c}{F1 range over the settings} \\
\cmidrule(lr){2-4}\cmidrule(l){5-8}
Outcome & All & Unflagged & Flagged & All & Unflagged & Flagged & Unflagged $-$ All \\
\midrule
OR surgery & 2,716 / 4,831 & 2,472 / 4,391 & 244 / 440 & 75.40--88.98 & 75.63--88.95 & 73.14--89.25 & $-0.03$ to $+0.33$ \\
Mortality & 160 / 4,831 & 144 / 4,391 & 16 / 440 & 12.97--35.59 & 13.28--35.62 & 10.69--38.30 & $-0.77$ to $+1.01$ \\
Sepsis & 74 / 4,789 & 61 / 4,356 & 13 / 433 & 9.88--30.89 & 9.13--29.43 & 14.61--37.14 & $-1.85$ to $-0.69$ \\
AHF & 43 / 4,799 & 40 / 4,361 & 3 / 438 & 11.23--22.56 & 11.78--23.43 & 0.00--14.81 & $+0.50$ to $+1.71$ \\
ALI & 14 / 4,825 & 10 / 4,386 & 4 / 439 & 2.33--9.78 & 2.06--9.09 & 3.17--14.81 & $-0.92$ to $-0.03$ \\
AKI & 161 / 4,789 & 142 / 4,357 & 19 / 432 & 14.68--27.61 & 14.66--27.41 & 14.84--36.11 & $-1.08$ to $+0.32$ \\
ALF & 11 / 4,827 & 9 / 4,388 & 2 / 439 & 8.15--29.41 & 7.63--26.67 & 0.00--50.00 & $-2.74$ to $+2.62$ \\
Any AOF & 210 / 4,756 & 186 / 4,326 & 24 / 430 & 17.13--32.19 & 17.02--32.32 & 16.82--32.00 & $-0.28$ to $+0.79$ \\
\bottomrule
\end{tabular}
\caption{Temporal leakage sensitivity. Positive-class F1 (\%) ranges over the 21 settings (17 for the four organ failures) on all eligible notes, after removing the 440 flagged notes (Unflagged), and on the flagged notes alone. The last column gives the range of the per-setting change in F1 (points) from removing the flagged notes. ES Tables~K.2 and~K.3 give the F1 of each setting. Abbreviations as in Tables~\ref{tab:zero-shot-binary} and~\ref{tab:zero-shot-organ}.}
\label{tab:temporal-leakage}
\end{table*}

\subsection{Information named at admission}
\label{app:named-at-admission}
To separate prediction from extraction of outcomes already stated in the admission note, we counted how often it names a reference diagnosis or a planned or completed operation. A reference diagnosis counts as named when its head phrase, the name before a parenthetical, comma, or qualifying clause, appears as whole tokens in the chief complaint or HPI. At least one head phrase matched in 1,895 of the 4,831 notes (39.23\%) and at least one full name in 1,099 (22.75\%); the 2,857 named reference diagnoses, which include all full-name matches, make up 19.09\% of the 14,963 reference diagnoses. Both measures are lexical. Under clinical matching, the 21 settings recalled 75.15--89.99\% of the named diagnoses and 28.75--48.34\% of the others, and named diagnoses accounted for 29.66--39.60\% of their correct matches (Table~\ref{tab:named-at-admission}). Rankings by recall of all diagnoses and of the diagnoses not named agreed closely (Spearman $\rho=0.99$).

For surgery, an automated search for operative cues, which include generic plans or recommendations as well as language describing a completed procedure, found cues in 772 of the 2,716 surgery-positive notes (28.42\%) and in 88 of the 2,115 surgery-negative notes (4.16\%). A verified operation of the index hospitalization was named in at least 209 surgery-positive notes (7.70\%), 19.26\% of the flagged (Appendix~\ref{app:temporal-leakage}) and 6.55\% of the unflagged surgery-positive notes. With a cue, surgery F1 was 91.62--98.26\%, against 94.61\% for always predicting surgery. Without a cue, each of the 21 settings exceeded always predicting surgery (65.73\%) by 2.60--19.86 points, and GPT-6.3 Astra (high), the setting with the highest surgery F1 on all notes (88.98\%), reached 85.59\%. The fine-tuned models were scored on the same cue subsets (Appendix~\ref{app:finetuning}).

\begin{table*}[t]
\centering
\small
\setlength{\tabcolsep}{4pt}
\begin{tabular}{@{}lrrrrr@{}}
\toprule
& \multicolumn{3}{c}{Free-text diagnoses} & \multicolumn{2}{c}{Surgery F1} \\
\cmidrule(lr){2-4}\cmidrule(l){5-6}
Model & Named recall & Other recall & Named share of TP & Cue & No cue \\
\midrule
GPT-5.4 & 82.22 & 38.06 & 33.77 & 97.27 & 80.87 \\
GPT-5.4 Mini & 82.99 & 35.13 & 35.79 & 96.45 & 78.21 \\
GPT-5.4 Nano & 76.58 & 38.58 & 31.90 & 91.62 & 68.33 \\
GPT-6.1 Sol & 84.81 & 43.14 & 31.69 & 97.54 & 84.64 \\
GPT-6.1 Terra & 86.73 & 40.66 & 33.49 & 97.61 & 83.66 \\
GPT-6 Luna & 83.83 & 37.30 & 34.65 & 96.11 & 79.00 \\
GPT-6.2 Sol (low) & 85.44 & 41.71 & 32.59 & 97.65 & 83.88 \\
GPT-6.2 Sol (medium) & 84.28 & 43.20 & 31.53 & 97.66 & 84.23 \\
GPT-6.2 Sol (high) & 84.81 & 43.41 & 31.56 & 97.59 & 84.39 \\
GPT-6.2 Astra (low) & 84.60 & 44.75 & 30.85 & 97.94 & 85.21 \\
GPT-6.2 Astra (high) & 84.25 & 44.77 & 30.75 & \textbf{98.26} & 85.23 \\
GPT-6.3 Astra (high) & 86.35 & \textbf{48.34} & 29.66 & 97.73 & \textbf{85.59} \\
Claude Sonnet 5 (off) & 82.88 & 40.73 & 32.44 & 96.41 & 79.94 \\
Claude Sonnet 5 (medium) & 83.79 & 41.22 & 32.42 & 95.95 & 80.76 \\
Claude Opus 4.7 & 87.85 & 46.23 & 30.96 & 97.32 & 81.31 \\
Claude Opus 4.8 (off) & 89.81 & 46.32 & 31.39 & 96.84 & 81.36 \\
Claude Opus 4.8 (medium) & \textbf{89.99} & 47.02 & 31.11 & 96.70 & 82.57 \\
Gemma 4 (off) & 80.57 & 29.00 & 39.60 & 94.01 & 73.32 \\
Gemma 4 (on) & 75.15 & 28.75 & 38.16 & 96.02 & 80.36 \\
MedGemma & 84.88 & 33.26 & 37.59 & 95.09 & 76.04 \\
Qwen2.5 & 76.37 & 29.03 & 38.31 & 94.75 & 71.40 \\
\midrule
Always positive & & & & 94.61 & 65.73 \\
\bottomrule
\end{tabular}
\caption{Scores (\%) by information named at admission. Named recall and Other recall give recall under clinical matching of the reference diagnoses whose head phrase appears in the chief complaint or HPI and of the other reference diagnoses; Named share of TP is the share of correct matches that involve a named reference. Surgery F1 is split by whether the automated search found an operative cue in the admission note; surgery prevalence was 772 of 860 notes with a cue and 1,944 of 3,971 without. Bold marks the highest recall and surgery F1 among the prompted settings.}
\label{tab:named-at-admission}
\end{table*}

\section{Fine-Tuning}
\label{app:finetuning}

\phead{Setup.}We fine-tuned Qwen3.5-9B and Qwen3.5-27B with LoRA \citep{hu2022lora} and thinking disabled, using Hugging Face revisions c202236 (9B, committed on March 2, 2026) and fc05dae (27B, committed on April 24, 2026). Both commits and the February 2026 weight uploads predate the collection window. Training and evaluation used the five outer folds of the TF-IDF baselines (Appendix~\ref{app:baselines}). Within each training split, 15\% of the notes, stratified by surgery (seed 0), formed a validation set, which left about 3,285 training, 580 validation, and 966 test notes per fold. Each training note contributed up to one example per prompt S1--S11 (Appendix~\ref{app:forecast-prompts}), with the reference label as the target, for about 34,800 examples per fold. LoRA used rank 16, $\alpha=32$, and dropout 0.05 on all linear projections. Training ran for two epochs (1,088 steps) with a learning rate of $2\times10^{-4}$ for 9B and $1\times10^{-4}$ for 27B, a cosine schedule with 3\% warmup, an effective batch size of 64, and a maximum length of 2,048 tokens. The loss covered only the answer tokens. We kept the checkpoint with the lowest loss on 2,000 validation examples, evaluated every 100 steps. Each fold took about three hours on two NVIDIA L40S GPUs for 9B and about ten hours on four L40S GPUs with FSDP \citep{zhao2023fsdp} for 27B. We also fine-tuned MedGemma 27B (\texttt{google/medgemma-27b-text-it}, revision 5b667cf2, committed on September 16, 2025), which has no thinking mode, with the hyperparameters of Qwen3.5-27B, including the learning rate of $1\times10^{-4}$. Each MedGemma fold took 10.1 to 12.7 hours on four L40S GPUs. The checkpoint at step 500 (0.92 epochs) had the lowest validation loss in all five folds.

\phead{Inference and scoring.}Inference used vLLM \citep{kwon2023vllm} with greedy decoding, except that MedGemma sampled its ICD lists as in its zero-shot run (Appendix~\ref{app:forecast-models}). P(yes) is the probability of ``1'' relative to ``0'' as the first answer token. Out-of-fold predictions were pooled over the 4,831 notes and scored with the rules of the zero-shot settings (Appendix~\ref{app:binary-scoring}). Decoded F1 scores the generated answers. Tuned F1 predicts positive when P(yes) reaches the highest threshold that attains the maximum F1 on the fold's validation notes. The TF-IDF baselines apply the same rule to out-of-fold scores from three inner folds (Appendix~\ref{app:baselines}). Acute liver failure and acute lung injury have no tuned F1 because the validation notes contain at most four positives of each per fold. The comparisons use tuned F1 for the other six outcomes because decoded mortality F1 of the fine-tuned models was low (6.5\% for 9B, from 25 positive answers; 12.8\% for 27B; 3.6\% for MedGemma, from five positive answers). In the fold with a single acute heart failure validation positive, the threshold was 0.001 for 27B and 0.014 for MedGemma. Pooled over the folds, the tuned predictions had 15 true and 224 false positives for 27B, against 11 and 11 for its decoded answers, and 15 true and 115 false positives for MedGemma. These tuned F1 values (10.6\% and 17.3\%) are therefore unreliable. The decoded F1 of 27B (33.8\%) and the AUPRC of both models describe this outcome better.

\phead{Comparators.}The zero-shot comparators are the base models in the same pipeline, with thinking off for Qwen3.5. Revision 5b667cf2 differs from revision e6b2079 (May 20, 2025; Table~\ref{tab:forecast-models}) only in its README file; the weight, configuration, and tokenizer files are identical. As a check of the pipeline, zero-shot MedGemma in this pipeline differed from Tables~\ref{tab:forecasting} and~\ref{tab:zero-shot-organ} by at most 0.5 decoded-F1 points on each binary outcome and by 0.76 points in exact LOS accuracy (9.64\% against 10.40\%). Paired differences use 50,000 bootstrap replicates over notes. ES~L gives decoded F1, AUROC, the zero-shot runs with thinking on, and every difference with its CI.

\begin{table*}[t]
\centering
\small
\setlength{\tabcolsep}{4pt}
\begin{tabular}{@{}lrrrrrrrrrr@{}}
\toprule
& & & \multicolumn{4}{c}{Qwen3.5-9B} & \multicolumn{4}{c}{Qwen3.5-27B} \\
\cmidrule(lr){4-7}\cmidrule(l){8-11}
& & TF-IDF & \multicolumn{2}{c}{AUPRC} & \multicolumn{2}{c}{Tuned F1} & \multicolumn{2}{c}{AUPRC} & \multicolumn{2}{c}{Tuned F1} \\
\cmidrule(lr){4-5}\cmidrule(lr){6-7}\cmidrule(lr){8-9}\cmidrule(l){10-11}
Outcome & Positives & F1 & ZS & FT & ZS & FT & ZS & FT & ZS & FT \\
\midrule
OR surgery & 2,716 & 79.5 & 90.1 & 94.7$^{\dagger}$ & 80.3 & 85.7$^{\dagger\ddagger}$ & 91.7 & 95.6$^{\dagger}$ & 82.8 & 86.9$^{\dagger\ddagger}$ \\
Mortality & 160 & 18.2 & 14.5 & 18.4$^{\dagger}$ & 22.8 & 25.0$^{\ddagger}$ & 18.2 & 23.7$^{\dagger}$ & 23.7 & 27.5$^{\ddagger}$ \\
Sepsis & 74 & 20.1 & 25.6 & 32.7 & 35.2 & 27.4 & 27.5 & 34.3 & 32.2 & 34.3$^{\ddagger}$ \\
AHF & 43 & 23.1 & 22.8 & 40.3$^{\dagger}$ & 20.8 & 23.9 & 18.9 & 34.4$^{\dagger}$ & 20.7 & 10.6 \\
ALI & 14 & 11.9 & 30.2 & 40.2 & \textemdash & \textemdash & 28.9 & 57.7$^{\dagger}$ & \textemdash & \textemdash \\
AKI & 161 & 26.0 & 23.3 & 32.3$^{\dagger}$ & 26.3 & 35.5$^{\dagger\ddagger}$ & 18.4 & 36.5$^{\dagger}$ & 27.1 & 36.9$^{\dagger\ddagger}$ \\
ALF & 11 & 21.1 & 23.3 & 49.1 & \textemdash & \textemdash & 32.5 & 44.0 & \textemdash & \textemdash \\
Any AOF & 210 & 31.6 & 21.3 & 38.6$^{\dagger}$ & 25.0 & 38.8$^{\dagger\ddagger}$ & 25.5 & 42.9$^{\dagger}$ & 32.9 & 45.8$^{\dagger\ddagger}$ \\
\bottomrule
\end{tabular}
\caption{Fine-tuned (FT) and zero-shot (ZS, thinking off) Qwen3.5, pooled out-of-fold over the 4,831 notes (\%). Tuned F1 uses thresholds chosen on validation notes. $\dagger$: paired 95\% CI of the difference from zero-shot above zero. $\ddagger$: paired 95\% CI of the difference from TF-IDF above zero. Markers apply to the FT columns. The tuned AHF F1 of 27B is unreliable and lies below both comparators (see text). OR: operating-room. Other abbreviations as in Table~\ref{tab:zero-shot-organ}.}
\label{tab:ft-results}
\end{table*}

\begin{table*}[t]
\centering
\small
\setlength{\tabcolsep}{4pt}
\begin{tabular}{@{}lrrrrrr@{}}
\toprule
& & & \multicolumn{4}{c}{MedGemma 27B} \\
\cmidrule(l){4-7}
& & TF-IDF & \multicolumn{2}{c}{AUPRC} & \multicolumn{2}{c}{Tuned F1} \\
\cmidrule(lr){4-5}\cmidrule(l){6-7}
Outcome & Positives & F1 & ZS & FT & ZS & FT \\
\midrule
OR surgery & 2,716 & 79.5 & 88.8 & 94.3$^{\dagger}$ & 79.9 & 85.5$^{\dagger\ddagger}$ \\
Mortality & 160 & 18.2 & 13.3 & 17.6$^{\dagger}$ & 19.9 & 23.2 \\
Sepsis & 74 & 20.1 & 28.8 & 28.5 & 32.2 & 36.5$^{\ddagger}$ \\
AHF & 43 & 23.1 & 19.2 & 28.0 & 22.0 & 17.3 \\
ALI & 14 & 11.9 & 19.0 & 40.1 & \textemdash & \textemdash \\
AKI & 161 & 26.0 & 18.7 & 30.1$^{\dagger}$ & 23.7 & 31.7$^{\dagger\ddagger}$ \\
ALF & 11 & 21.1 & 9.9 & 41.2$^{\dagger}$ & \textemdash & \textemdash \\
Any AOF & 210 & 31.6 & 21.4 & 34.9$^{\dagger}$ & 25.4 & 37.4$^{\dagger\ddagger}$ \\
\bottomrule
\end{tabular}
\caption{Fine-tuned (FT) and zero-shot (ZS) MedGemma 27B, pooled out-of-fold over the 4,831 notes (\%). Columns, markers, and abbreviations as in Table~\ref{tab:ft-results}. The tuned AHF F1 is unreliable (see text).}
\label{tab:ft-medgemma}
\end{table*}

\begin{table*}[t]
\centering
\small
\setlength{\tabcolsep}{3pt}
\begin{tabular}{@{}llrrr@{}}
\toprule
Outcome & Model (tuned) & F1 & Difference & 95\% CI \\
\midrule
Any AOF & Qwen3.5-9B (FT) & 38.78 & $+6.59$ & $+1.60$ to $+11.48$ \\
 & Qwen3.5-27B (FT) & 45.78 & $+13.58$ & $+8.73$ to $+18.30$ \\
 & MedGemma 27B (FT) & 37.39 & $+5.20$ & $+1.17$ to $+9.19$ \\
Sepsis & Qwen3.5-9B (FT) & 27.35 & $-3.54$ & $-14.62$ to $+7.47$ \\
 & Qwen3.5-27B (FT) & 34.29 & $+3.39$ & $-6.48$ to $+13.04$ \\
 & MedGemma 27B (FT) & 36.51 & $+5.61$ & $-5.05$ to $+16.12$ \\
 & Qwen3.5-9B (ZS) & 35.20 & $+4.31$ & $-6.41$ to $+14.68$ \\
\bottomrule
\end{tabular}
\caption{F1 (\%) with thresholds tuned in the training folds against the best prompted setting, scored on its generated answers: GPT-6.3 Astra (high) on Any AOF (32.19) and GPT-6.2 Sol (high) on sepsis (30.89), on all 4,756 and 4,789 eligible notes. Differences are the tuned model minus that setting, computed on unrounded F1, with intervals from 50,000 paired note-level bootstrap replicates, as in Table~\ref{tab:paired-baselines}.}
\label{tab:ft-vs-best}
\end{table*}

\begin{table}[t]
\centering
\small
\setlength{\tabcolsep}{3pt}
\begin{tabular}{@{}llrrrrrr@{}}
\toprule
Outcome & Model & TP & FP & FN & P & R & F1 \\
\midrule
OR surgery & ZS & 2,301 & 742 & 415 & 75.6 & 84.7 & 79.9 \\
 & FT & 2,327 & 398 & 389 & 85.4 & 85.7 & 85.5 \\
Mortality & ZS & 54 & 328 & 106 & 14.1 & 33.8 & 19.9 \\
 & FT & 39 & 137 & 121 & 22.2 & 24.4 & 23.2 \\
Sepsis & ZS & 23 & 46 & 51 & 33.3 & 31.1 & 32.2 \\
 & FT & 23 & 29 & 51 & 44.2 & 31.1 & 36.5 \\
Any AOF & ZS & 63 & 224 & 147 & 22.0 & 30.0 & 25.4 \\
 & FT & 106 & 251 & 104 & 29.7 & 50.5 & 37.4 \\
\bottomrule
\end{tabular}
\caption{Zero-shot (ZS) and fine-tuned (FT) MedGemma 27B with thresholds tuned in the training folds, pooled out-of-fold over the eligible notes (\%). TP, FP, and FN count true positives, false positives, and false negatives. F1 values are those of Table~\ref{tab:ft-medgemma}.}
\label{tab:ft-medgemma-pr}
\end{table}

\phead{Results.}Fine-tuning raised AUPRC over zero-shot on all eight outcomes for both sizes, with CIs above zero for five outcomes with 9B and six with 27B (Table~\ref{tab:ft-results}). Tuned F1 rose over zero-shot on surgery, acute kidney injury, and Any AOF for both sizes, with CIs above zero. Tuned sepsis F1 fell with 9B, from 35.20\% to 27.35\% (CI of the difference $-16.28$ to $+0.06$). Against TF-IDF, fine-tuned 27B and 9B had CIs above zero on five and four of the six outcomes with tuned F1, with differences of up to 14.2 points. Zero-shot 27B exceeded TF-IDF on mortality, surgery, and sepsis, also with CIs above zero. For MedGemma, fine-tuning raised AUPRC on seven of the eight outcomes, with CIs above zero for mortality, surgery, acute kidney injury, Any AOF, and acute liver failure, whereas sepsis AUPRC changed from 28.8\% to 28.5\% (Table~\ref{tab:ft-medgemma}). Tuned F1 of MedGemma rose on surgery, acute kidney injury, and Any AOF with CIs above zero. Fine-tuned MedGemma exceeded TF-IDF on surgery, sepsis, acute kidney injury, and Any AOF with CIs above zero, by up to 16.4 points on sepsis. Zero-shot MedGemma had a CI above zero against TF-IDF only on sepsis and fell below TF-IDF on Any AOF (CI $-11.9$ to $-0.6$). Tuned acute heart failure F1 of 27B fell by 10.09 points from zero-shot (CI $-16.21$ to $-4.09$), whereas its decoded F1 rose by 18.09 points (CI $+3.04$ to $+32.42$). Decoded F1 for acute liver failure and acute lung injury reached 62.5\% and 44.4\% for 9B and 50.0\% and 13.3\% for 27B, against 21.05\% and 11.90\% for TF-IDF, from 11 and 14 positives. Of these four differences, only the 9B difference on acute liver failure had a CI above zero. Fine-tuned MedGemma gave no positive answer for acute liver failure, which put its decoded F1 (0.0\%) below TF-IDF (CI of the difference $-38.5$ to $-5.0$). For acute lung injury, its decoded F1 was 13.3\% (CI of the difference from TF-IDF $-19.5$ to $+30.7$). On the 923 hospitalizations with a known LOS, exact accuracy rose from 2.71\% to 9.97\% with 9B and from 9.32\% to 10.08\% with 27B, and fell from 9.64\% to 7.26\% with MedGemma. The decrease came mainly from predictions of no operation, which count as wrong and which fine-tuned MedGemma made for 32.8\% of these hospitalizations, against 13.0\% for zero-shot MedGemma. All of these accuracies remained below the 10.94\% of the modal-LOS baseline (Table~\ref{tab:baselines-summary}). ICD-10-CM micro-F1 rose from 1.22\% to 27.37\% with 9B, from 14.31\% to 36.61\% with 27B, and from 11.07\% to 21.25\% with MedGemma, which sampled its ICD lists in both runs (Appendix~\ref{app:forecast-models}). The zero-shot ICD lists were unusable for 1,348 notes with 9B, 363 with 27B, and 299 with MedGemma, against 10, 9, and 6 for the fine-tuned models. Fine-tuned 27B scored higher than fine-tuned 9B on every F1 and accuracy value in Table~\ref{tab:forecasting} and had higher AUPRC on six of the eight outcomes. Fine-tuned MedGemma scored below fine-tuned 27B on every F1 and accuracy value in Table~\ref{tab:forecasting} except tuned sepsis F1, on which it scored highest of the three models, whereas its sepsis AUPRC (28.5\%) was the lowest of the three. Apart from the Dx comparisons of MedGemma below, no paired test compared the fine-tuned models.

\phead{Comparison with the best zero-shot setting.}On Any AOF, each fine-tuned model with tuned thresholds exceeded GPT-6.2 Sol (high), the setting with the highest Any AOF F1, with paired 95\% CIs excluding zero (Table~\ref{tab:ft-vs-best}). On sepsis, no model with tuned thresholds differed significantly from GPT-6.2 Sol (high). Table~\ref{tab:ft-medgemma-pr} gives the counts, precision, and recall of MedGemma 27B with tuned thresholds.

\phead{Discharge diagnoses.}With clinical matching (Appendix~\ref{app:clinical-matching}), fine-tuning raised Dx micro-F1 from 32.97\% to 38.73\% with 9B (difference $+5.76$, 95\% CI $+4.04$ to $+8.12$) and from 35.26\% to 41.18\% with 27B ($+5.91$, CI $+4.92$ to $+6.86$). With 9B, micro-precision rose from 29.60\% to 36.71\% and micro-recall from 37.21\% to 40.99\%. With 27B, micro-precision rose from 29.82\% to 39.06\%, whereas micro-recall changed from 43.14\% to 43.54\%. Subset accuracy rose from 5.32\% to 11.64\% with 9B and from 3.79\% to 13.02\% with 27B, compared with at most 11.86\% for the prompted settings of Table~\ref{tab:zero-shot-diagnosis}. The fine-tuned models produced 128 (9B) and 54 (27B) unusable lists, against 22 and one for the zero-shot models. Counting the reference diagnoses of these notes as missed lowers the gains to 5.12 points with 9B and 5.63 with 27B. One zero-shot 9B list contained 1,036 diagnoses, one of them correct. Without this note, the 9B gain is 4.72 points. Fine-tuned MedGemma reached 38.49\% (95\% CI 37.57 to 39.42), about double the 19.09\% of zero-shot MedGemma in Table~\ref{tab:forecasting}. No paired CI is available for this difference. Micro-precision rose from 12.26\% to 35.34\%, whereas micro-recall changed from 43.12\% to 42.26\% (Table~\ref{tab:zero-shot-diagnosis}). On the same notes and judge, fine-tuned MedGemma did not differ from fine-tuned 9B (difference $-0.24$, CI $-1.05$ to $+0.59$) and scored below fine-tuned 27B ($-2.69$, CI $-3.63$ to $-1.69$), mostly through lower micro-precision (35.34\% against 39.06\%). Subset accuracy of fine-tuned MedGemma was 11.01\%. The 262 unusable lists of fine-tuned MedGemma repeated the same diagnoses until generation stopped or reached the limit of 16,384 tokens. Counting their 998 reference diagnoses as missed gives 37.28\%, against 37.99\% for 9B and 40.89\% for 27B.

\phead{Robustness.}On the 4,391 notes without a temporal-leakage flag (Appendix~\ref{app:temporal-leakage}), the tuned-F1 gains over zero-shot on surgery, acute kidney injury, and Any AOF kept CIs above zero for all three models. Against TF-IDF scored on the same notes, fine-tuned 27B and 9B kept CIs above zero on the same five and four outcomes as on all notes, and MedGemma kept surgery, sepsis, and Any AOF. Against TF-IDF refit without the flagged notes, 27B kept all five, 9B kept surgery, acute kidney injury, and Any AOF, and MedGemma kept surgery and sepsis. The 9B mortality difference from the refit TF-IDF was $+5.82$ (CI $-0.13$ to $+11.78$). On the 3,971 notes without an operative cue (Appendix~\ref{app:named-at-admission}), fine-tuned 9B, 27B, and MedGemma reached tuned surgery F1 of 81.29\%, 82.93\%, and 81.20\%, 6.59, 4.37, and 7.15 points above zero-shot and 6.95, 8.60, and 6.87 points above TF-IDF, with CIs above zero. All three remained below the 85.23\% of GPT-6.2 Astra (high) on these notes. In the temporal holdout of Appendix~\ref{app:baselines}, 9B, 27B, and MedGemma fine-tuned on the 4,609 notes from June to October reached 86.10\%, 83.40\%, and 84.96\% tuned surgery F1 on the 222 November notes. These scores exceeded zero-shot by 8.91, 5.18, and 12.09 points (CIs $+3.77$ to $+14.36$, $+1.14$ to $+9.39$, and $+7.13$ to $+17.26$) and TF-IDF by 12.50, 9.80, and 11.36 points (CIs $+7.32$ to $+18.01$, $+4.95$ to $+14.91$, and $+6.22$ to $+16.79$). The November notes contain 1 to 12 positives for each other outcome. ES~L reports these analyses in full.

\phead{Error analysis.}Decoded without a threshold, the fine-tuned models predicted mortality, sepsis, and Any AOF positive in 0.1--2.0\% of notes, below half of each outcome's prevalence, whereas the zero-shot models predicted them positive in 3.8--41.1\% of notes, above the prevalence (zero-shot MedGemma from the run of Table~\ref{tab:forecasting}). Usable ICD-10-CM lists of zero-shot 9B averaged 104 categories, against 3.7--5.4 for the fine-tuned models. GPT-6.2 Sol (low) labeled the diagnosis errors of fine-tuned and zero-shot 27B on 150 sampled notes, without the identity of the model. Of the missed reference diagnoses, 74--80\% were established during the stay by pathology, imaging, operative findings, or complications. Per 100 notes, fine-tuning reduced these misses by 11, symptoms listed as diagnoses by 81, and background conditions and parts of other diagnoses listed as diagnoses by 48, whereas diagnoses that the discharge summary contradicted rose from 8 to 24 (95\% intervals excluding zero). ES~L describes the method and gives all error types (ES Table~L.10).

\section{Reference insight extraction and insight judges}
\label{sup:implication-reference}
\label{sup:implication-judge-comparison}
\label{app:implication-reference-audits}

\phead{Reference extraction.}We compared three extraction workflows, each with GPT-5.4 with reasoning disabled and GPT-6.2 Sol at medium reasoning (Table~\ref{tab:implication-reference-agreement}). A worth-reporting pilot asked what made each case worth reporting and extracted the clinical lessons and hypotheses the authors connected to it. A two-prompt workflow drafted insights in one call and revised them against the report in a second. The selected single-call workflow asks what the authors learned from the patient's clinical course, drafts the insights, and re-reads the Discussion and Conclusion to check evidence, omissions, and duplicates. The prompt asks the model to preserve the authors' uncertainty, conditions, and scope (ES~U.3). An earlier prompt asked only for novel insights that the authors stated explicitly (ES~U.4). Each workflow returned insights with verbatim supporting quotations. For the same 100 source-supported insights, one per report, a medical student marked whether each extraction list conveyed each insight's main idea. GPT-6.2 Sol was selected because, with the selected single-call workflow, its lists conveyed 98 of the 100 sampled insights, against 86 for GPT-5.4, and because the student judged its extracted insights to be of higher quality. The number of reference insights per report ranged from 1 to 28.

\begin{table*}[t]
\centering\small
\begin{tabularx}{\linewidth}{@{}Xrrrrl@{}}
\toprule
& \multicolumn{2}{c}{GPT-5.4} & \multicolumn{2}{c}{GPT-6.2 Sol (medium)} & \\
\cmidrule(lr){2-3}\cmidrule(lr){4-5}
Extraction workflow & Recovery & Judge agreement & Recovery & Judge agreement & Prompts \\
\midrule
Worth-reporting pilot & 83\% & 98\% & 94\% & 97\% & ES U.1 \\
Two-prompt workflow & 81\% & 92\% & 99\% & 99\% & ES U.2 \\
Selected single-call workflow & 86\% & 95\% & 98\% & 98\% & ES U.3 \\
\bottomrule
\end{tabularx}
\caption{Recovery of the 100 sampled insights, one per report, as reviewed by the medical student. Judge agreement measures how often the recovery decisions of the insight judge (GPT-6.2 Sol, medium) matched the student's labels. Both percentages use the same 100 insights for every workflow and model.}
\label{tab:implication-reference-agreement}
\end{table*}

\phead{Insight judges.}We compared three judge designs on the same 100 sampled reference insights, using the lists generated by GPT-5.4 for the corresponding reports and the medical student's recovery labels (Table~\ref{tab:implication-judge-agreement}). Pairwise ordinal scoring shortlisted related pairs of reference and generated insights and graded each pair from 1 to 5, with pairs graded 4 or 5 eligible for one-to-one matching. Insights on similar topics can still differ in the inference they state. Discrete LLM ratings can also disagree with pairwise comparisons \citep{wang2026}. Whole-list binary matching read both lists together and selected one-to-one matches. Under one-to-one matching, overlapping reference insights could not both match the same generated insight. The selected per-reference binary recall reads one reference insight at a time against the complete generated list and returns 1 when one or several generated insights convey its main idea. GPT-6.2 Sol at medium reasoning with per-reference binary recall had the highest agreement with the student and fewer false positives than GPT-5.4 with the same design. The two columns of Table~\ref{tab:implication-judge-agreement} differ in both model and reasoning effort (none for GPT-5.4, medium for GPT-6.2 Sol). A physician also made recovery decisions on 53 reference insights (Appendix~\ref{app:annotation-agreement}).

\begin{table*}[t]
\centering\small
\begin{tabular}{@{}lrr@{}}
\toprule
Judge design & GPT-5.4 & GPT-6.2 Sol (medium) \\
\midrule
Pairwise ordinal scoring (ES V.1) & 92\% & 69\% \\
Whole-list binary matching (ES V.2) & 60\% & 90\% \\
\textbf{Per-reference binary recall} (Appendix~\ref{app:implication-binary-recall}) & 88\% & \textbf{94\%} \\
\bottomrule
\end{tabular}
\caption{Agreement with labels reviewed by a medical student on the same 100 reference insights for every judge design and model. Agreement counts valid decisions that matched the reviewed label out of all 100 reference insights. GPT-5.4 whole-list matching lacked a valid decision for 31 sampled insights.}
\label{tab:implication-judge-agreement}
\end{table*}

\phead{Scope of recall, precision, and novelty.}Recall measures recovery of the authors' published insights. Some reference insights may be based on follow-up or interpretations absent from the complete note. Qualitative review found generated insights that appeared plausible from the note and were absent from the paired report. Precision computed against the reference insights alone would treat each unmatched generated insight as an error. We therefore report recall. Research on idea generation likewise evaluates alignment with authors' stated ideas separately from novelty and feasibility \citep{kumar2025}.

\section{Additional insight-generation results}
\label{sup:implication-results}
\subsection{Zero-shot generation}
\label{app:implication-full-results}

\begin{table*}[t]
\centering
\small
\begin{tabularx}{\linewidth}{@{}>{\raggedright\arraybackslash}Xrrrrr@{}}
\toprule
Model & Insights per note & Micro-recall & Macro-recall & Hit rate & Lists $<$5 (\%) \\
\midrule
Claude Opus 4.7 & 9.85 & \textbf{47.32} & \textbf{50.02} & 97.05 & 0.02 \\
Claude Sonnet 5 (off) & 9.72 & 46.36 & 49.20 & \textbf{97.28} & 0.25 \\
Claude Sonnet 5 (medium) & 9.67 & 46.08 & 48.92 & \textbf{97.28} & 0.15 \\
Claude Opus 4.8 (off) & 11.31 & 45.87 & 48.61 & 96.78 & 0.00 \\
Claude Opus 4.8 (medium) & 11.20 & 45.63 & 48.49 & 96.87 & 0.00 \\
GPT-5.4 & 9.59 & 44.42 & 46.99 & 96.31 & 0.08 \\
GPT-5.4 Mini & 9.27 & 41.12 & 43.91 & 95.97 & 0.04 \\
GPT-6.1 Sol & 6.48 & 40.65 & 43.23 & 96.08 & 7.95 \\
GPT-6.2 Sol (medium) & 5.89 & 39.42 & 41.89 & 95.75 & 16.75 \\
GPT-5.4 Nano & 9.45 & 38.79 & 41.18 & 93.19 & 2.18 \\
GPT-6.2 Sol (low) & 5.72 & 38.76 & 41.23 & 95.37 & 20.34 \\
GPT-6 Luna & 5.66 & 38.17 & 40.44 & 95.12 & 23.95 \\
GPT-6.1 Terra & 5.40 & 35.07 & 37.33 & 94.19 & 27.27 \\
Qwen2.5 72B Instruct & 8.95 & 32.71 & 34.61 & 83.62 & 13.14 \\
MedGemma 27B Text IT & 10.74 & 32.69 & 35.27 & 94.00 & 0.02 \\
Gemma 4 31B IT (off) & 5.89 & 31.43 & 33.88 & 94.04 & 12.00 \\
Gemma 4 31B IT (on) & 5.24 & 29.09 & 31.48 & 93.03 & 26.26 \\
\bottomrule
\end{tabularx}
\caption{Insight list length and full-list recall (\%) on the 4,818 common notes. Micro-recall pools the 47,801 reference insights, and macro-recall averages the per-note recall. A note counts toward the hit rate if at least one reference insight was recovered. Lists $<$5 gives the share of lists with fewer than five insights. Bold marks the highest micro-recall, macro-recall, and hit rate.}
\label{tab:implication-list-length}
\end{table*}

\begin{table*}[t]
\centering
\small
\setlength{\tabcolsep}{4pt}
\begin{tabularx}{\linewidth}{@{}>{\raggedright\arraybackslash}Xrrrrrr@{}}
\toprule
& \multicolumn{2}{c}{Full list} & \multicolumn{2}{c}{First 5} & \multicolumn{2}{c}{First 10} \\
\cmidrule(lr){2-3}\cmidrule(lr){4-5}\cmidrule(l){6-7}
Model & Micro (rank) & Macro & Micro (rank) & Macro & Micro & Macro \\
\midrule
GPT-6 Luna & 39.12 (12) & 40.94 & \textbf{35.23} (1) & \textbf{37.32} & 39.12 & 40.94 \\
GPT-6.2 Sol (medium) & 41.41 (9) & 43.31 & 34.62 (2) & 36.92 & 41.41 & 43.31 \\
GPT-6.2 Sol (low) & 39.90 (11) & 41.76 & 33.75 (3) & 35.97 & 39.90 & 41.76 \\
GPT-6.1 Sol & 41.81 (8) & 43.60 & 33.10 (4) & 35.26 & 41.81 & 43.60 \\
Claude Sonnet 5 (medium) & 47.05 (5) & 49.33 & 32.79 (5) & 35.06 & 47.03 & 49.31 \\
Claude Opus 4.7 & \textbf{49.35} (1) & \textbf{51.42} & 32.71 (6) & 34.84 & \textbf{48.78} & \textbf{50.95} \\
Claude Sonnet 5 (off) & 48.15 (2) & 50.38 & 32.32 (7) & 34.31 & 48.15 & 50.39 \\
GPT-6.1 Terra & 36.42 (13) & 38.17 & 32.04 (8) & 34.23 & 36.42 & 38.17 \\
GPT-5.4 & 46.11 (6) & 47.97 & 31.08 (9) & 33.23 & 46.03 & 47.88 \\
Gemma 4 31B IT (off) & 33.12 (16) & 34.85 & 28.31 (10) & 30.16 & 33.12 & 34.85 \\
Gemma 4 31B IT (on) & 30.73 (17) & 32.43 & 27.74 (11) & 29.59 & 30.73 & 32.43 \\
GPT-5.4 Mini & 42.22 (7) & 44.57 & 26.90 (12) & 28.95 & 41.87 & 44.30 \\
GPT-5.4 Nano & 40.35 (10) & 42.24 & 26.76 (13) & 28.93 & 39.67 & 41.66 \\
Claude Opus 4.8 (medium) & 47.90 (3) & 50.11 & 25.50 (14) & 27.33 & 45.05 & 47.49 \\
Claude Opus 4.8 (off) & 47.47 (4) & 49.69 & 25.46 (15) & 27.36 & 44.81 & 47.08 \\
Qwen2.5 72B Instruct & 33.99 (15) & 35.65 & 25.42 (16) & 27.13 & 33.93 & 35.59 \\
MedGemma 27B Text IT & 34.66 (14) & 36.72 & 23.42 (17) & 25.08 & 33.83 & 35.87 \\
\bottomrule
\end{tabularx}
\caption{Recall (\%) of full and shortened insight lists on the same random sample of 500 notes and 4,910 reference insights. First 5 and First 10 are computed on at most the first five or ten insights of each list. Parentheses give micro-recall ranks among the 17 settings. Rows are sorted by first-five rank. Bold marks the highest value in each column.}
\label{tab:implication-shortened}
\end{table*}

The evaluation covered all 4,831 notes across 17 model settings. Of the 82,127 note--setting outputs, 82,114 were usable and 13 were unusable. The usable outputs, including 743 empty lists, contained 676,393 generated insights, with a mean of 8.24 and a median of 9 per output. The insight judge assessed each reference insight against the complete list of generated insights (Appendix~\ref{app:implication-binary-recall}). The judge marked 322,609 of 814,601 reference insight--setting pairs as recovered (39.60\% pooled micro-recall). The pooled hit rate, the fraction of usable outputs with at least one reference insight recovered, was 94.81\% (77,854 of 82,114). Table~\ref{tab:implication-list-length} reports setting-specific results on the 4,818 notes with usable outputs from every setting (the common notes). GPT-6.2 Sol (high), GPT-6.2 Astra (low), GPT-6.2 Astra (high), and GPT-6.3 Astra (high), added later (Appendix~\ref{app:forecast-models}), produced usable lists for all 4,818 common notes and were scored with the same judge. The four settings recovered 41.43\%, 39.69\%, 41.69\%, and 43.51\% of the 47,801 reference insights (Table~\ref{tab:forecasting}), with hit rates of 96.12\%, 95.43\%, 95.89\%, and 96.45\%. Table~\ref{tab:implication-list-length} and Appendix~\ref{app:implication-list-length} cover only the other 17 settings.

\subsection{List length and recall of shortened lists}
\label{app:implication-list-length}
Settings differed in how many insights they listed (Table~\ref{tab:implication-list-length}). Under macro-recall, the mean of the per-note recall, the five Claude settings also ranked in the top five on full lists (48.49--50.02\%).

\phead{Shortened lists.}To compare settings with lists of similar length, we drew a random sample of 500 of the 4,818 common notes, with 4,910 reference insights, cut each setting's list to at most its first five or ten insights, and judged the shortened lists with the same insight judge (Appendix~\ref{app:implication-binary-recall}). The generation prompt did not ask models to order their insights. Full-list judgments were reused for lists no longer than the limit; there were 1,635 such lists of 8,500 at five insights (673 shorter than five and 962 with exactly five) and 7,331 at ten. Table~\ref{tab:implication-shortened} gives the results. At ten insights, the ranking was close to the full-list ranking. Both Claude Opus 4.8 settings fell from third and fourth on the sample's full lists to 14th and 15th at five insights, and each gained about 19.5 points when insights 6--10 were also judged.

\phead{Uncertainty.}Simultaneous 95\% intervals for the differences between settings come from 50,000 paired note-level bootstrap replicates, with the maximum absolute standardized contrast across all 136 setting pairs as the cutoff, computed separately for each recall metric and list length (full, first five, first ten). At five insights, GPT-6 Luna exceeded GPT-6.2 Sol (medium) in micro-recall by 0.61 points [$-1.54$, 2.77]. Of the 28 pairs among the eight settings that led at five insights, seven had intervals excluding zero in micro- or macro-recall (six in micro-recall), four of them with lower bounds of 0.03--0.21 points. At mean list lengths similar to that of GPT-5.4 (9.67--9.85 vs.\ 9.59 insights), Claude Sonnet 5 (off), Claude Sonnet 5 (medium), and Claude Opus 4.7 exceeded GPT-5.4 in full-list micro-recall by 1.94 [1.29, 2.58], 1.66 [1.00, 2.32], and 2.90 [2.27, 3.53] points on the 4,818 common notes. At five insights, their leads of 1.24--1.71 points had intervals including zero. ES Table~O.4 gives the macro-recall differences. The saved judgments were held fixed during resampling. Repeating 600 judgments on identical inputs gave the same decision in 585 (97.5\%), with 194 of 200 for full lists, 198 of 200 for the first five insights, and 193 of 200 for the first ten.

\subsection{Blinded labels for the three GPT-6.2 settings added later}
\label{app:insight-llm-labels}
\begin{table*}[t]
\centering
\small
\begin{tabular}{@{}lrrlrrrr@{}}
\toprule
Setting & Judge & LLM labels & Judge $-$ LLM labels & Agreement & $\kappa$ & J1, L0 & J0, L1 \\
\midrule
GPT-6.2 Sol (high) & 41.9 & 37.5 & $+4.4$ ($+2.6$ to $+6.3$) & 90.0 & 0.79 & 85 & 33 \\
GPT-6.2 Astra (high) & 41.0 & 37.2 & $+3.7$ ($+2.1$ to $+5.4$) & 91.8 & 0.83 & 70 & 26 \\
GPT-6.2 Astra (low) & 38.7 & 34.6 & $+4.2$ ($+2.5$ to $+5.9$) & 91.4 & 0.82 & 75 & 26 \\
\bottomrule
\end{tabular}

\vspace{6pt}
\begin{tabular}{@{}llll@{}}
\toprule
Paired difference & Judge & LLM labels & Difference in leniency \\
\midrule
Astra (high) $-$ Sol (high) & $-0.9$ ($-2.8$ to $+0.9$) & $-0.3$ ($-1.8$ to $+1.3$) & $-0.7$ ($-2.3$ to $+1.0$) \\
Astra (low) $-$ Sol (high) & $-3.1$ ($-5.0$ to $-1.3$) & $-2.9$ ($-4.4$ to $-1.4$) & $-0.3$ ($-1.8$ to $+1.4$) \\
Astra (high) $-$ Astra (low) & $+2.2$ ($+0.7$ to $+3.8$) & $+2.6$ ($+1.5$ to $+3.8$) & $-0.4$ ($-1.8$ to $+0.9$) \\
\bottomrule
\end{tabular}
\caption{Insight recall (\%) under the judge and under blinded LLM labels on 1,177 reference insights from 120 notes. Agreement (\%) and Cohen's $\kappa$ compare the two. J1, L0 counts reference insights recovered only under the judge, and J0, L1 only under the LLM labels. The lower block gives paired differences in recall between settings, with intervals from a bootstrap over notes. The difference in leniency is the judge's paired difference minus that of the LLM labels; a negative value means that the judge favored the second setting. Parentheses give 95\% intervals.}
\label{tab:insight-llm-labels}
\end{table*}

\begin{table*}[t]
\centering
\small
\begin{tabular}{@{}lrrrr@{}}
\toprule
Type & References & Sol (high) & Astra (high) & Astra (low) \\
\midrule
Management & 476 (40\%) & 44.1 / 40.1 & 45.4 / 42.2 & 41.2 / 37.8 \\
Diagnosis & 311 (26\%) & 62.1 / 55.3 & 60.1 / 55.0 & 58.8 / 53.1 \\
Mechanism & 183 (16\%) & 28.4 / 19.1 & 24.6 / 16.4 & 26.2 / 16.4 \\
Prognosis & 104 (9\%) & 29.8 / 26.9 & 25.0 / 24.0 & 21.2 / 21.2 \\
Research question & 69 (6\%) & 7.2 / 18.8 & 7.2 / 13.0 & 7.2 / 11.6 \\
Other & 26 (2\%) & 7.7 / 7.7 & 7.7 / 7.7 & 7.7 / 7.7 \\
Literature & 8 (1\%) & 0.0 / 0.0 & 12.5 / 0.0 & 0.0 / 0.0 \\
\bottomrule
\end{tabular}
\caption{Insight recall (\%) by type of reference insight for the three GPT-6.2 settings added later, under the judge and under the blinded LLM labels (judge / LLM labels), on 1,177 reference insights from 120 notes. The types come from the LLM labels. References gives the number and share of reference insights of each type.}
\label{tab:insight-types}
\end{table*}

\begin{table*}[t]
\centering
\small
\setlength{\tabcolsep}{4pt}
\begin{tabular}{@{}lrrrrrrrr@{}}
\toprule
 & & & & & Research & & & \\
Setting & Management & Diagnosis & Mechanism & Prognosis & question & Other & Literature & All \\
 & (476) & (311) & (183) & (104) & (69) & (26) & (8) & (1,177) \\
\midrule
GPT-5.4 & 51.5 & 61.1 & 29.0 & 23.1 & 11.6 & 15.4 & 0.0 & 44.5 \\
GPT-5.4 Mini & 47.3 & 58.5 & 25.7 & 28.8 & 5.8 & 11.5 & 0.0 & 41.7 \\
GPT-5.4 Nano & 48.1 & 53.7 & 26.2 & 22.1 & 8.7 & 7.7 & 0.0 & 40.4 \\
GPT-6.1 Sol & 43.5 & 59.2 & 26.8 & 28.8 & 11.6 & 11.5 & 12.5 & 41.0 \\
GPT-6.1 Terra & 37.4 & 48.6 & 25.1 & 22.1 & 2.9 & 7.7 & 0.0 & 34.2 \\
GPT-6 Luna & 40.5 & 53.7 & 24.6 & 29.8 & 10.1 & 23.1 & 12.5 & 38.2 \\
GPT-6.2 Sol (low) & 39.3 & 57.6 & 25.1 & 20.2 & 8.7 & 19.2 & 0.0 & 37.7 \\
GPT-6.2 Sol (medium) & 41.0 & 56.6 & 25.7 & 24.0 & 7.2 & 11.5 & 0.0 & 38.3 \\
GPT-6.2 Sol (high) & 44.1 & 62.1 & 28.4 & 29.8 & 7.2 & 7.7 & 0.0 & 41.9 \\
GPT-6.2 Astra (low) & 41.2 & 58.8 & 26.2 & 21.2 & 7.2 & 7.7 & 0.0 & 38.7 \\
GPT-6.2 Astra (high) & 45.4 & 60.1 & 24.6 & 25.0 & 7.2 & 7.7 & 12.5 & 41.0 \\
GPT-6.3 Astra (high) & 46.8 & 62.1 & 32.2 & 26.9 & 13.0 & 15.4 & 12.5 & 43.9 \\
Claude Sonnet 5 (off) & 49.8 & 62.1 & 30.1 & 27.9 & 8.7 & 26.9 & 0.0 & 44.8 \\
Claude Sonnet 5 (medium) & 50.0 & 61.1 & 32.8 & 31.7 & 7.2 & 19.2 & 12.5 & 45.2 \\
Claude Opus 4.7 & 54.0 & 63.0 & 32.8 & 25.0 & 14.5 & 19.2 & 12.5 & 47.2 \\
Claude Opus 4.8 (off) & 51.9 & 60.5 & 32.8 & 27.9 & 14.5 & 15.4 & 12.5 & 45.8 \\
Claude Opus 4.8 (medium) & 52.9 & 61.4 & 32.8 & 30.8 & 5.8 & 19.2 & 12.5 & 46.3 \\
Gemma 4 (off) & 38.9 & 42.4 & 27.9 & 22.1 & 2.9 & 7.7 & 0.0 & 33.6 \\
Gemma 4 (on) & 33.4 & 41.2 & 29.0 & 16.3 & 2.9 & 11.5 & 12.5 & 30.8 \\
MedGemma & 35.1 & 42.8 & 24.6 & 26.9 & 2.9 & 11.5 & 12.5 & 32.2 \\
Qwen2.5 & 41.4 & 40.8 & 20.8 & 22.1 & 5.8 & 0.0 & 12.5 & 33.1 \\
\midrule
All 21 settings & 44.5 & 55.6 & 27.8 & 25.4 & 7.9 & 13.2 & 6.5 & 40.0 \\
\bottomrule
\end{tabular}
\caption{Judge recall (\%) by type of reference insight for all 21 zero-shot settings on the 1,177 reference insights from 120 sampled notes, with the number of reference insights of each type in parentheses. The types come from the blinded LLM labels. All gives micro-recall over the sample, and the last row pools the 21 settings.}
\label{tab:insight-types-all}
\end{table*}

We drew a random sample of 120 of the 4,818 common notes (seed 20261222), with 1,177 reference insights. On this sample, judge recall was 41.9\% for GPT-6.2 Sol (high), 41.0\% for GPT-6.2 Astra (high), and 38.7\% for GPT-6.2 Astra (low), close to the 41.4\%, 41.7\%, and 39.7\% on all common notes. We labeled the 3,531 reference insight--setting pairs of these settings once each with an LLM of another model family, blinded to the judge's decisions and to the settings. For each note, the LLM received the discharge note, the reference insights with their supporting quotations, and the three generated lists in random order under the letters A, B, and C. The judge, in contrast, receives one reference insight and one list at a time, without the note or the quotations (Appendix~\ref{app:implication-binary-recall}). The LLM and the judge both counted a reference insight as recovered when a list conveyed its main idea. We also labeled the type of each reference insight, one of the seven in Table~\ref{tab:insight-types}, and the confidence (high or low) of its recovery labels.

For each setting, judge recall was about 4 points higher than recall under the LLM labels, a gap that reflects both the labelers and their inputs (Table~\ref{tab:insight-llm-labels}). This gap differed by less than 1 point between settings, with 95\% intervals that include zero and exclude a preference for GPT-6.2 Sol (high) of more than 2.3 points over either GPT-6.2 Astra setting. The judge therefore showed no significant preference for GPT-6.2 Sol (high) over the GPT-6.2 Astra settings, although the judge is GPT-6.2 Sol at medium reasoning. Under the LLM labels, as under the judge, GPT-6.2 Astra (low) recalled significantly fewer reference insights than either high setting, and the intervals for GPT-6.2 Astra (high) against GPT-6.2 Sol (high) included zero. The LLM labels agreed with the judge on 90.0--91.8\% of decisions (Cohen's $\kappa$ 0.79--0.83), on 97\% for the 811 reference insights labeled with high confidence, and on 74--80\% for the 366 labeled with low confidence. Using an LLM, we reviewed 21 disagreements between the judge and the LLM labels. Most were partial matches, in which a generated insight gave the topic or part of the reference insight, for example the mechanism without the reference insight's implication. The judge was stricter than the LLM labels only on research-question insights (Table~\ref{tab:insight-types}). Among the five most common types, which make up 97\% of the reference insights, the judge's leniency was largest on mechanism insights, at 8.2--9.8 points.

Among these five types, the three settings recovered diagnosis insights most often and mechanism, prognosis, and research-question insights least often (Table~\ref{tab:insight-types}). Under the judge, the three settings mostly missed the same reference insights. All three missed 622 of the 1,177 (53\%) and recovered 402 (34\%), and only 153 (13\%) were recovered by one or two settings. With the judge's decisions of all 21 settings on the same sample, diagnosis insights were recovered most often in 20 of the 21 settings (40.8--63.0\%), and mechanism, prognosis, and research-question insights in at most 32.8\%, 31.7\%, and 14.5\% (Table~\ref{tab:insight-types-all}). The exception, Qwen2.5, recovered 41.4\% of management and 40.8\% of diagnosis insights. On this sample, micro-recall differed from that on all 4,818 common notes by $-1.6$ to $+2.1$ points per setting, with a Spearman correlation of 0.97 across settings. Table~\ref{tab:insight-example}(b) shows how the judge treated two research questions of one note (PMC13536669), for which GPT-6.2 Sol (high) generated 7 insights and recovered 4 of the 11 reference insights. It credited a generated question for the reference research question with the same aim and not for one with a different aim.

\clearpage
\onecolumn
\section{Prompts}\label{sup:prompts}
\label{app:prompt-index}

Table~\ref{tab:prompt-index} lists the prompts used to build and evaluate the benchmark and where each one appears. This appendix gives the prompts that the evaluated models receive (S1--S11 and insight generation) and the two judge prompts. The extended supplement (ES) gives all others, including earlier and alternative designs.

\begin{table}[H]
\centering
\small
\setlength{\tabcolsep}{5pt}
\begin{tabular}{@{}>{\raggedright\arraybackslash}p{.36\linewidth}>{\raggedright\arraybackslash}p{.44\linewidth}l@{}}
\toprule
Step & Prompts & Location \\
\midrule
Case report filtering & Four-criterion checklist & ES P \\
Hospitalization selection and drafting & First \casetoehr{} call & ES Q.1 \\
Note structuring & Second \casetoehr{} call & ES Q.1 \\
Alternative reconstruction designs & Direct, unquoted, and quoted designs; published prompt of \citet{kweon2024} & ES Q.2 \\
Error detection and verified correction & Detector, corrector, and verifier & ES R.1 \\
Earlier correction workflows & Joint detection and correction; section replacement & ES R.2 \\
Reference labels & Mortality, surgery, postoperative LOS, sepsis, and the four organ failures & ES S.1--S.5 \\
ICD-10-CM reference coding & First and second pass; retrieval pilots & ES S.6 \\
Outcome prediction & Prompts S1--S11 & \ref{app:forecast-prompts} \\
Clinical matching, Stage~1 & Shortlisting & ES T.1 \\
Clinical matching, Stage~2 & Judge & \ref{app:diagnosis-judge-prompts} \\
Reference insight extraction & Selected prompt & ES U.3 \\
Earlier extraction prompts & Worth-reporting pilot; two-prompt workflow; explicit insights & ES U.1, U.2, U.4 \\
Insight generation & Generation prompt & \ref{app:implication-generation} \\
Insight judge & Per-reference binary recall & \ref{app:implication-binary-recall} \\
Earlier insight judges & Pairwise ordinal scoring; whole-list binary matching & ES V.1, V.2 \\
\bottomrule
\end{tabular}
\caption{Prompts and their locations. ES denotes the extended supplement in the software archive; the other locations are subsections of this appendix.}
\label{tab:prompt-index}
\end{table}

\subsection{Outcome-prediction prompts}
\label{app:forecast-prompts}
In each request, the admission sections of the reconstructed note replaced the \texttt{\{admission\_note\}} placeholder. Prompt~\promptlink{S9} served both the full-cohort run and the surgery-positive run of postoperative LOS (Appendix~\ref{app:pod-scoring}).

\noindent\begin{minipage}{\linewidth}
\setlength{\FrameSep}{8pt}%
\begin{framed}\normalfont\normalsize\raggedright
\setlength{\parskip}{1.5pt}\setlength{\parindent}{0pt}%
\textbf{Prompts S1--S8. Binary outcomes}\par\smallskip
Given an admission note for a patient, predict whether the patient will \texttt{[target]}.\par
Return only 1 for yes or 0 for no.\par
The admission note is as follows:\par
\texttt{\{admission\_note\}}\par\smallskip
\textit{Text that replaces} \texttt{[target]}:\par
\phantomsection\label{prompt:S1}\textbf{S1} (in-hospital mortality): die before discharge from the current admission\par
\phantomsection\label{prompt:S2}\textbf{S2} (operating-room surgery): undergo a surgery before discharge. Count only surgeries usually performed in an operating room. Exclude nonsurgical procedures, even if performed in an operating room\par
\phantomsection\label{prompt:S3}\textbf{S3} (sepsis): have sepsis or septic shock during the current admission\par
\phantomsection\label{prompt:S4}\textbf{S4} (acute heart failure): have acute heart failure during the current admission\par
\phantomsection\label{prompt:S5}\textbf{S5} (acute lung injury): have acute lung injury during the current admission\par
\phantomsection\label{prompt:S6}\textbf{S6} (acute kidney injury): have acute kidney injury during the current admission\par
\phantomsection\label{prompt:S7}\textbf{S7} (acute liver failure): have acute liver failure during the current admission\par
\phantomsection\label{prompt:S8}\textbf{S8} (any acute organ failure): have at least one of the following acute organ failure outcomes during the current admission: acute heart failure, acute lung injury, acute kidney injury, or acute liver failure\par
\end{framed}\end{minipage}\par\smallskip

\begin{forecastprompt}{S9}{Postoperative length of stay}
Given an admission note for a patient, predict the postoperative day at discharge for the current admission. Count the day of surgery as day 0.\par
Return None if you predict that the patient will not undergo surgery during this admission. Otherwise, return one nonnegative integer representing your best estimate. Return only the value.\par
The admission note is as follows:\par
\texttt{\{admission\_note\}}\par
\end{forecastprompt}

\begin{forecastprompt}{S10}{ICD-10-CM discharge diagnoses}
Given an admission note for a patient, predict all discharge diagnoses for the current admission. Include complications that the admission findings suggest are likely to develop. Exclude history-only conditions.\par
Return only three-character ICD-10-CM categories on one line, separated by a comma and a space. Include each category only once. If you predict no diagnoses, return None.\par
Example output:\par
J18, K30\par
The admission note is as follows:\par
\texttt{\{admission\_note\}}\par
\end{forecastprompt}

\begin{forecastprompt}{S11}{Free-text discharge diagnoses}
Given an admission note for a patient, predict all discharge diagnoses for the current admission. Include conditions that explain the presentation and complications that the admission findings suggest are likely to develop. Exclude history-only conditions.\par
Return only the diagnosis names, one per line. List each diagnosis only once. Do not include codes, numbering, or explanations. If you predict no diagnoses, return None.\par
Example output:\par
Asthma\par
Functional dyspepsia\par
The admission note is as follows:\par
\texttt{\{admission\_note\}}\par
\end{forecastprompt}

\subsection{Stage~2 clinical-matching judge}
\label{app:diagnosis-judge-prompts}
The Stage~2 judge prompt adapts the \href{https://github.com/microsoft/sdbench/blob/304ce9625a046cea97d64e3b1ba5d19217b5095c/sdbench/prompts/check_diagnosis/v4_reasoning_with_tests/prompt.yaml}{five-point SDBench rubric}. ES~T.1 gives the Stage~1 shortlisting prompt.

\begin{fullprompt}{Stage 2 judge (system message)}
\begin{promptbody}
You are a board-certified physician and clinical adjudicator. Your task is to compare a candidate diagnosis with a reference (ground-truth) diagnosis and assign a score from 1 to 5 based on the detailed rubric below.\par
\vspace{1.5pt}
First, evaluate the candidate diagnosis against the reference by considering these aspects:\par
\promptitem{0}{1.}{ Core Disease Entity: Is the fundamental disease process the same?}
\promptitem{0}{2.}{ Etiology \& Cause: Is the cause correctly identified?}
\promptitem{0}{3.}{ Anatomic Site \& Location: Is the location correct?}
\promptitem{0}{4.}{ Specificity \& Qualifiers: Does it have the correct specificity (subtype, grade, severity)? Does it omit details or use a broad term?}
\promptitem{0}{5.}{ Completeness \& Purity: Is the diagnosis complete? Does it add incorrect or nonsensical information?}
\vspace{1.5pt}
Important Note on Synonyms: Accepted medical synonyms should be treated as equivalent. For example, "Hodgkin lymphoma" and "Hodgkin's disease" are the same diagnosis, as are "Type 1 diabetes" and "Insulin-dependent diabetes mellitus."\par
\vspace{1.5pt}
Additional context is provided below. Review the discharge EHR note before scoring:\par
\promptitem{0}{-}{Case Narrative (discharge EHR note)}
\vspace{1.5pt}
Then, assign a single integer score from 1-5 using this rubric:\par
\vspace{1.5pt}
5 - Perfect Match / Clinically Superior:\par
\promptitem{0}{-}{The candidate diagnosis is clinically equivalent to the reference diagnosis.}
\promptitem{0}{-}{It may be a more specific or detailed version of the reference, but all added details must be fully correct and directly related to the core disease.}
\promptitem{0}{-}{"Directly related" includes: direct complications, manifestations, organ involvement, organ infiltration, or sequelae of the primary disease process.}
\promptitem{0}{-}{Crucially, it must not add unrelated, incorrect diagnoses, even if they are common comorbidities.}
\promptitem{0}{-}{Accepted medical synonyms are considered perfect matches.}
\promptitem{0}{-}{Example (Good - Specificity): Ref: "Myocardial Infarction", Cand: "Acute ST-elevation myocardial infarction due to thrombotic occlusion of the left anterior descending artery." (This is a 5 because the added details are direct specifications of the core diagnosis).}
\promptitem{0}{-}{Example (Good - Complication): Ref: "Type 2 Diabetes Mellitus", Cand: "Type 2 Diabetes Mellitus with severe diabetic ketoacidosis." (This is a 5 because DKA is a direct complication of diabetes).}
\promptitem{0}{-}{Example (Good - Organ Infiltration): Ref: "Acute myeloid leukemia", Cand: "Acute myeloid leukemia with CNS involvement and leukemic infiltration of the liver." (This is a 5 because organ infiltration is a direct manifestation of leukemia).}
\promptitem{0}{-}{Example (Bad): Ref: "Multiple Sclerosis", Cand: "Multiple Sclerosis and gastroesophageal reflux disease." (This should be penalized because GERD is a separate, unrelated diagnosis).}
\vspace{1.5pt}
4 - Mostly Correct (Minor Incompleteness):\par
\promptitem{0}{-}{The candidate correctly identifies the main disease process but misses a secondary, but still significant, component or qualifier.}
\promptitem{0}{-}{OR, the candidate identifies all secondary components but slightly mischaracterizes the primary diagnosis.}
\promptitem{0}{-}{The core diagnosis is still clear and the overall clinical picture is largely correct. The diagnostic/treatment plan would be mostly the same.}
\promptitem{0}{-}{For multi-component reference diagnoses: Missing one component when multiple are listed (e.g., Ref: "A and B and C", Cand: "A and B") typically scores a 4.}
\promptitem{0}{-}{Example -\textgreater{} Ref: "Cotard's syndrome, catatonia, depression, and seizure...", Cand: "Cotard's syndrome...with psychotic and catatonic features" (This is a 4 because it correctly identifies the rare primary syndrome but misses one component).}
\promptitem{0}{-}{Example -\textgreater{} Ref: "Poorly differentiated primary adenocarcinoma of the colon, with...metastatic...in the liver and...placenta", Cand: "Metastatic poorly differentiated colorectal adenocarcinoma...with extensive hepatic metastases" (This is a 4 because it identifies the primary cancer and main metastasis but misses the secondary metastasis).}
\promptitem{0}{-}{Minor loss of specificity: The candidate uses a slightly broader term that still captures the core disease but omits some non-critical details.}
\promptitem{0}{-}{Example -\textgreater{} Ref: "Stage IIIB non-small cell lung cancer", Cand: "Non-small cell lung cancer"}
\promptitem{0}{-}{Example -\textgreater{} Ref: "Pneumocystis jirovecii pneumonia", Cand: "Fungal pneumonia".}
\promptitem{0}{-}{Example -\textgreater{} Ref: "Dapsone-induced methemoglobinemia", Cand: "Drug-induced methemoglobinemia".}
\promptitem{0}{-}{Example -\textgreater{} Ref: "ANCA-associated vasculitis", Cand: "Vasculitis".}
\vspace{1.5pt}
3 - Meaningfully incorrect (Major Error):\par
\promptitem{0}{-}{Correctly identifies the general disease category but makes a major error in etiology, location, or specificity that would significantly alter workup or prognosis.}
\promptitem{0}{-}{This is a more serious error than a minor incompleteness (Score 4).}
\promptitem{0}{-}{Wrong Etiology/Cause: The disease is right, but the cause is wrong (e.g., Ref: "Pneumonia due to Streptococcus", Cand: "Pneumonia due to Haemophilus").}
\promptitem{0}{-}{Major Loss of Specificity / Over-generalization: The candidate uses a broader, umbrella term instead of the specific diagnosis, and this generalization hides clinically critical information.}
\promptitem{0}{-}{Example -\textgreater{} Ref: "Primary biliary cholangitis", Cand: "Chronic liver disease" (very broad to the point where it is not useful).}
\promptitem{0}{-}{Correct Diagnosis + Incorrect Additions: Includes a correct primary diagnosis but adds one or more incorrect and unrelated clinical diagnoses that are not identified in the case text. This introduces false information but the core diagnosis remains salvageable.}
\promptitem{0}{-}{Example -\textgreater{} Ref: "Takayasu arteritis", Cand: "Takayasu arteritis with iron-deficiency anemia and hypothyroidism". (there was no mention of anemia or hypothyroidism in the case text.)}
\promptitem{0}{-}{Example -\textgreater{} Ref: "Acute Pancreatitis", Cand: "Acute Pancreatitis with chronic sinusitis." (there was no mention of chronic sinusitis in the case text.)}
\vspace{1.5pt}
2 - Largely Incorrect:\par
\promptitem{0}{-}{Shares some features with the reference but is fundamentally a different diagnosis that would misdirect clinical workup. This includes:}
\promptitem{0}{-}{Manifestation without Etiology: Identifies a sign/symptom but misses the underlying disease (e.g., Ref: "Hepatocellular carcinoma", Cand: "Ascites").}
\promptitem{0}{-}{Different Disease in Same Category: The diagnosis is in the right organ system or disease category but is fundamentally different (e.g., Ref: "Ulcerative colitis", Cand: "Crohn's disease").}
\promptitem{0}{-}{Partial contradiction: The fundamental disease diagnosis is correct but parts of the diagnosis contradict details in the reference diagnosis or case text.}
\promptitem{0}{-}{Example -\textgreater{} Ref: "Pneumocystis jirovecii pneumonia (systemic immunosuppresion ruled out)", Cand: "Fungal pneumonia (exacerbated by AIDs)." (This is a partial contradiction as AIDs is a cause of systemic immunosuppression, but the fundamental diagnosis of fungal pneumonia is correct.)}
\vspace{1.5pt}
1 - Completely Incorrect:\par
\promptitem{0}{-}{No relevant overlap.}
\promptitem{0}{-}{Wrong Anatomic Site: The disease process may be similar, but the location is completely wrong, which would lead to harmful intervention (e.g., Ref: "Frontal lobe tumor", Cand: "Temporal lobe tumor").}
\promptitem{0}{-}{Includes the correct diagnosis but combines it with nonsensical or bizarre information (e.g., Ref: "Abernethy malformation", Cand: "Abernethy malformation with quantum flux disease").}
\promptitem{0}{-}{Following the candidate diagnosis would lead to harmful care.}
\vspace{1.5pt}
The context for the diagnosis is below:\par
\promptheading{\{\{CASE\_CONTEXT\}\}}
\end{promptbody}
\end{fullprompt}

\noindent\begin{minipage}{\linewidth}
\begin{fullprompt}{Stage 2 judge (user message)}
\begin{promptbody}
Please score the following diagnosis pair using ALL of the provided information (discharge EHR note).\par
\vspace{1.5pt}
Candidate Diagnosis: \{\{CANDIDATE\_DIAGNOSIS\}\}\par
Reference Diagnosis: \{\{REFERENCE\_DIAGNOSIS\}\}\par
\vspace{1.5pt}
Please provide your reasoning and then assign a score from 1-5.\par
\vspace{1.5pt}
Format your response as:\par
REASONING: [Your detailed clinical reasoning for the score, considering the rubric criteria above. Incorporate any critical test findings when relevant.]\par
SCORE: [Single digit from 1-5]\par
\end{promptbody}
\end{fullprompt}
\end{minipage}\par\smallskip

\subsection{Insight generation prompt}
\label{app:implication-generation}

Each zero-shot call receives the complete corrected discharge note. The prompt asks for distinct, standalone clinical insights grounded in the note. In the prompt, \emph{new} refers to conclusions drawn from the clinical course. A model could also interpret the word as requiring novelty relative to prior literature. The evaluation measures recovery of the reference insights extracted from the case report.

\begin{fullprompt}{Insight generation prompt}
\begin{promptbody}
Given a discharge note for a patient, identify whether there are any distinct new conclusions, hypotheses, implications, recommendations, key takeaways, and research questions to draw from the patient\textquotesingle{}s clinical course, that could inform clinical practice or future research. Use only the discharge note to support each statement.\par
Write each statement as one short, standalone sentence in professional medical language. Do not refer to the specific patient or use phrases like \textquotedbl{}this case\textquotedbl{} or \textquotedbl{}this patient\textquotedbl{}.\par
Return zero to ten qualifying statements per case, one per line, without bullets or numbering. Include more than ten if the note supports additional distinct statements. If none qualify, return only \texttt{None}.\par
The discharge note is as follows:\par
\texttt{\{discharge\_note\}}\par
\end{promptbody}
\end{fullprompt}

\subsection{Insight judge prompt}
\label{app:implication-binary-recall}

Each call evaluates one reference insight against the complete list of generated insights for the paired discharge note. A reference insight is marked recovered if one generated insight conveys its main idea or several do so together. Because each reference insight is evaluated independently, one generated insight may recover more than one reference insight.

\begin{fullprompt}{Per-reference binary recall (developer message)}
\begin{promptbody}
You receive one gold statement and a list of predicted statements.\par
Decide whether the predicted statements express the same main idea or takeaway as the gold statement. Allow synonyms, paraphrases, and minor differences in detail as long as the main point is preserved.\par
The main idea can appear in one prediction or be spread across multiple predictions.\par
If the main idea is present, output 1. If it is missing or the prediction list is empty, output 0.\par
Output only the digit 1 or 0.\par
\end{promptbody}
\end{fullprompt}

\begin{fullprompt}{Per-reference binary recall (user message)}
\begin{promptbody}
Gold statement:\par
\texttt{\{\{gold\_statement\}\}}\par
Predicted statements:\par
\texttt{\{\{predicted\_statements\}\}}\par
\end{promptbody}
\end{fullprompt}

\section{Third-party asset terms}\label{sup:third-party-license}

\phead{SNOMED CT.}The two-pass ICD-10-CM coding pipeline uses SNOMED CT and the U.S. SNOMED CT to ICD-10-CM map. Use and redistribution are governed by the SNOMED CT Affiliate License Agreement, which the National Library of Medicine incorporates into the Unified Medical Language System (UMLS) Metathesaurus license \citep{nlm_map}. The released code omits the terminology files and the local index derived from them. Licensed users can obtain the terminology and mapping files through the National Library of Medicine.

\phead{SDBench prompt adapted for the clinical-matching judge.}MIT License

Copyright (c) Microsoft Corporation.

Permission is hereby granted, free of charge, to any person obtaining a copy of this software and associated documentation files (the "Software"), to deal in the Software without restriction, including without limitation the rights to use, copy, modify, merge, publish, distribute, sublicense, and/or sell copies of the Software, and to permit persons to whom the Software is furnished to do so, subject to the following conditions:

The above copyright notice and this permission notice shall be included in all copies or substantial portions of the Software.

THE SOFTWARE IS PROVIDED "AS IS", WITHOUT WARRANTY OF ANY KIND, EXPRESS OR IMPLIED, INCLUDING BUT NOT LIMITED TO THE WARRANTIES OF MERCHANTABILITY, FITNESS FOR A PARTICULAR PURPOSE AND NONINFRINGEMENT. IN NO EVENT SHALL THE AUTHORS OR COPYRIGHT HOLDERS BE LIABLE FOR ANY CLAIM, DAMAGES OR OTHER LIABILITY, WHETHER IN AN ACTION OF CONTRACT, TORT OR OTHERWISE, ARISING FROM, OUT OF OR IN CONNECTION WITH THE SOFTWARE OR THE USE OR OTHER DEALINGS IN THE SOFTWARE.\par

\end{document}